\PassOptionsToPackage{table}{xcolor}
\documentclass[]{TEAI}

\usepackage{amsmath,amsfonts,bm}

\def\eqref#1{equation~\ref{#1}}

\def\1{\bm{1}}

\DeclareMathAlphabet{\mathsfit}{\encodingdefault}{\sfdefault}{m}{sl}
\SetMathAlphabet{\mathsfit}{bold}{\encodingdefault}{\sfdefault}{bx}{n}

\usepackage[utf8]{inputenc}
\usepackage{url}
\usepackage{nicefrac}
\usepackage{makecell}
\usepackage{diagbox}
\usepackage{multicol}
\usepackage{enumerate}
\usepackage{threeparttable}
\usepackage{enumitem}
\usepackage{array}
\usepackage{tabularx}
\newcolumntype{Y}{>{\centering\arraybackslash}X}
\usepackage{setspace}
\usepackage{csquotes}
\usepackage[export]{adjustbox}
\usepackage{colortbl}
\usepackage{wrapfig}
\usepackage{pifont}

\AddToHookNext{shipout/after}{\global\headheight=12pt\relax}

\definecolor{mygray}{gray}{0.6}
\definecolor{myred}{RGB}{193,39,45}
\definecolor{tablered}{RGB}{193,39,45}
\definecolor{tableblue}{RGB}{0,113,188}
\definecolor{tablegreen}{RGB}{96,181,144}
\newcommand{\pub}[1]{\textcolor{gray}{\tiny{[#1]}}}

\title{GuidedVTLA: Where Proactive Tactile Guidance Meets Reactive Tactile Refinement}

\author[1,2,3]{Shengqi Xu}
\author[1,2]{Guojin Zhong}
\author[4]{Yutao Fan}
\author[1,2]{Tianyi Lu}
\author[1,2]{Yuhan Zhu}
\author[1,2]{Yutao Ling}
\author[1,2]{Zhiying Du}
\author[3,5]{Shunlin Lu}
\author[1,2]{Ziyi Ye}
\author[1,2,3,*]{Zuxuan Wu}
\author[1,2,*]{Yu-Gang Jiang}

\affiliation{\textsuperscript{1}Institute of Trustworthy Embodied AI, Fudan University\\
\textsuperscript{2}Shanghai Key Laboratory of Multimodal Embodied AI\\
\textsuperscript{3}NeoteAI\qquad
\textsuperscript{4}Harbin Institute of Technology\\
\textsuperscript{5}The Chinese University of Hong Kong, Shenzhen}

\abstract{

Multi-stage contact-rich manipulation requires robots to dynamically adapt global execution strategies across {contact stages} while responding to local contact changes in real time.
However, existing methods primarily use touch as reactive feedback,
  leaving its potential for {contact-stage} guidance underexplored.
  In this work, we view touch as a coin with two complementary sides:
 locally, it provides \textit{reactive} feedback on instantaneous contact, while globally, its temporal dynamics offer \textit{proactive} {contact-stage} guidance.  By exploring the temporal dynamics of optical tactile sensing,  {we combine cumulative tactile motions and transient differences into a compact representation that captures} complementary cues for contact stages and transitions {and serves as shared guidance}.
{Building on this shared guidance}, we propose \textbf{GuidedVTLA}, a slow-fast Vision-Tactile-Language-Action (VTLA)  model that integrates proactive tactile guidance with reactive tactile refinement. Specifically,
  the slow expert uses the shared proactive guidance to route a {contact-aware}
  Mixture-of-Experts for adaptive action generation,
  while the fast expert uses temporal tactile cues to refine the action chunk during execution,
  with the shared guidance modulating refinement strength. Furthermore,
  motivated by the concentration of action trajectory energy
  in low-frequency modes, we restrict refinement to a compact
  spectral subspace, reducing the prediction dimension and
  promoting temporally smooth refinement.
  Experiments on multi-stage contact-rich tasks across two
  real-world robot platforms and in simulation demonstrate
  the superiority and robustness of GuidedVTLA.
}
\checkdata[Project Page]{\url{https://shengqi77.github.io/GuidedVTLA-Web/}}
\checkdata[Code]{\url{https://github.com/Shengqi77/GuidedVTLA}}

\begin{document}
\maketitle
\begingroup
\renewcommand{\thefootnote}{\fnsymbol{footnote}}
\footnotetext[1]{Corresponding authors.}
\endgroup

  \vspace{-8mm}
\section{Introduction}
  \vspace{-3mm}

Multi-stage contact-rich tasks, such as assembling multiple gears, {require} robots to {adapt execution strategies across contact stages while responding to contact changes in real time}.
However, most existing methods focus on either multi-stage contact-sparse tasks or short-horizon contact-rich tasks, while practical yet challenging multi-stage contact-rich manipulation remains relatively underexplored.
The core challenge lies in the tight coupling between two temporal scales: \ding{182} Globally,
robots need to adapt their action execution strategies across {physical contact stages and their transitions} over longer horizons.
\ding{183} Locally, they need to react to rapid contact changes by refining ongoing actions in real time.
Importantly, these two requirements are coupled as the {current contact stage} determines when and how the robot should react locally.

\begin{figure}[t]
  \vspace{-7mm}
  \setlength{\abovecaptionskip}{0pt}
  \setlength{\belowcaptionskip}{-15pt}
  \captionsetup{skip=2pt}
  \centering
   \includegraphics[width=\linewidth]{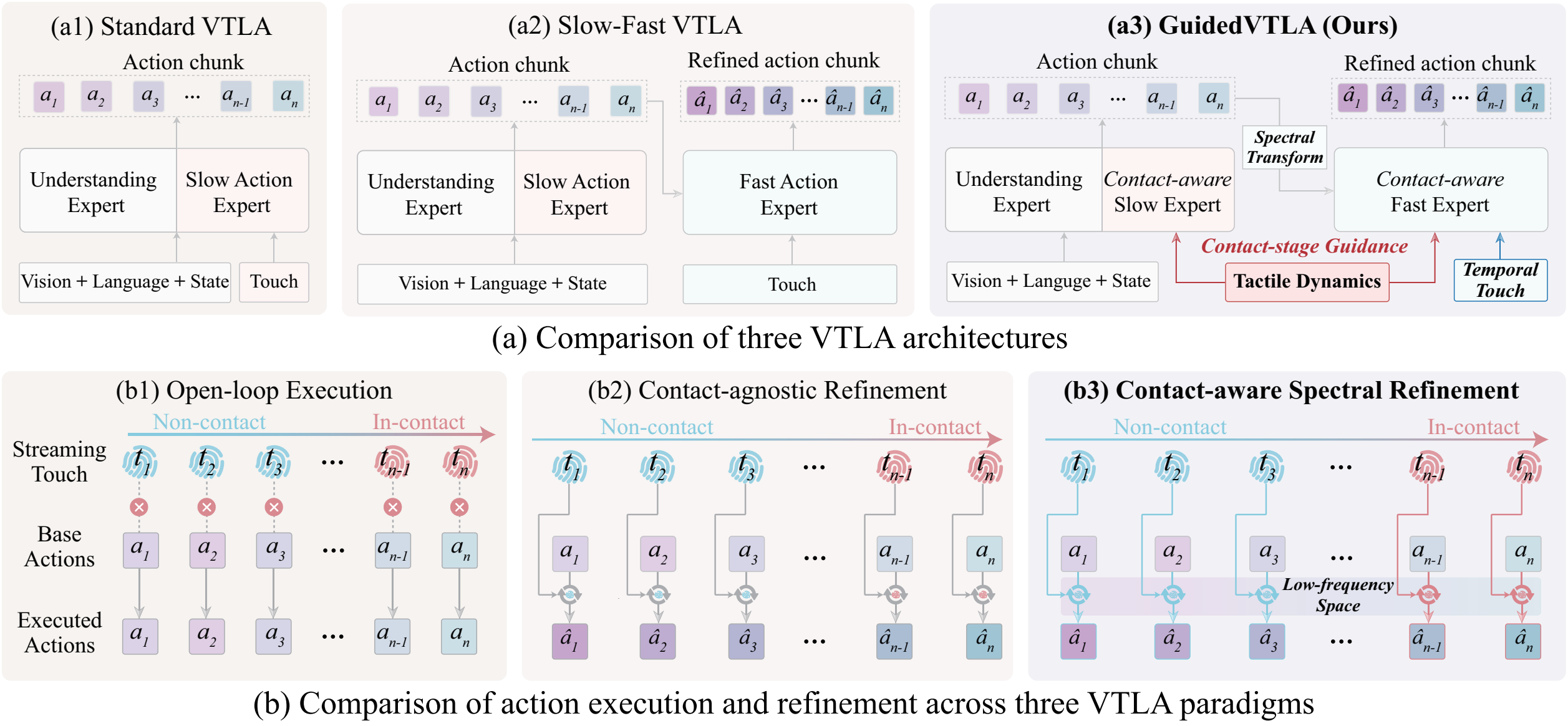}
   \captionsetup{labelfont={bf,color=black}}
   \caption{{ (a) Three VTLA paradigms and (b) their refinement strategies.}
   Standard VTLAs treat touch purely reactively, relying on  a {contact-agnostic} slow expert with open-loop execution that prevents real-time tactile feedback.
  Slow-fast VTLAs introduce a fast expert to close this loop, yet both experts remain {contact-agnostic}, applying a uniform tactile reaction regardless of the contact stage.
   In contrast, GuidedVTLA couples proactive tactile guidance with reactive tactile refinement. By using the tactile dynamics as shared guidance for both experts, we can perform {contact-aware} action generation and refinement. We apply low-frequency refinement to promote temporal smoothness. }
   \label{Fig_1}
\end{figure}

 To tackle contact-rich manipulation, integrating vision for global environment perception with touch for local contact feedback has become the dominant paradigm.
 Existing visuo-tactile methods can be broadly divided into two categories: Visuo-Tactile-Action (VTA) models and Visuo-Tactile-Language-Action (VTLA) models.
 VTA models \citep{wu2025freetacman,huang20243d} evolve from conventional visual policies, typically fusing visual and tactile features into an action expert for action chunk prediction.
 However, due to the lack of high-level semantic priors and limited model capacity, these methods struggle with multi-stage tasks.
 To remedy this, VTLA models \citep{zhang2026vtla,huang2025tactile} incorporate touch into VLA-style architectures and achieve significant progress through their powerful semantic understanding.
  Yet most methods treat touch as a reactive signal throughout the entire manipulation process and {generate actions without explicit contact-stage conditioning}.
   Moreover, predicted action chunks are executed open-loop, preventing timely reactions to contact changes [See Fig. \ref{Fig_1}(b1)].

 To close this feedback loop, several methods \citep{xue2025reactive,chen2025implicitrdp} adopt a slow-fast paradigm: a slow expert outputs action chunks, while a fast expert refines them during execution using real-time tactile feedback [See Fig. \ref{Fig_1}(a2)].
Although these methods improve responsiveness, {neither action generation nor refinement is explicitly conditioned on contact stages}: the slow expert generates action chunks without explicit {contact-stage guidance}, while the fast expert refines them without explicitly accounting for the current contact stage [See Fig. \ref{Fig_1}(b2)]. Overall, these methods primarily exploit touch for reactive feedback, leaving its potential for {contact-stage guidance} underexplored.
 This raises a question: \textit{ How can we infer the contact stage online without annotation, and use it to guide both the slow and fast experts?}

To address the above issues, we propose \textbf{GuidedVTLA}, a slow-fast Visuo-Tactile-Language-Action model that integrates \textit{proactive} tactile guidance with \textit{reactive} tactile refinement for multi-stage contact-rich manipulation [See Fig. \ref{Fig_1}(a3)].
Our key insight is that tactile cues are like a coin with  two complementary sides. At the micro level, they serve as \textit{reactive} feedback that conveys local contact information during interactions, which existing methods have already extensively exploited. At the macro level, their temporal dynamics can act as a \textit{proactive} {contact-stage indicator}, implicitly encoding {physical contact stages} and transitions without annotation, yet this remains underexplored.

In this work, we are the first to integrate this complementary dual nature into a unified framework.
Specifically, we {exploit} the temporal dynamics of optical tactile sensing, which captures contact-induced gel deformation utilizing an internal camera.
{By jointly encoding cumulative tactile motion and its transient differences into a compact contact-stage representation, we obtain} a robust proactive indicator for global {contact-stage} awareness {without external annotation}.
Concretely, cumulative tactile motion captures overall deformation relative to the initial no-contact state, providing longer-term contact context, while its transient differences between consecutive motions offer short-term contact changes.
Together, these signals provide shared guidance for the slow and fast experts to enable {contact-aware} action generation and refinement.

Building on this shared guidance, we coordinate the slow and fast experts in a {contact-aware} manner.
For the slow expert, we introduce a {contact-aware} Mixture-of-Experts layer routed by the guidance to adapt the action
 generation  strategies across {contact stages}.
 For the fast expert, we use temporal tactile cues to refine actions during execution under the guidance, which modulates refinement strength.
Furthermore, we find that action trajectory energy is mainly concentrated in a low-frequency subspace, motivating us to perform action refinement in the low-frequency spectrum, promoting temporally smooth refinement within each action chunk [See Fig. \ref{Fig_1}(b3)].
 Under this unified framework, the two roles of touch complement each other:  proactive guidance {provides} global {contact-stage awareness} while reactive feedback supplies local
fine-grained refinement, jointly empowering GuidedVTLA to achieve robust multi-stage contact-rich manipulation. Our contributions are summarized as follows:

  \vspace{-3mm}
\begin{itemize}[leftmargin=10pt]
    \item  We reveal that touch has a dual role, serving as \textit{reactive} feedback providing local contact information and \textit{proactive} {contact-stage indicators providing contact-stage awareness}. {We combine cumulative tactile motion and its frame-to-frame difference into a compact representation for shared guidance.}
    \item We propose GuidedVTLA, a slow-fast VTLA model that integrates proactive tactile guidance with reactive tactile refinement. The slow expert uses a {contact-aware} MoE routed by this guidance to adapt action generation across {contact stages}, while the fast expert refines action chunks using temporal tactile feedback under the shared guidance. Motivated by the concentration of energy in low-frequency modes, we refine actions in this subspace to promote temporal smoothness.
    \item  We compare GuidedVTLA with existing baselines on both real-world and simulated contact-rich tasks. Extensive experiments demonstrate the superior performance and robustness of our method.
  \end{itemize}

\section{Related Work}

\textbf{Visual-Tactile Robotic Manipulation} is essential for enabling robots to perform real-world contact-rich tasks \citep{feng2025anytouch,feng2026anytouch,luo2025tactile,liu2025factr,li2024vision,xu2025exumi}.
Vision typically provides global perception, while touch offers local contact feedback during interactions.
To capture tactile signals, a variety of sensing technologies have been developed \citep{lin20239dtact,zhang2022finger,bhirangi2021reskin,lin2022dtact,taylor2022gelslim}. Among these, optical sensors  \citep{yuan2017gelsight,XenseSensor,DaimonSensor} are widely used due to their high spatial resolution and multi-dimensional force sensing capability, which serve as the utilized tactile sensor in this work.

Architecturally, existing visual-tactile methods can be categorized into visual-tactile-action (VTA) and visual-tactile-language-action (VTLA) models. VTA models \citep{chen2025multi,chen2025implicitrdp,zhu2025touch,feng2024play,huang20243d} typically extend purely vision-based policies \citep{chi2025diffusion,zhao2024aloha} by fusing visual and tactile features prior to action chunk prediction. For instance,  \cite{gu2025tactilealoha} and \cite{wu2025freetacman} concatenate multi-modal features as input to a transformer backbone, whereas \cite{xu2026seeing} propose a Mixture-of-Transformer architecture for multi-modal feature fusion. However, these methods are inherently limited by model capacity and lack of high-level semantic understanding, making it difficult to handle complex multi-stage tasks.
With the rise of Vision-Language-Action models \citep{intelligence2025pi05,kim2025fine,kim2024openvla,zhang2026atomicvla,lu2026thinkingvla}, which inherit the strong semantic understanding capabilities, recent works incorporate touch into VLA architectures,
yielding VTLA models \citep{zhang2026tacvla,zhang2026touchguide,morissette2026tactile,yuan2026ftp}. Most methods typically treat tactile cues as image-like features that are simply concatenated with visual and linguistic features before being fed into a VLM \citep{huang2025tactile,zhang2025vtla}.
Another line injects touch into the action expert to steer action generation \citep{zhang2026touchguide,huang2026tactile,li2026vla, team2026n_0_VTLA}.
However, most methods treat touch as a purely \textit{reactive} signal, applying a stage-agnostic strategy across the whole task and overlooking its \textit{proactive} role. In this work, we propose a slow-fast VTLA model that integrates proactive tactile guidance with reactive tactile refinement for multi-stage contact-rich manipulation.

\textbf{Slow-Fast Visuo-Tactile Policies}~\citep{wang2026never,zhou2026touchworld} have emerged as a promising paradigm for contact-rich manipulation. \cite{xue2025reactive} first introduce this slow-fast paradigm, decoding a coarse action latent from the slow action expert into refined actions at a high rate from streaming touch. \cite{niu2026t} split the denoising process of a flow-matching policy into two stages, where a fast tactile-driven expert performs the final denoising steps using real-time touch. \cite{zhang2026unitacvla} refine low-rate action chunks with  high-rate observed and predicted touch.
Yet, they still remain stage-agnostic. In contrast, we coordinate both action experts with a shared proactive tactile  guidance, enabling stage-aware action generation and refinement.
Besides, we find the low-frequency priors of action trajectories and perform action refinement in the frequency domain.

\textbf{Frequency-Based Action Modeling} \citep{zhang2026hipolicy} has emerged as an effective strategy to capture the temporal structure of actions.
For instance, \cite{pertsch2025fast} tokenize and compress action sequences in the frequency domain. \cite{cao2026hierarchical} produce actions in a coarse-to-fine manner across frequency components. \cite{wang2026frequency} guides action diffusion along sub-frequency manifolds. \cite{tan2024fourier} encode time-varying control features in the Fourier frequency domain. Yet, these methods are open-loop and vision-only. In contrast, we are the first to perform tactile-driven action refinement in the frequency domain,
 where confining refinement to the
low-frequency coefficients keeps the refined action temporally smooth and requires  a few
coefficients to be predicted.

    \begin{figure}[t]
  \vspace{-6mm}
  \setlength{\abovecaptionskip}{0pt}
  \setlength{\belowcaptionskip}{-15pt}
  \captionsetup{skip=2pt}
  \centering
   \includegraphics[width=1\linewidth]{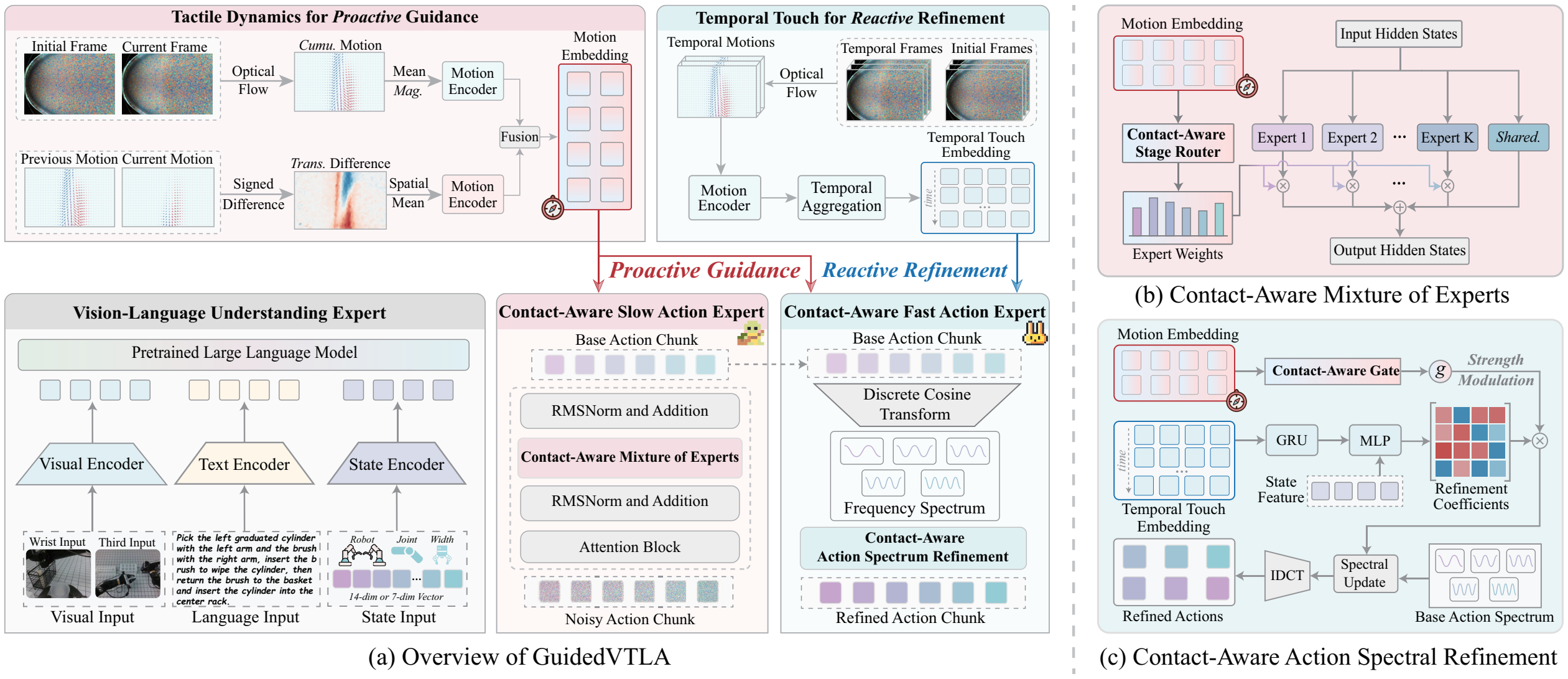}
   \captionsetup{labelfont={bf,color=black}}
   \caption{{Overview of GuidedVTLA.} (a) Slow-Fast VTLA with proactive guidance and reactive refinement.  Tactile dynamics serve as shared guidance for both action experts, enabling {contact-aware} action generation and refinement. The fast expert uses temporal touch for reactive refinement to capture contact trends. (b) The slow expert adopts a Tactile-aware MoE guided by  tactile dynamics to adapt action generation across {contact stages}. (c) The fast expert performs action refinement in the low-frequency spectrum, promoting temporally smooth refinement within each action chunk.}
   \label{Fig_2}
     \vspace{2mm}
\end{figure}

\section{Slow-Fast VTLA: Proactive Guidance and Reactive Refinement}
\label{others}

We propose GuidedVTLA, a slow-fast Visuo-Tactile-Language-Action model that integrates proactive tactile guidance with reactive tactile refinement, as shown in Fig.~\ref{Fig_2}.
Our key insight is that tactile cues play a complementary dual role: beyond the
\textit{reactive} feedback that conveys local contact information, their temporal dynamics further act as a \textit{proactive} indicator
that implicitly encodes global stage and transition cues.
Grounded in this insight, {we combine cumulative tactile motion and its transient differences into a compact representation to serve as shared tactile guidance, which steers} both the slow and fast action experts
to perform stage-aware action generation and refinement, respectively
(Section~\ref{sec:guidance}).

Specifically, for the slow expert, we propose a tactile-aware MoE layer routed by
the shared guidance, enabling proactive stage-aware action generation (Section~\ref{sec:action}). For the fast expert,
we use temporal tactile cues to refine actions during execution under the shared guidance.
Motivated by the discovery that trajectory energy is concentrated in low-frequency modes across {contact stages}, we perform action refinement within a low-frequency subspace to promote temporal smoothness (Section~\ref{sec:refinement}).

     \vspace{-1mm}
\begin{figure}[t]
  \vspace{-6mm}
  \setlength{\abovecaptionskip}{0pt}
  \setlength{\belowcaptionskip}{-15pt}
  \captionsetup{skip=2pt}
  \centering
   \includegraphics[width=\linewidth]{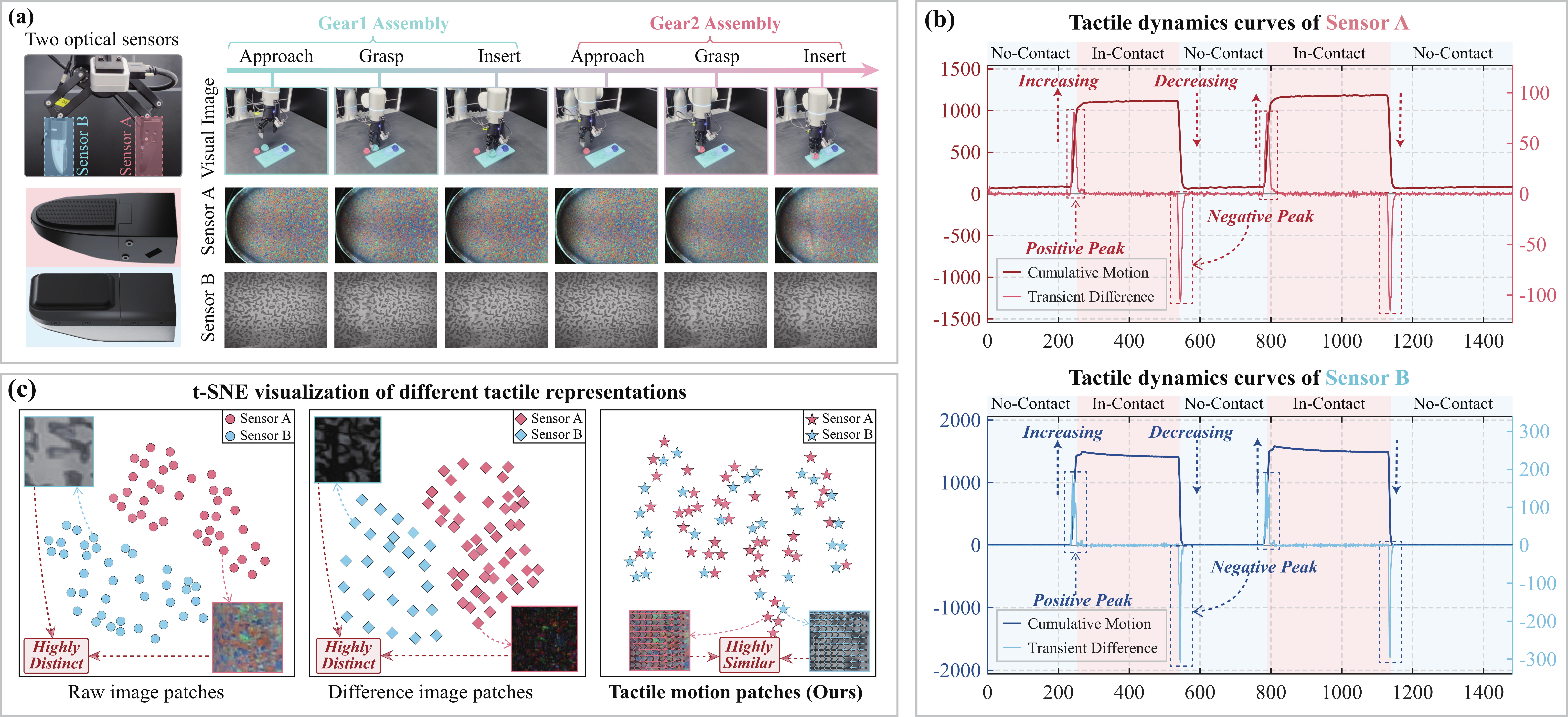}
   \captionsetup{labelfont={bf,color=black}}
   \caption{{Analysis of tactile dynamics using optical sensors.} (a) Visual images and tactile images from two various sensors across stages. (b) shows temporal tactile dynamics  curves for both sensors, indicating that tactile dynamics enable stage awareness. (c) shows t-SNE maps of various representations for both sensors, highlighting the potential of tactile dynamics for cross-sensor universality.}
   \label{Fig_3}
     \vspace{2mm}
\end{figure}
\subsection{Shared Proactive {Contact-Stage} Awareness from Tactile Dynamics}
\label{sec:guidance}

{Explicit contact-stage guidance requires cues that distinguish physical contact states and their transitions.} Meanwhile, existing visuo-tactile methods primarily use touch for reactive contact feedback, leaving its potential for proactive {contact-stage} guidance underexplored. To exploit this potential, we investigate tactile dynamics and derive a contact-stage indicator that guides both the slow and fast experts.

\textbf{Representing Tactile Dynamics via Cumulative Motion and Transient Difference.}
 To explore how tactile dynamics evolve across different {contact stages} and optical tactile sensors,
 we conduct an analytical experiment using two tactile sensors mounted on a gripper, as shown in Fig. \ref{Fig_3}.
 Figure \ref{Fig_3}(a) shows the visual images  and tactile images during a multi-stage contact-rich manipulation task (\textit{Gears Assembly}).
Although the two sensors produce visually different tactile images, both capture contact-induced gel deformation as the interaction progresses.
To characterize this deformation and its temporal evolution, we compute cumulative tactile motion and the transient difference of its magnitude for each sensor.
 Given the initial frame $\mathbf{F}_0$, the previous frame $\mathbf{F}_{t-1}$, and the current frame $\mathbf{F}_t$, we estimate the cumulative motion of $\mathbf{F}_t$ and $\mathbf{F}_{t-1}$ relative to $\mathbf{F}_0$ via optical flow:
\begin{equation}
\label{eq:cumu}
    \vspace{-1mm}
\mathbf{M}^{\mathrm{cumu}}_{t}=\mathrm{Flow}(\mathbf{F}_0,\mathbf{F}_t),
\qquad
\mathbf{M}^{\mathrm{cumu}}_{t-1}=\mathrm{Flow}(\mathbf{F}_0,\mathbf{F}_{t-1}),
\end{equation}
Here, $\mathrm{Flow}(\cdot)$ is an efficient optical flow estimation algorithm \citep{kroeger2016fast}. $\mathbf{M}^{\mathrm{cumu}}_{t}$ and $\mathbf{M}^{\mathrm{cumu}}_{t-1}$ represent the cumulative tactile motions at time $t$ and $t-1$, respectively. To quantitatively measure the cumulative motions, we compute the spatial average of their motion magnitudes:
\begin{equation}
    \vspace{-1mm}
\label{eq:scalar}
\bar{M}^{\mathrm{cumu}}_t=\frac{1}{HW}\sum_{i,j}\big\|\mathbf{M}^{\mathrm{cumu}}_t(i,j)\big\|_2,
\qquad
\bar{M}^{\mathrm{cumu}}_{t-1}=\frac{1}{HW}\sum_{i,j}\big\|\mathbf{M}^{\mathrm{cumu}}_{t-1}(i,j)\big\|_2,
\end{equation}
where $H$ and $W$ denote the height and width of the motion
fields. To capture short-term changes in deformation, we
compute the signed difference between consecutive mean
motion magnitudes:
\begin{equation}
\label{eq:tran}
\bar{M}^{\mathrm{tran}}_{t}=\bar{M}^{\mathrm{cumu}}_{t}-\bar{M}^{\mathrm{cumu}}_{t-1}.
\end{equation}
 We intentionally retain the signed difference to distinguish the transition direction: positive for contact establishment and negative for release, whereas absolute values would conflate these opposing events.

{We would like to discuss the relation between our guidance and the Tactile Motion Correlation (TMC) in ViTacMotor~\citep{xu2026seeing}. While both capture signed directional cues from cumulative and inter-frame tactile motions, TMC computes a dense spatial correlation map for local perception that vanishes during both steady contact and no-contact. When inter-frame motion is locally consistent and small relative to cumulative motion, our signed transient descriptor is approximately the spatial mean of the per-pixel ratio of TMC to the current cumulative motion magnitude. In contrast, our guidance combines $\bar{M}^{\mathrm{cumu}}_{t}$ and $\bar{M}^{\mathrm{tran}}_{t}$ into a compact, sensor-agnostic representation covering both steady states and transitions to steer the slow and fast experts.}

\textbf{How Do Tactile Dynamics {Provide Contact-Stage Awareness}?}
To relate these two measures to global contact stages,
we compute their temporal curves for both sensors in Fig.~\ref{Fig_3}(b).
The cumulative motion magnitude and its transient difference exhibit complementary patterns.
During approach, both remain near zero. Upon initial contact, the cumulative magnitude rises with a positive peak in the transient difference. During stable contact, the cumulative magnitude remains elevated, while the difference returns to near zero. Upon release, the cumulative magnitude decreases with a negative transient peak.
Neither measure alone fully characterizes these contact stages. Similar cumulative magnitudes can occur during increasing or decreasing deformation, while a near-zero transient difference can indicate either stable contact or no contact. Together, they support stage awareness by combining longer-term contact context with short-term contact changes.

\textbf{Sensor-Agnostic Tactile Dynamics.}
Beyond their relevance to contact stages,
we further study whether tactile dynamics are consistent across sensors.
 Figure ~\ref{Fig_3}(b) illustrates that the temporal curves of both sensors exhibit similar shapes despite differences in tactile appearance.
We further compare tactile dynamics with two image-based  representations (raw image and tactile difference image) by visualizing their low-dimensional distributions via t-SNE in Fig.~\ref{Fig_3}(c).
The image-based representations form largely separate clusters for the two sensors, while tactile dynamics show greater overlap. This consistency stems from the shared physical basis of gel deformation: tactile dynamics capture deformation relative to a reference state, reducing sensitivity to sensor-specific appearance. These results suggest tactile dynamics support cross-sensor stage guidance.

\textbf{Tactile Dynamics as Proactive {Contact-Stage} Guidance.}
The two measures provide {cues that distinguish contact stages} and exhibit consistent patterns across sensors. We encode them using tactile encoders, concatenate and fuse the embeddings into a compact guidance representation:
  \vspace{-1mm}
\begin{equation}
\label{eq:guidance}
\mathbf{T}^{\mathrm{pro}}_t=\mathcal{F}\big(\,\big[\,E_{\mathrm{tran}}(\bar{M}^{\mathrm{tran}}_{t})\,;\,
E_{\mathrm{cumu}}(\bar{M}^{\mathrm{cumu}}_{t})\,\big]\,\big)\in\mathbb{R}^{d},
  \vspace{-1mm}
\end{equation}
where $\mathcal{F}$ is the fusion layer and $[\,\cdot\,;\,\cdot\,]$ denotes concatenation.
The resulting embedding $\mathbf{T}^{\mathrm{pro}}_t$
encodes global contact stage cues and serves as shared guidance for the following slow and fast action experts.

\begin{figure}[t]
  \vspace{-6mm}
  \setlength{\abovecaptionskip}{0pt}
  \setlength{\belowcaptionskip}{-15pt}
  \captionsetup{skip=2pt}
  \centering
   \includegraphics[width=\linewidth]{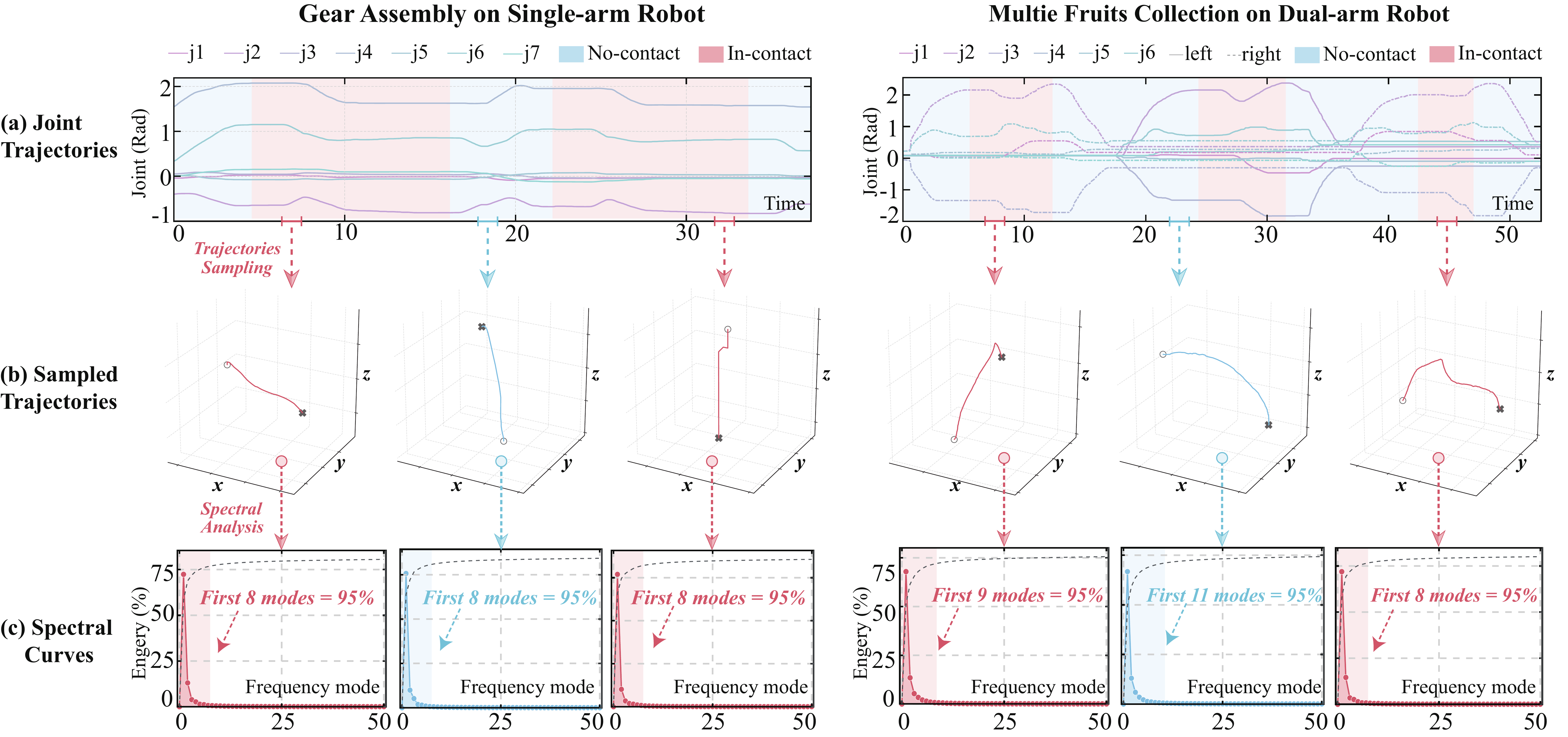}
   \captionsetup{labelfont={bf,color=black}}
   \caption{{Spectral analysis of action trajectories across  contact stages.} (a) shows temporal curves of joint positions for two robotic arms in two tasks. (b) visualizes sampled action trajectories in 3D across {contact stages}. (c) performs spectral analysis of action trajectories across {contact stages}, revealing their concentration in a low-frequency subspace.}
   \label{Fig_4}
\end{figure}

\begin{figure}[t]

  \setlength{\abovecaptionskip}{0pt}
  \setlength{\belowcaptionskip}{0pt}
  \captionsetup{skip=2pt}
  \centering
   \includegraphics[width=\linewidth]{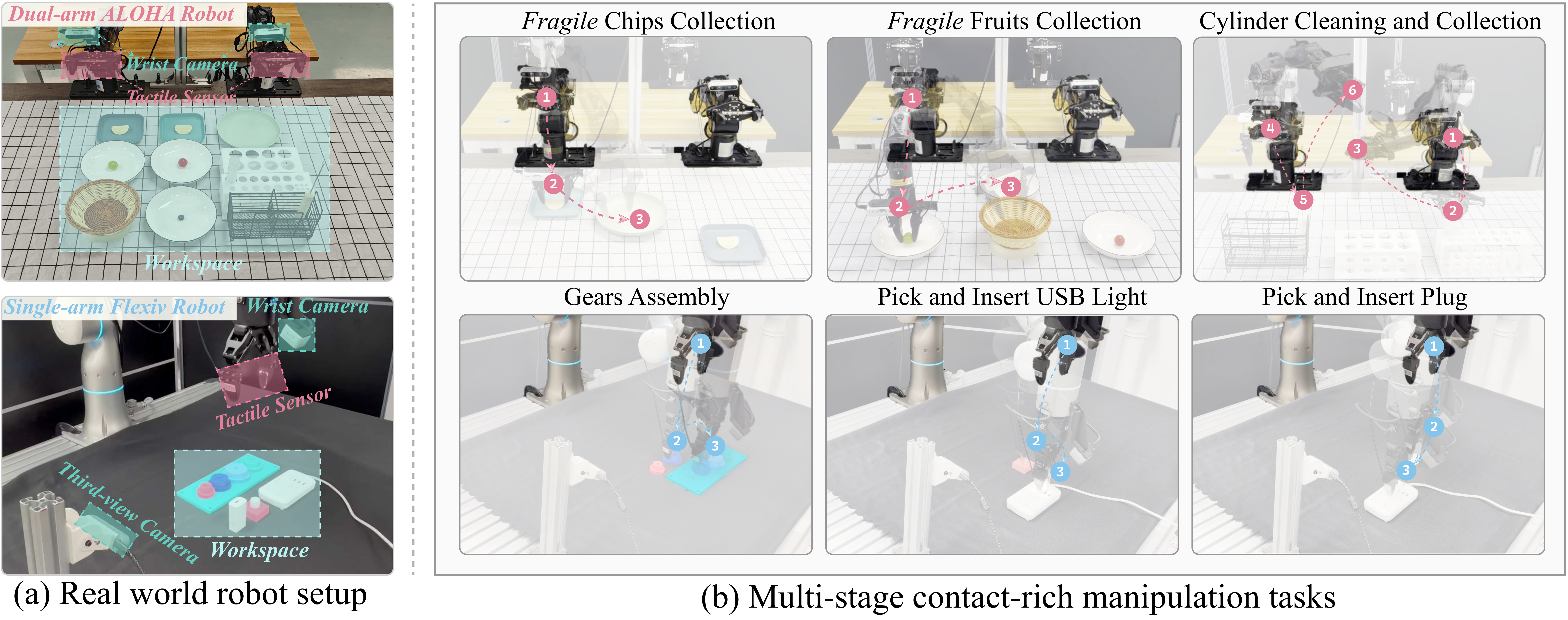}
   \caption{Illustration of experimental setup. (a) Two robotic platforms equipped with optical tactile sensors and multi-view cameras. (b) Multi-stage contact-rich tasks performed on the two platforms.}
   \label{Fig_5}
\end{figure}
\subsection{Slow Action Expert with Tactile-aware Action Generation}
\label{sec:action}
Multi-stage contact-rich tasks typically require distinct execution strategies {across contact stages}.
However, most methods adopt a monolithic action module to generate actions, which struggles to adapt action generation in a stage-aware manner.
To address this issue, we propose a tactile-aware slow action expert powered by proactive stage awareness. We incorporate MoE modules whose routing is conditioned on the shared tactile guidance, enabling stage-aware action generation.

\textbf{Multimodal Observations and Action Generation.}
At time step $t$, the robot receives an  instruction $L$ and an observation tuple $\mathcal{O}_t = (\mathbf{I}_t, \mathbf{F}_0, \mathbf{F}_t, \mathbf{F}_{t-1}, \mathbf{p}_t)$, where $\mathbf{I}_t$ contains multi-view RGB images, $\mathbf{F}_0$, $\mathbf{F}_t$, and $\mathbf{F}_{t-1}$ represent the initial contact-free, current, and previous tactile frames, and $\mathbf{p}_t$ is the proprioceptive state. A pretrained VLM backbone encodes vision, language, and proprioception into an action query $\mathbf{x}^{A}_t$,
while the tactile frames provide the shared guidance
$\mathbf{T}_t^{\mathrm{pro}}$ proposed in Section~\ref{sec:guidance}.
Conditioned on these inputs, the slow action expert generates
a base action chunk
$\mathbf{A}_t^{\mathrm{base}}\in\mathbb{R}^{H_a\times d_a}$
at a low update rate, where $H_a$ denotes the prediction horizon
and $d_a$ denotes the action dimension.

\textbf{Tactile-aware Mixture-of-Experts.}
To inject the proactive  guidance into action generation, we introduce a tactile-aware MoE module in each transformer
block of the slow action expert, as shown in Fig.~\ref{Fig_2}(b).
 Each module comprises a shared expert $\mathcal{E}_{\mathrm{sh}}$
  for general action generation and $K$ {contact-conditioned} experts
  $\{\mathcal{E}_k\}_{k=1}^K$ {whose contributions are modulated by contact-stage cues}.
  A  router $R$ maps the guidance
  $\mathbf{T}_t^{\mathrm{pro}}$ to weights
  broadcast across action tokens and reused in all
  MoE layers:
\begin{equation}
\mathbf{w}_t = [\,w^1_t, \ldots, w^K_t\,] = \mathrm{softmax}\!\left(R(\mathbf{T}^{\mathrm{pro}}_t)\right),
\end{equation}
where $w^k_t$ denotes the gating weight for the $k$-th {contact-conditioned} expert. The action query is subsequently transformed by a combination of the shared expert and the weighted experts:
\begin{equation}
       \vspace{-1mm}
\tilde{\mathbf{x}}^{A}_t = \mathcal{E}_{\mathrm{sh}}(\mathbf{x}^{A}_t) + \sum_{k=1}^{K} w^k_t \mathcal{E}_k(\mathbf{x}^{A}_t),
\end{equation}
 The resulting representations are used to generate
  the base action chunk $\mathbf{A}_t^{\mathrm{base}}$
  via flow matching. This design provides a common tactile-aware routing
  signal across all action tokens within each chunk,
  while allowing multiple experts to contribute through
  soft weighting rather than discrete {contact-stage} assignments.
The slow expert incorporates {contact-stage cues} into action generation. Contact states may change during execution, motivating the fast expert for online refinement.

\begin{table*}[t]

  \vspace{0pt}
  \setlength{\arrayrulewidth}{0.6pt}
  \setlength{\cmidrulewidth}{0.6pt}
  \definecolor{bimancolor}{HTML}{DD809B}
  \definecolor{singlecolor}{HTML}{72C4E4}
  \definecolor{ourscolor}{HTML}{EEF2FB}
  \definecolor{freegroupcolor}{HTML}{F2F2F2}
  \definecolor{vtagroupcolor}{HTML}{F2F2F2}
  \definecolor{vtlagroupcolor}{HTML}{F2F2F2}
  \definecolor{bimanarrowcolor}{HTML}{E27E97}
  \definecolor{singlearrowcolor}{HTML}{85C5EC}
  \setlength{\tabcolsep}{1pt}
  \renewcommand\arraystretch{1}
  \centering
   \fontsize{4.5pt}{5pt}\selectfont
  \renewcommand{\pub}[1]{\raisebox{0.1ex}{\textcolor{gray}{\scalebox{0.5625}{[#1]}}}}
  \newcommand{\arrowhscale}{1.25}
  \newcommand{\taskarrow}[1]{\raisebox{0.15ex}{\textcolor{#1}{\scalebox{\arrowhscale}[1.0]{$\boldsymbol{\rightarrow}$}}}}
  \newcommand{\bimanarrow}{\taskarrow{bimanarrowcolor}}
  \newcommand{\singlearrow}{\taskarrow{singlearrowcolor}}
  \captionsetup{labelfont={bf,color=black}}
  \caption{{\textbf{Quantitative comparison of success rates against baselines on real multi-stage contact-rich tasks.}} Policies are evaluated over 20 trials per task, with methods grouped by input modality and the best performance highlighted in bold.}
  \vspace{3pt}
  \resizebox{0.975\textwidth}{!}{\begin{tabular}{l
    ccccc
    ccccc
    ccccc}
    \hline
    \multicolumn{16}{c}{\textbf{Multi-Stage Contact-Rich Tasks on Dual-Arm ALOHA Robot}}\\
    \hline
    \rowcolor{bimancolor!15}
    \cellcolor{white}\multirow{2}{*}{\textbf{Methods}} &
    \multicolumn{5}{c}{\textbf{Cylinder Clean \& Collection}} &
    \multicolumn{5}{c}{\textbf{Fragile Fruits Collection}} &
    \multicolumn{5}{c}{\textbf{Fragile Chips Collection}}\\
    \cmidrule(lr){2-6}\cmidrule(lr){7-11}\cmidrule(lr){12-16}
    \noalign{\vskip -0.6mm}
    & \makecell{Grasp\\Objects} & \bimanarrow & \makecell{Insert\\\& Clean} & \bimanarrow & \makecell{Insert\\Back}
    & \makecell{1st Fruit\\Grape} & \bimanarrow & \makecell{2nd Fruit\\Tomato} & \bimanarrow & \makecell{3rd Fruit\\Blueberry}
    & \makecell{Intact\\Grasp} & \bimanarrow & \makecell{First\\Chip} & \bimanarrow & \makecell{Second\\Chip}\\
    \hline
    \rowcolor{freegroupcolor}
    \multicolumn{16}{c}{\strut\textit{Tactile-free methods}}\\
    ACT~\pub{RSS2023} & 85.0 & & 15.0 & & \textit{5.0} & 20.0 & & 15.0 & & \textit{0.0} & 25.0 & & 20.0 & & \textit{10.0} \\
    $\pi_{\raisebox{-0.15ex}{\scalebox{0.60}{$0.5$}}}$~\pub{CoRL2025} & \textbf{100.0} & & 40.0 & & \textit{35.0} & 70.0 & & 60.0 & & \textit{40.0} & 75.0 & & 70.0 & & \textit{70.0} \\
    \hline
    \rowcolor{vtagroupcolor}
    \multicolumn{16}{c}{\strut\textit{Visuo-tactile-action models}}\\
    RDP~\pub{RSS2025} & 90.0 & & 25.0 & & \textit{20.0} & 30.0 & & 30.0 & & \textit{20.0} & 50.0 & & 45.0 & & \textit{40.0} \\
    ViTacMotor~\pub{ECCV2026} & 90.0 & & 30.0 & & \textit{30.0} & 35.0 & & 25.0 & & \textit{10.0} & 30.0 & & 30.0 & & \textit{20.0} \\
    \hline
    \rowcolor{vtlagroupcolor}
    \multicolumn{16}{c}{\strut\textit{Visuo-tactile-language-action models}}\\
    TacVLA~\pub{IROS2026} & 95.0 & & 45.0 & & \textit{45.0} & 70.0 & & 70.0 & & \textit{45.0} & 80.0 & & 75.0 & & \textit{75.0} \\
    ForceVLA~\pub{NIPS2025} & \textbf{100.0} & & 35.0 & & \textit{30.0} & 75.0 & & 60.0 & & \textit{50.0} & 65.0 & & 65.0 & & \textit{65.0} \\
    \rowcolor{ourscolor}[1pt][1pt]\textbf{GuidedVTLA}~\pub{This paper} & \textbf{100.0} & & \textbf{65.0} & & \textit{\textbf{55.0}} & \textbf{80.0} & & \textbf{75.0} & & \textit{\textbf{60.0}} & \textbf{90.0} & & \textbf{85.0} & & \textit{\textbf{85.0}} \\
    \hline
    \multicolumn{16}{c}{\textbf{Multi-Stage Contact-Rich Tasks on Single-Arm Flexiv Robot}}\\
    \hline
    \rowcolor{singlecolor!15}
    \cellcolor{white}\multirow{2}{*}{\textbf{Methods}} &
    \multicolumn{5}{c}{\textbf{Pick and Insert Plug}} &
    \multicolumn{5}{c}{\textbf{Gears Assembly}} &
    \multicolumn{5}{c}{\textbf{Pick and Insert Bulb}}\\
    \cmidrule(lr){2-6}\cmidrule(lr){7-11}\cmidrule(lr){12-16}
    \noalign{\vskip -0.6mm}
    & \makecell{Grasp\\Plug} & \singlearrow & \makecell{Align\\Plug} & \singlearrow & \makecell{Insert\\Plug}
    & \makecell{Grasp\\Gears} & \singlearrow & \makecell{First\\Gear} & \singlearrow & \makecell{Second\\Gear}
    & \makecell{Grasp\\Bulb} & \singlearrow & \makecell{Align\\Bulb} & \singlearrow & \makecell{Insert\\Bulb}\\
    \hline
    \rowcolor{freegroupcolor}
    \multicolumn{16}{c}{\strut\textit{Tactile-free methods}}\\
    ACT~\pub{RSS2023} & 20.0 & & 5.0 & & \textit{0.0} & 10.0 & & 0.0 & & \textit{0.0} & 10.0 & & 0.0 & & \textit{0.0} \\
    $\pi_{\raisebox{-0.15ex}{\scalebox{0.60}{$0.5$}}}$~\pub{CoRL2025} & \textbf{100.0} & & 65.0 & & \textit{60.0} & \textbf{100.0} & & 60.0 & & \textit{60.0} & \textbf{100.0} & & 55.0 & & \textit{45.0} \\
    \hline
    \rowcolor{vtagroupcolor}
    \multicolumn{16}{c}{\strut\textit{Visuo-tactile-action models}}\\
    RDP~\pub{RSS2025} & 60.0 & & 40.0 & & \textit{20.0} & 50.0 & & 15.0 & & \textit{10.0} & 55.0 & & 25.0 & & \textit{10.0} \\
    ViTacMotor~\pub{ECCV2026} & 30.0 & & 10.0 & & \textit{5.0} & 20.0 & & 5.0 & & \textit{0.0} & 35.0 & & 15.0 & & \textit{15.0} \\
    \hline
    \rowcolor{vtlagroupcolor}
    \multicolumn{16}{c}{\strut\textit{Visuo-tactile-language-action models}}\\
    TacVLA~\pub{IROS2026} & \textbf{100.0} & & 75.0 & & \textit{70.0} & \textbf{100.0} & & 70.0 & & \textit{65.0} & \textbf{100.0} & & \textbf{65.0} & & \textit{\textbf{60.0}} \\
    ForceVLA~\pub{NIPS2025} & 90.0 & & 65.0 & & \textit{55.0} & 85.0 & & 55.0 & & \textit{50.0} & 90.0 & & 45.0 & & \textit{45.0} \\
    \rowcolor{ourscolor}[1pt][1pt]\textbf{GuidedVTLA}~\pub{This paper} & \textbf{100.0} & & \textbf{80.0} & & \textit{\textbf{80.0}} & 95.0 & & \textbf{80.0} & & \textit{\textbf{75.0}} & \textbf{100.0} & & 60.0 & & \textit{\textbf{60.0}} \\
    \hline
  \end{tabular}}
  \label{tab:comparison_with_arrows_smallpub}
\end{table*}

\subsection{Fast Action Expert with Tactile-aware  Action Spectrum Refinement}
\label{sec:refinement}

Most existing methods execute generated action chunks open-loop, limiting their ability to react to intra-chunk contact events.
To close the loop, existing slow-fast methods use real-time tactile feedback to refine action chunks during execution, but lack explicit contact-stage guidance.
To address this limitation, we introduce a tactile-aware fast action expert that uses temporal tactile feedback for refinement, with shared proactive guidance modulating refinement strength.
Furthermore, we observe that action trajectory energy is predominantly concentrated in low-frequency modes, which motivates us to perform action refinement in a low-frequency subspace rather than directly in the time domain.

\providecommand{\pub}[1]{{\color{gray}\tiny[#1]}}

\textbf{Spectral Property of Action Trajectories.}
To explore the spectral properties of action trajectories across {contact stages},
we conduct an analytical experiment on two robotic platforms during multi-stage contact-rich tasks, as shown in Fig.~\ref{Fig_4}.
Figure ~\ref{Fig_4}(a) shows the temporal curves of the joint positions of two robotic arms, partitioned into contact and non-contact stages.
We sample action chunks from each {contact stage}, with the corresponding 3D trajectories shown in Fig.~\ref{Fig_4}(b), and analyze their spectral properties in Fig.~\ref{Fig_4}(c).
Across contact and non-contact stages, the spectrum mainly concentrates in the \textit{low-frequency subspace}.
 This pattern agrees with smooth action trajectories, motivating refinement in a low-frequency subspace.

\textbf{Temporal Tactile Encoding for Reactive Feedback.}
The fast expert tracks changes in contact over the most recent $N$ tactile observations.
Cumulative motion fields preserve the magnitude and direction of local deformations,
which the scalar summaries for proactive guidance cannot fully capture.
At time $t$, the spatial encoder $E_{\mathrm{s}}$ extracts features from each field in this window.
A temporal convolutional network $\mathrm{TAgg}$ then produces one feature vector
$\mathbf{z}_{t,j}$ per frame, where $j=1,\ldots,N$ indexes the frames from oldest to newest.
\mbox{A gated recurrent unit (GRU) aggregates these features within the window.}
\begin{equation}
       \vspace{-1mm}
\label{eq:tacenc}
\begin{gathered}
(\mathbf{z}_{t,1},\ldots,\mathbf{z}_{t,N})
= \mathrm{TAgg}\big([E_{\mathrm{s}}(\mathbf{M}^{\mathrm{cumu}}_i)]_{i=t-N+1}^{t}\big),\\[2pt]
\mathbf{h}_{t,j}=\mathrm{GRU}(\mathbf{h}_{t,j-1},\mathbf{z}_{t,j}),\qquad
\mathbf{T}^{\mathrm{rea}}_t=\mathbf{h}_{t,N}\in\mathbb{R}^{d_r}.
\end{gathered}
\end{equation}
The final GRU state serves as the reactive tactile embedding $\mathbf{T}^{\mathrm{rea}}_t$.
We concatenate this embedding with the proprioceptive state $\mathbf{p}_t$ to predict
the spectral correction in Eq.~\ref{eq:coef}.

\textbf{Tactile-Aware Action Spectral Refinement.}
The fast expert uses reactive tactile feedback to refine
low-frequency action components, with shared guidance
modulating refinement strength, as shown in
Fig.~\ref{Fig_2}(c).
We first apply a DCT along the temporal axis of each
action dimension:
       \vspace{-1mm}
  \begin{equation}
  \label{eq:dct}
  \mathbf{C}^{\mathrm{base}}_t
  =
  \mathrm{DCT}\big(
  \mathrm{sg}(\mathbf{A}^{\mathrm{base}}_t)
  \big)
  \in\mathbb{R}^{H_a\times d_a},
  \end{equation}
where $\mathrm{sg}(\cdot)$ blocks gradients through the
base action chunk, and rows index frequency modes
from low to high. An MLP $G$ predicts additive refinement coefficients
for the lowest $M<H_a$ modes:
  \begin{equation}
  \label{eq:coef}
  \Delta\mathbf{c}_t
  =
  G\big(
  [\mathbf{T}^{\mathrm{rea}}_t;\mathbf{p}_t]
  \big)
  \in\mathbb{R}^{M\times d_a},
  \end{equation}
The  shared proactive tactile guidance controls the refinement strength through a scalar contact gate:
  \begin{equation}
  \label{eq:contact_gate}
  g_t^R
  =
  \sigma\!\left(
  \mathbf{W}_g\mathbf{T}^{\mathrm{pro}}_t+b_g
  \right)
  \in(0,1),
  \end{equation}
where $\sigma$ is sigmoid function and
$\mathbf{W}_g,b_g$ are parameters.
We add the gated refinement coefficients to the lowest $M$ modes of the base spectrum,
preserve the remaining modes, and reconstruct the action:
  \begin{equation}
  \label{eq:refine}
  \hat{\mathbf{C}}_t[k]
  =
  \begin{cases}
  \mathbf{C}^{\mathrm{base}}_t[k]
  +g_t^R\Delta\mathbf{c}_t[k],
  & 0\leq k<M,\\[2pt]
  \mathbf{C}^{\mathrm{base}}_t[k],
  & M\leq k<H_a,
  \end{cases}
  \qquad
  \hat{\mathbf{A}}_t
  =
  \mathrm{IDCT}(\hat{\mathbf{C}}_t).
  \end{equation}
 Here, $[k]$ indexes frequency modes, with $k=0$
  denoting the constant mode, and $\hat{\mathbf{C}}_t,
  \hat{\mathbf{A}}_t\in\mathbb{R}^{H_a\times d_a}$
  are the refined spectrum and action chunk, respectively.
  Using only $M$ low-frequency modes promotes temporally smooth
  refinement within each chunk while requiring just
  $M\times d_a$ predicted coefficients.

  \providecommand{\rkone}[1]{\textcolor{tablered}{\textbf{#1}}}
  \providecommand{\rktwo}[1]{\textcolor{tableblue}{\textbf{#1}}}
  \providecommand{\gain}[1]{\textcolor{tablegreen}{\textbf{#1}}}

\begin{table}[t]
  \centering
  \vspace{10pt}
  \setlength{\arrayrulewidth}{1.0pt}
  \setlength{\tabcolsep}{1.5pt}
  \renewcommand\arraystretch{1.05}
  \definecolor{ourscolor}{HTML}{EEF2FB}
  \definecolor{simfreegroup}{HTML}{F2F2F2}
  \definecolor{simvtagroup}{HTML}{F2F2F2}
  \definecolor{simvtlagroup}{HTML}{F2F2F2}
  \captionsetup{labelfont={bf,color=black}}
  \caption{{Quantitative comparison on UniVTAC, grouped by input modality.} Avg. [1--6] covers the first six tasks; Avg. [1--8] covers all eight. The \rkone{best} and \rktwo{second-best} results are highlighted.}
  \label{tab:univtac_fair_avg}
  \fontsize{8}{9.6}\selectfont
  \begin{tabularx}{\linewidth}{l *{10}{Y}}
    \hline
    \textbf{Methods} &
    \makecell{Lift\\Bottle} & \makecell{Pull-out\\Key} & \makecell{Lift\\Can} &
    \makecell{Put Bottle\\in Shelf} & \makecell{Insert\\Hole} & \makecell{Insert\\Tube} &
    \makecell{Insert\\HDMI} & \makecell{Grasp\\Classify} &
    \makecell{\textbf{Avg.}\\\textbf{[1--6]}} & \makecell{\textbf{Avg.}\\\textbf{[1--8]}}\\
    \hline
    \rowcolor{simfreegroup}\multicolumn{11}{c}{\strut\textit{Tactile-free methods}}\\
    ACT~\pub{RSS2023} & 25.0 & 32.0 & 43.0 & 20.0 & 10.0 & 83.0 & 15.0 & 44.0 & 35.5 & 34.0 \\
    $\pi_{0.5}$ (\textit{Base})~\pub{CoRL2025} & \rkone{100.0} & 35.0 & 6.0 & 34.0 & 25.0 & 74.0 & 8.0 & 49.0 & 45.7 & 41.4 \\
    \rowcolor{simvtagroup}\multicolumn{11}{c}{\strut\textit{Visuo-tactile-action models}}\\
    ViTaL~\pub{ICRA2025} & 72.0 & 47.0 & 8.0 & 32.0 & 25.0 & 34.0 & 6.0 & \rkone{100.0} & 36.3 & 40.5 \\
    UniVTAC-ACT~\pub{CoRL2026} & 65.0 & 41.0 & 20.0 & 30.0 & 40.0 & 68.0 & \rkone{28.0} & \rkone{100.0} & 44.0 & 49.0 \\
    \rowcolor{simvtlagroup}\multicolumn{11}{c}{\strut\textit{Visuo-tactile-language-action models}}\\
    Tactile-VLA~\pub{arXiv2026} & \rktwo{97.0} & 32.0 & 15.0 & 10.0 & 41.0 & 56.0 & -- & -- & 41.8 & -- \\
    FTP-1~\pub{CoRL2026} & \rktwo{97.0} & 48.0 & \rktwo{65.0} & 47.0 & \rktwo{64.0} & 79.0 & 16.0 & \rktwo{99.0} & 66.7 & \rktwo{64.4} \\
    TacFiLM~\pub{ECCV2026} & 87.0 & \rktwo{73.0} & 44.0 & \rktwo{56.0} & 58.0 & \rktwo{91.0} & 18.0 & 60.0 & \rktwo{68.2} & 60.9 \\
    \rowcolor{ourscolor}\textbf{GuidedVTLA}~\pub{This paper} & 75.0 & \rkone{99.0} & \rkone{76.0} & \rkone{66.0} & \rkone{96.0} & \rkone{97.0} & \rktwo{21.0} & 74.0 & \rkone{84.8} & \rkone{75.5} \\
    \rowcolor{ourscolor}\textit{vs. best baseline} & \gain{$-25.0$} & \gain{$+26.0$} & \gain{$+11.0$} & \gain{$+10.0$} & \gain{$+32.0$} & \gain{$+6.0$} & \gain{$-7.0$} & \gain{$-26.0$} & \gain{$+16.7$} & \gain{$+11.1$} \\
    \rowcolor{ourscolor}\textit{vs. Base Model} & \gain{$-25.0$} & \gain{$+64.0$} & \gain{$+70.0$} & \gain{$+32.0$} & \gain{$+71.0$} & \gain{$+23.0$} & \gain{$+13.0$} & \gain{$+25.0$} & \gain{$+39.2$} & \gain{$+34.1$} \\
    \hline
  \end{tabularx}
\end{table}

       \vspace{-2mm}
\section{Experimental Results}
       \vspace{-2mm}

\subsection{Experimental Setup}
\label{sec4.1}

\textbf{Training Details.}
GuidedVTLA is built on PaliGemma with a Gemma-based action expert. The slow and fast experts are trained jointly with $\mathcal{L}=\mathcal{L}_{\text{flow}}+\mathcal{L}_{\text{fast}}$, where $\mathcal{L}_{\text{flow}}$ optimizes flow matching on the action chunk and $\mathcal{L}_{\text{fast}}=\lVert\hat{\mathbf{A}}_t-\mathbf{A}_t\rVert_2^2$ regresses the refined chunk. We train each task for $20\text{k}$ steps on 4 NVIDIA A800 GPUs, with batch size of $64$, learning rate  $5\times10^{-5}$. The details of the configuration are provided in the appendix \ref{sec: Implementation and Training Details}.

\textbf{Real-World and Simulation Experimental Setup.}
For real-world evaluation, we evaluate on two robotic platforms: a dual-arm ALOHA robot and a single-arm Flexiv robot, both equipped with optical tactile sensors and multi-view cameras [See Fig.~\ref{Fig_5}(a)]. We design six multi-stage contact-rich tasks across the two embodiments, including \textit{Cylinder Cleaning and Collection}, \textit{Fragile Fruits Collection}, \textit{Fragile Chips Collection}, \textit{Plug Insertion}, \textit{Gear Assembly} and \textit{USB Bulb Insertion} [See Fig.~\ref{Fig_5}(b)]. The details of tasks are provided in the appendix \ref{sec: Real-world Experimental Setup}.
For simulation, we evaluate on a simulated visuo-tactile manipulation benchmark UniVTAC \citep{chen2026univtac} across eight contact-rich tasks (\textit{e.g.} insert tube and insert hole).  Task details are provided in Appendix \ref{sec: Simulation Experimental Setup}.

\noindent\textbf{Baselines.}
We compare GuidedVTLA with (1) Tactile-free models: ACT \citep{zhao2023learning} and  $\pi_{0.5}$  \citep{intelligence2025pi05}, (2) VTA models: RDP \citep{xue2025reactive}, ViTacMotor \citep{xu2026seeing}, (3) VTLA models: TacVLA \citep{zhang2026tacvla}, ForceVLA \citep{yu2025forcevla}.
For TacVLA, as the code is not publicly available, we reproduce it based on  $\pi_{0.5}$. For ForceVLA, we replace the force input with tactile input to form a VTLA model.
For simulation, we additionally compare against Tactile-VLA \citep{huang2025tactile}, FTP-1 \citep{yuan2026ftp}, UniVTAC-ACT \citep{chen2026univtac}, {TacFiLM \citep{morissette2026tactile}, and ViTAL \citep{george2025vital}}.

\vspace{-2mm}
\subsection{Comparison Results}
\vspace{-1mm}
\textbf{Comparison on Real-world Tasks.}
Table \ref{tab:comparison_with_arrows_smallpub} compares GuidedVTLA with baselines on real-world tasks.
Visual-only policies struggle with fragile object collection and precision assembly due to missing force perception and visual occlusions.
Though visuo-tactile methods incorporate touch, {contact-agnostic execution may be affected by irrelevant tactile fluctuations during non-contact phases}, impairing action generation and refinement.
While VTLA models achieve robust initial grasping leveraging pre-trained priors, their open-loop chunk execution cannot compensate for intra-chunk slip, accumulating errors during precision insertion. Besides, {they lack explicit contact-stage guidance for adapting action strategies}.
In contrast, GuidedVTLA achieves superior performance by harnessing tactile dynamics for proactive {contact-stage awareness} and temporal touch for reactive spectrum-based action refinement.

\textbf{Comparison on Simulation Tasks.}
We further benchmark GuidedVTLA against other methods on the UniVTAC benchmark in Tab.~\ref{tab:univtac_fair_avg}. GuidedVTLA achieves the highest average success rate and the best performance on five tasks. Notably, on \textit{Insert Hole} and \textit{Insert Tube}, which involve contact-state transitions and require continuous pose adjustment, GuidedVTLA substantially outperforms the baselines by combining {contact-stage guidance} with high-frequency tactile feedback.
\par\WFclear

\subsection{Ablation Study and Discussion}

\begin{table}[t]
               \vspace{-2mm}
  \definecolor{ourscolor}{HTML}{EEF2FB}
  \setlength{\arrayrulewidth}{0.9pt}
  \renewcommand\arraystretch{1.2}
  \centering
  \scriptsize
  \setlength{\tabcolsep}{3pt}
  \begin{minipage}[t]{0.32\linewidth}
    \centering
    \captionsetup{labelfont={bf,color=black},textfont={color=black}}
    \caption{Ablation study of the GuidedVTLA components.}

    \label{tab:ablation}
  \end{minipage}\hfill
  \begin{minipage}[t]{0.33\linewidth}
    \centering
    \captionsetup{labelfont={bf,color=black},textfont={color=black}}
    \caption{Impact of proactive tactile guidance on both experts.}

    \label{tab:inject}
  \end{minipage}\hfill
  \begin{minipage}[t]{0.32\linewidth}
    \centering
    \caption{Effectiveness of low-frequency tactile refinement.}

    \label{tab:space}
  \end{minipage}
  \par\vspace{-2mm}\noindent
  \begin{minipage}[t]{0.32\linewidth}
    \vspace{0pt}\centering
    \setlength{\tabcolsep}{1pt}
    \fontsize{8}{9.6}\selectfont\setlength{\tabcolsep}{1pt}\renewcommand{\arraystretch}{1.65}\begin{tabularx}{\linewidth}[t]{@{}ccc|YY@{}}
      \Xhline{1pt}
      \makecell{Base} & \makecell{TA-\\Slow} & \makecell{TA-\\Fast}
      & \makecell{Gears\\Assembly} & \makecell{Fruits\\Collection} \\
      \hline
      \ding{51} &           &           & 60.0 & 40.0 \\
      \ding{51} & \ding{51} &           & 70.0 & 45.0 \\
      \ding{51} &           & \ding{51} & 65.0 & 55.0 \\
      \hline
      \rowcolor{ourscolor}
      \ding{51} & \ding{51} & \ding{51} & \textbf{75.0} & \textbf{60.0} \\
      \Xhline{1pt}
    \end{tabularx}
  \end{minipage}\hfill
  \begin{minipage}[t]{0.33\linewidth}
    \vspace{0pt}\centering
    \setlength{\tabcolsep}{1pt}
    \fontsize{8}{9.6}\selectfont\setlength{\tabcolsep}{1pt}\renewcommand{\arraystretch}{1.65}\begin{tabularx}{\linewidth}[t]{@{}cc|YY@{}}
      \Xhline{1pt}
      \makecell{$\mathbf{T}^{\mathrm{pro}}\!\rightarrow$\\Slow}
      & \makecell{$\mathbf{T}^{\mathrm{pro}}\!\rightarrow$\\Fast}
      & \makecell{Gears\\Assembly} & \makecell{Fruits\\Collection} \\
      \hline
                &           & 50.0 & 45.0 \\
      \ding{51} &           & 60.0 & 45.0 \\
                & \ding{51} & 65.0 & 50.0 \\
      \hline
      \rowcolor{ourscolor}
      \ding{51} & \ding{51} & \textbf{75.0} & \textbf{60.0} \\
      \Xhline{1pt}
    \end{tabularx}
  \end{minipage}\hfill
  \begin{minipage}[t]{0.32\linewidth}
    \vspace{0pt}\centering
    \fontsize{8}{9.6}\selectfont\setlength{\tabcolsep}{1pt}\renewcommand{\arraystretch}{1.65}\begin{tabularx}{\linewidth}[t]{@{}l|YY@{}}
      \Xhline{1pt}
      \makecell[l]{Refinement\\Space} & \makecell{Gear\\Assembly}
      & \makecell{Fruits\\Collection} \\
      \hline
      w/o Refinement    & 65.0 & 50.0 \\
      Time Domain       & 40.0 & 45.0  \\
      Freq., Full Band  & 60.0 & 55.0  \\
      \hline
      \rowcolor{ourscolor}
      \textbf{Freq., Low Band} & \textbf{75.0} & \textbf{60.0} \\
      \Xhline{1pt}
    \end{tabularx}
  \end{minipage}

\par\vspace{10pt}
\begingroup\captionsetup{type=figure}
  \setlength{\abovecaptionskip}{0pt}
  \setlength{\belowcaptionskip}{0pt}
  \captionsetup{skip=2pt}
  \centering
  \begin{minipage}[t]{0.43\linewidth}
    \centering
    \includegraphics[width=\linewidth]{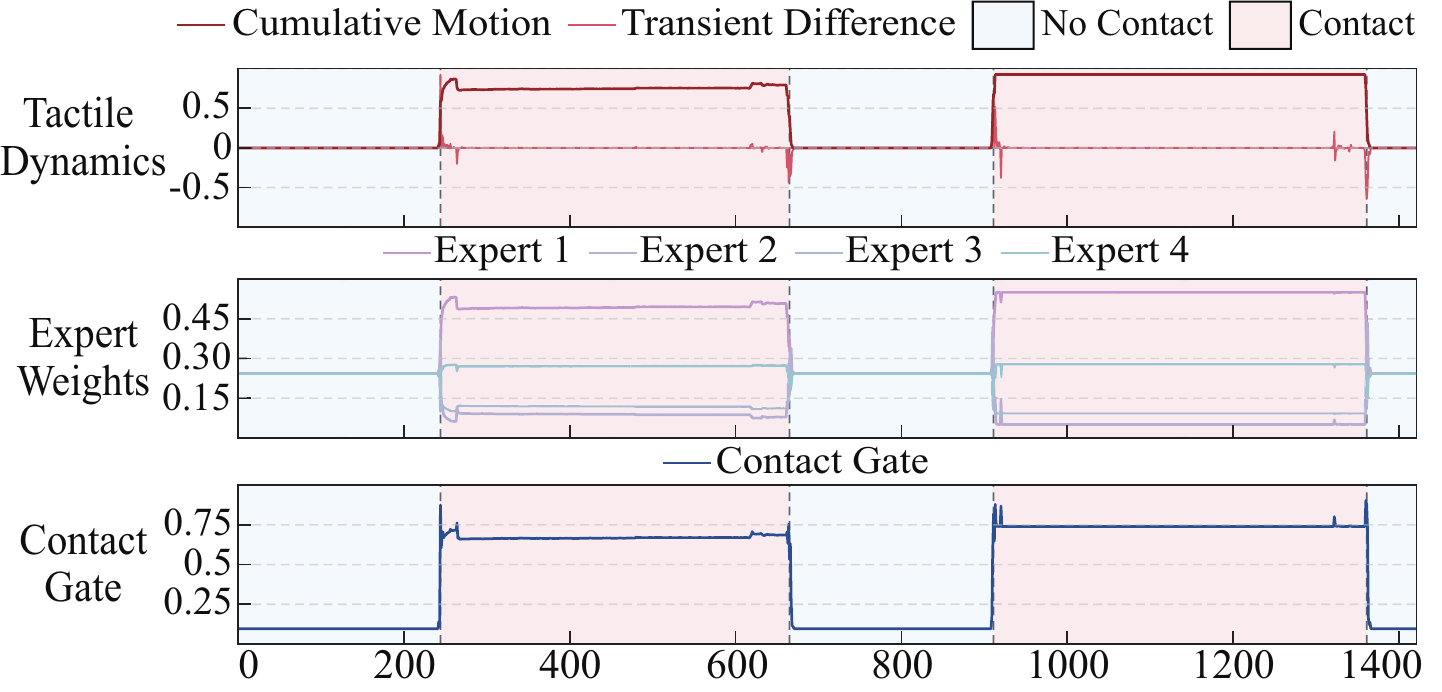}
    \captionsetup{labelfont={bf,color=black}}
   \caption{{Effectiveness of tactile dynamics in guiding both experts for stage awareness.}}
    \label{Fig_6}
  \end{minipage}
  \hfill
  \begin{minipage}[t]{0.55\linewidth}
    \centering
    \includegraphics[width=\linewidth]{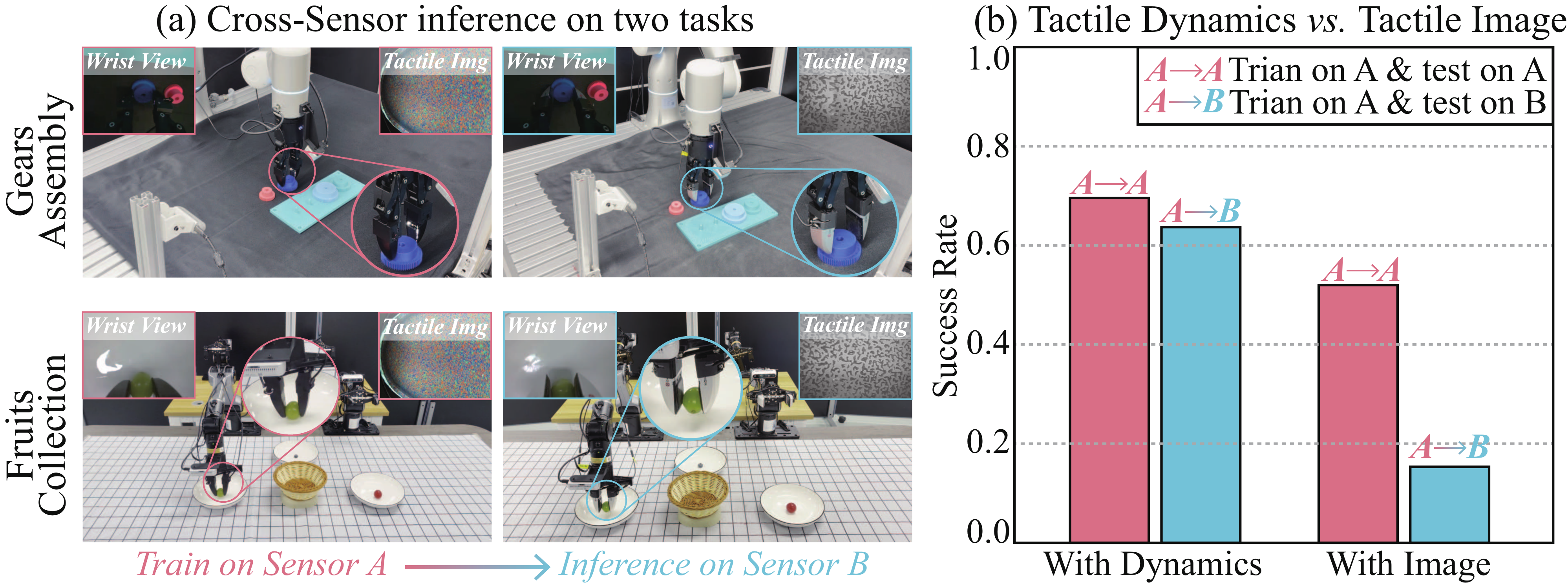}
    \captionsetup{labelfont={bf,color=black}}
   \caption{{Cross-sensor universality of tactile dynamics \textit{vs.} tactile images on \textit{Gears Asm.} \& \textit{Fruits Collection}.}}
    \label{Fig_7}
  \end{minipage}
     \vspace{-1mm}
\endgroup
\end{table}

\textbf{How Does the Tactile-Aware Slow Expert Facilitate Action Generation?}
We validate the role of the tactile-aware slow expert in action generation.
Table \ref{tab:ablation} shows that removing the tactile-aware MoE layer from the slow expert reduces success rates on gears assembly and fruits collection.
Both tasks involve multiple contact stages and transitions. {This drop supports tactile guidance for contact-aware action generation.}

\textbf{How Does the Tactile-Aware Fast Expert Improve Contact-Rich Manipulation?}
 Table ~\ref{tab:ablation} shows that removing the fast expert likewise causes a drop in success rate.
The primary role of fast expert is to refine the action chunk generated by the slow expert from streaming tactile feedback during execution.
Without it, the action chunk is executed in an open-loop manner without online adjustment to dynamic contact changes.
Consequently, the robot struggles with delicate contact adaptations, such as adjusting the gripper pose upon gear misalignment or modulating the gripper width based on  force when grasping fragile fruits, which demonstrates the necessity of the fast expert for action refinement.

\textbf{How Do Tactile Dynamics Guide Action Generation and Refinement?}
Table ~\ref{tab:inject} shows that ablating the guidance from either end, by reverting the slow expert to standard MoE routing or by removing the tactile gating of the fast expert, consistently degrades performance.
Figure ~\ref{Fig_6} visualizes the trajectories of the tactile dynamics along with the expert weights of the slow expert and the gating of the fast expert during gear assembly. {The routing weights and gate values vary with contact-stage transitions, supporting their role in contact-aware action generation and refinement.}

\textbf{Cross-Sensor Universality of the Tactile Dynamics.}
We further discuss the cross-sensor universality of tactile dynamics. Figure \ref{Fig_7} shows that our model trained with tactile sensor A \citep{NeoteSensor} performs well on sensor B \citep{DaimonSensor}, with only a minor drop in success rate. In contrast, replacing the tactile dynamics with raw images for proactive guidance and reactive refinement degrades performance, supporting cross-sensor generalization.

\textbf{Why Refine in Frequency Domain Rather than in Time Domain?}
Table~\ref{tab:space} compares different refinement spaces. All variants retain the slow-fast dual-expert framework, with \textit{w/o Refinement} fixing the contact gate $g_t^{R}$ to zero during both training and inference. Time-domain refinement performs worse than no refinement, possibly because unconstrained updates introduce rapid temporal variations and trajectory jitter during contact. Low-frequency refinement achieves the best performance on both tasks, outperforming full-band spectral refinement. These results demonstrate the effectiveness of restricting refinement bandwidth, consistent with its role in discouraging high-frequency fluctuations and promoting temporal smoothness.

\section{Conclusion}
We propose GuidedVTLA, a slow-fast VTLA that unifies proactive tactile guidance with reactive tactile refinement. Cumulative tactile motion and its transient differences jointly provide stage guidance for both experts: the slow expert adapts execution strategies through a stage-aware MoE, while the fast expert refines actions using temporal tactile feedback. Refinement operates in a compact low-frequency subspace to improve efficiency and promote temporal smoothness. Extensive experiments demonstrate the superior performance and robustness of the proposed method.

\subsection*{AI use statement}
We only used AI to polish and correct the text and grammar in the main text.

\clearpage
\bibliographystyle{plainnat}
\bibliography{main_v3}

@String(ICRA ={IEEE international conference on robotics and automation})

@String(ICRA ={ICRA})

@inproceedings{zhao2023learning,
  title={{Learning Fine-Grained Bimanual Manipulation with Low-Cost Hardware}},
  author={Zhao, Tony Z. and Kumar, Vikash and Levine, Sergey and Finn, Chelsea},
  booktitle={Proceedings of Robotics: Science and Systems},
  year={2023},
  address={Daegu, Republic of Korea},
  month=jul,
  doi={10.15607/RSS.2023.XIX.016},
  url={https://www.roboticsproceedings.org/rss19/p016.html}
}

@inproceedings{brohan2022rt,
  title={{RT-1: Robotics Transformer for Real-World Control at Scale}},
  author={Brohan, Anthony and Brown, Noah and Carbajal, Justice and Chebotar, Yevgen and Dabis, Joseph and Finn, Chelsea and Gopalakrishnan, Keerthana and Hausman, Karol and Herzog, Alex and Hsu, Jasmine and Ibarz, Julian and Ichter, Brian and Irpan, Alex and Jackson, Tomas and Jesmonth, Sally and Joshi, Nikhil J and Julian, Ryan and Kalashnikov, Dmitry and Kuang, Yuheng and Leal, Isabel and Lee, Kuang-Huei and Levine, Sergey and Lu, Yao and Malla, Utsav and Manjunath, Deeksha and Mordatch, Igor and Nachum, Ofir and Parada, Carolina and Peralta, Jodilyn and Perez, Emily and Pertsch, Karl and Quiambao, Jornell and Rao, Kanishka and Ryoo, Michael S and Salazar, Grecia and Sanketi, Pannag and Sayed, Kevin and Singh, Jaspiar and Sontakke, Sumedh and Stone, Austin and Tan, Clayton and Tran, Huong and Vanhoucke, Vincent and Vega, Steve and Vuong, Quan and Xia, Fei and Xiao, Ted and Xu, Peng and Xu, Sichun and Yu, Tianhe and Zitkovich, Brianna},
  booktitle={Proceedings of Robotics: Science and Systems},
  year={2023},
  address={Daegu, Republic of Korea},
  month=jul,
  doi={10.15607/RSS.2023.XIX.025},
  url={https://www.roboticsproceedings.org/rss19/p025.html}
}

@inproceedings{kim2024openvla,
  title={{OpenVLA: An Open-Source Vision-Language-Action Model}},
  author={Kim, Moo Jin and Pertsch, Karl and Karamcheti, Siddharth and Xiao, Ted and Balakrishna, Ashwin and Nair, Suraj and Rafailov, Rafael and Foster, Ethan and Sanketi, Pannag and Vuong, Quan and Kollar, Thomas and Burchfiel, Benjamin and Tedrake, Russ and Sadigh, Dorsa and Levine, Sergey and Liang, Percy and Finn, Chelsea},
  booktitle={Proceedings of The 8th Conference on Robot Learning},
  year={2025},
  volume={270},
  pages={2679--2713},
  series={Proceedings of Machine Learning Research},
  publisher={PMLR},
  url={https://proceedings.mlr.press/v270/kim25c.html}
}

@inproceedings{kim2025fine,
  title={{Fine-Tuning Vision-Language-Action Models: Optimizing Speed and Success}},
  author={Kim, Moo Jin and Finn, Chelsea and Liang, Percy},
  booktitle={Proceedings of Robotics: Science and Systems},
  year={2025},
  address={Los Angeles, CA, USA},
  month=jun,
  doi={10.15607/RSS.2025.XXI.017},
  url={https://www.roboticsproceedings.org/rss21/p017.html}
}

@article{zhao2024aloha,
  title={Aloha unleashed: A simple recipe for robot dexterity},
  author={Zhao, Tony Z and Tompson, Jonathan and Driess, Danny and Florence, Pete and Ghasemipour, Kamyar and Finn, Chelsea and Wahid, Ayzaan},
  journal={arXiv preprint arXiv:2410.13126},
  year={2024}
}

@article{chi2025diffusion,
  title={Diffusion policy: Visuomotor policy learning via action diffusion},
  author={Chi, Cheng and Xu, Zhenjia and Feng, Siyuan and Cousineau, Eric and Du, Yilun and Burchfiel, Benjamin and Tedrake, Russ and Song, Shuran},
  journal={The International Journal of Robotics Research},
  volume={44},
  number={10-11},
  pages={1684--1704},
  year={2025},
  publisher={Sage Publications Sage UK: London, England}
}

@article{ge2025vggt,
  title={VGGT-DP: Generalizable Robot Control via Vision Foundation Models},
  author={Ge, Shijia and Zhang, Yinxin and Xie, Shuzhao and Zhang, Weixiang and Zhou, Mingcai and Wang, Zhi},
  journal={arXiv preprint arXiv:2509.18778},
  year={2025}
}

@article{tang2025visual,
  title={Visual-Geometry Diffusion Policy: Robust Generalization via Complementarity-Aware Multimodal Fusion},
  author={Tang, Yikai and Geng, Haoran and Zang, Sheng and Abbeel, Pieter and Malik, Jitendra},
  journal={arXiv preprint arXiv:2511.22445},
  year={2025}
}

@article{cheng2025moe,
  title={MoE-DP: An MoE-Enhanced Diffusion Policy for Robust Long-Horizon Robotic Manipulation with Skill Decomposition and Failure Recovery},
  author={Cheng, Baiye and Liang, Tianhai and Huang, Suning and Shao, Maanping and Zhang, Feihong and Xu, Botian and Xue, Zhengrong and Xu, Huazhe},
  journal={arXiv preprint arXiv:2511.05007},
  year={2025}
}

@inproceedings{intelligence2025pi05,
  title={{$\pi_{0.5}$: a Vision-Language-Action Model with Open-World Generalization}},
  author={Black, Kevin and Brown, Noah and Darpinian, James and Dhabalia, Karan and Driess, Danny and Esmail, Adnan and Equi, Michael and Finn, Chelsea and Fusai, Niccolo and Galliker, Manuel Y. and Ghosh, Dibya and Groom, Lachy and Hausman, Karol and Ichter, Brian and Jakubczak, Szymon and Jones, Tim and Ke, Liyiming and LeBlanc, Devin and Levine, Sergey and Li-Bell, Adrian and Mothukuri, Mohith and Nair, Suraj and Pertsch, Karl and Ren, Allen Z. and Shi, Lucy Xiaoyang and Smith, Laura and Springenberg, Jost Tobias and Stachowicz, Kyle and Tanner, James and Vuong, Quan and Walke, Homer and Walling, Anna and Wang, Haohuan and Yu, Lili and Zhilinsky, Ury},
  booktitle={Proceedings of The 9th Conference on Robot Learning},
  year={2025},
  volume={305},
  pages={17--40},
  series={Proceedings of Machine Learning Research},
  publisher={PMLR},
  url={https://proceedings.mlr.press/v305/black25a.html}
}

@inproceedings{liu2025rdt,
  title={Rdt-1b: a diffusion foundation model for bimanual manipulation},
  author={Liu, Songming and Wu, Lingxuan and Li, Bangguo and Tan, Hengkai and Chen, Huayu and Wang, Zhengyi and Xu, Ke and Su, Hang and Zhu, Jun},
  booktitle={International Conference on Learning Representations},
  volume={2025},
  pages={29982--30009},
  year={2025}
}

@article{ni2025vo,
  title={VO-DP: Semantic-Geometric Adaptive Diffusion Policy for Vision-Only Robotic Manipulation},
  author={Ni, Zehao and He, Yonghao and Qian, Lingfeng and Mao, Jilei and Fu, Fa and Sui, Wei and Su, Hu and Peng, Junran and Wang, Zhipeng and He, Bin},
  journal={arXiv preprint arXiv:2510.15530},
  year={2025}
}

@inproceedings{ze2025generalizable,
  title={Generalizable humanoid manipulation with 3d diffusion policies},
  author={Ze, Yanjie and Chen, Zixuan and Wang, Wenhao and Chen, Tianyi and He, Xialin and Yuan, Ying and Peng, Xue Bin and Wu, Jiajun},
  booktitle={2025 IEEE/RSJ International Conference on Intelligent Robots and Systems (IROS)},
  pages={2873--2880},
  year={2025},
  organization={IEEE}
}

@inproceedings{ze20243d,
  title={{3D Diffusion Policy: Generalizable Visuomotor Policy Learning via Simple 3D Representations}},
  author={Ze, Yanjie and Zhang, Gu and Zhang, Kangning and Hu, Chenyuan and Wang, Muhan and Xu, Huazhe},
  booktitle={Proceedings of Robotics: Science and Systems},
  year={2024},
  address={Delft, Netherlands},
  month=jul,
  doi={10.15607/RSS.2024.XX.067},
  url={https://www.roboticsproceedings.org/rss20/p067.html}
}

@inproceedings{wang2024rise,
  title={Rise: 3d perception makes real-world robot imitation simple and effective},
  author={Wang, Chenxi and Fang, Hongjie and Fang, Hao-Shu and Lu, Cewu},
  booktitle={2024 IEEE/RSJ International Conference on Intelligent Robots and Systems (IROS)},
  pages={2870--2877},
  year={2024},
  organization={IEEE}
}

@article{gu2025tactilealoha,
  title={TactileAloha: Learning Bimanual Manipulation with Tactile Sensing},
  author={Gu, Ningquan and Kosuge, Kazuhiro and Hayashibe, Mitsuhiro},
  journal={IEEE Robotics and Automation Letters},
  year={2025},
  publisher={IEEE}
}

@inproceedings{xue2025reactive,
  title={{Reactive Diffusion Policy: Slow-Fast Visual-Tactile Policy Learning for Contact-Rich Manipulation}},
  author={Xue, Han and Ren, Jieji and Chen, Wendi and Zhang, Gu and Fang, Yuan and Gu, Guoying and Xu, Huazhe and Lu, Cewu},
  booktitle={Proceedings of Robotics: Science and Systems},
  year={2025},
  address={Los Angeles, CA, USA},
  month=jun,
  doi={10.15607/RSS.2025.XXI.052},
  url={https://www.roboticsproceedings.org/rss21/p052.html}
}

@article{wu2025freetacman,
  title={Freetacman: Robot-free visuo-tactile data collection system for contact-rich manipulation},
  author={Wu, Longyan and Yu, Checheng and Ren, Jieji and Chen, Li and Jiang, Yufei and Huang, Ran and Gu, Guoying and Li, Hongyang},
  journal={arXiv preprint arXiv:2506.01941},
  year={2025}
}

@article{li2025simultaneous,
  title={Simultaneous Tactile-Visual Perception for Learning Multimodal Robot Manipulation},
  author={Li, Yuyang and Chen, Yinghan and Zhao, Zihang and Li, Puhao and Liu, Tengyu and Huang, Siyuan and Zhu, Yixin},
  journal={arXiv preprint arXiv:2512.09851},
  year={2025}
}

@article{xu2025exumi,
  title={exUMI: Extensible Robot Teaching System with Action-aware Task-agnostic Tactile Representation},
  author={Xu, Yue and Wei, Litao and An, Pengyu and Zhang, Qingyu and Li, Yong-Lu},
  journal={arXiv preprint arXiv:2509.14688},
  year={2025}
}

@article{zhang2025vtla,
  title={Vtla: Vision-tactile-language-action model with preference learning for insertion manipulation},
  author={Zhang, Chaofan and Hao, Peng and Cao, Xiaoge and Hao, Xiaoshuai and Cui, Shaowei and Wang, Shuo},
  journal={arXiv preprint arXiv:2505.09577},
  year={2025}
}

@article{bi2025vla,
  title={Vla-touch: Enhancing vision-language-action models with dual-level tactile feedback},
  author={Bi, Jianxin and Ma, Kevin Yuchen and Hao, Ce and Shou, Mike Zheng and Soh, Harold},
  journal={arXiv preprint arXiv:2507.17294},
  year={2025}
}

@article{liu2025vitamin,
  title={Vitamin: Learning contact-rich tasks through robot-free visuo-tactile manipulation interface},
  author={Liu, Fangchen and Li, Chuanyu and Qin, Yihua and Xu, Jing and Abbeel, Pieter and Chen, Rui},
  journal={arXiv preprint arXiv:2504.06156},
  year={2025}
}

@inproceedings{george2025vital,
  title={Vital pretraining: Visuo-tactile pretraining for tactile and non-tactile manipulation policies},
  author={George, Abraham and Gano, Selam and Katragadda, Pranav and Farimani, Amir Barati},
  booktitle={2025 IEEE International Conference on Robotics and Automation (ICRA)},
  pages={258--264},
  year={2025},
  organization={IEEE}
}

@article{zhang2026touchguide,
  title={TouchGuide: Inference-Time Steering of Visuomotor Policies via Touch Guidance},
  author={Zhang, Zhemeng and Ma, Jiahua and Yang, Xincheng and Wen, Xin and Zhang, Yuzhi and Li, Boyan and Qin, Yiran and Liu, Jin and Zhao, Can and Kang, Li and others},
  journal={arXiv preprint arXiv:2601.20239},
  year={2026}
}

@inproceedings{li2022see,
  title={{See, Hear, and Feel: Smart Sensory Fusion for Robotic Manipulation}},
  author={Li, Hao and Zhang, Yizhi and Zhu, Junzhe and Wang, Shaoxiong and Lee, Michelle A and Xu, Huazhe and Adelson, Edward and Fei-Fei, Li and Gao, Ruohan and Wu, Jiajun},
  booktitle={Proceedings of The 6th Conference on Robot Learning},
  year={2023},
  volume={205},
  pages={1368--1378},
  series={Proceedings of Machine Learning Research},
  publisher={PMLR},
  url={https://proceedings.mlr.press/v205/li23c.html}
}

@article{huang2026tactile,
  title={Tactile-Force Alignment in Vision-Language-Action Models for Force-aware Manipulation},
  author={Huang, Yuzhe and Lin, Pei and Li, Wanlin and Li, Daohan and Li, Jiajun and Jiang, Jiaming and Xiao, Chenxi and Jiao, Ziyuan},
  journal={arXiv preprint arXiv:2601.20321},
  year={2026}
}

@article{huang2025vt,
  title={Vt-refine: Learning bimanual assembly with visuo-tactile feedback via simulation fine-tuning},
  author={Huang, Binghao and Xu, Jie and Akinola, Iretiayo and Yang, Wei and Sundaralingam, Balakumar and O'Flaherty, Rowland and Fox, Dieter and Wang, Xiaolong and Mousavian, Arsalan and Chao, Yu-Wei and others},
  journal={arXiv preprint arXiv:2510.14930},
  year={2025}
}

@article{li2025adaptive,
  title={Adaptive Visuo-Tactile Fusion with Predictive Force Attention for Dexterous Manipulation},
  author={Li, Jinzhou and Wu, Tianhao and Zhang, Jiyao and Chen, Zeyuan and Jin, Haotian and Wu, Mingdong and Shen, Yujun and Yang, Yaodong and Dong, Hao},
  journal={arXiv preprint arXiv:2505.13982},
  year={2025}
}

@article{zhu2025touch,
  title={Touch in the wild: Learning fine-grained manipulation with a portable visuo-tactile gripper},
  author={Zhu, Xinyue and Huang, Binghao and Li, Yunzhu},
  journal={arXiv preprint arXiv:2507.15062},
  year={2025}
}

@article{chen2025multi,
  title={Multi-Modal Manipulation via Multi-Modal Policy Consensus},
  author={Chen, Haonan and Xu, Jiaming and Chen, Hongyu and Hong, Kaiwen and Huang, Binghao and Liu, Chaoqi and Mao, Jiayuan and Li, Yunzhu and Du, Yilun and Driggs-Campbell, Katherine},
  journal={arXiv preprint arXiv:2509.23468},
  year={2025}
}

@inproceedings{huang20243d,
  title={{3D-ViTac: Learning Fine-Grained Manipulation with Visuo-Tactile Sensing}},
  author={Huang, Binghao and Wang, Yixuan and Yang, Xinyi and Luo, Yiyue and Li, Yunzhu},
  booktitle={Proceedings of The 8th Conference on Robot Learning},
  year={2025},
  volume={270},
  pages={2557--2578},
  series={Proceedings of Machine Learning Research},
  publisher={PMLR},
  url={https://proceedings.mlr.press/v270/huang25e.html}
}

@article{liu2025mla,
  title={Mla: A multisensory language-action model for multimodal understanding and forecasting in robotic manipulation},
  author={Liu, Zhuoyang and Liu, Jiaming and Xu, Jiadong and Han, Nuowei and Gu, Chenyang and Chen, Hao and Zhou, Kaichen and Zhang, Renrui and Hsieh, Kai Chin and Wu, Kun and others},
  journal={arXiv preprint arXiv:2509.26642},
  year={2025}
}

@article{chen2025implicitrdp,
  title={ImplicitRDP: An End-to-End Visual-Force Diffusion Policy with Structural Slow-Fast Learning},
  author={Chen, Wendi and Xue, Han and Wang, Yi and Zhou, Fangyuan and Lv, Jun and Jin, Yang and Tang, Shirun and Wen, Chuan and Lu, Cewu},
  journal={arXiv preprint arXiv:2512.10946},
  year={2025}
}

@article{yu2025forcevla,
  title={ForceVLA: Enhancing VLA Models with a Force-aware MoE for Contact-rich Manipulation},
  author={Yu, Jiawen and Liu, Hairuo and Yu, Qiaojun and Ren, Jieji and Hao, Ce and Ding, Haitong and Huang, Guangyu and Huang, Guofan and Song, Yan and Cai, Panpan and others},
  journal={arXiv preprint arXiv:2505.22159},
  year={2025}
}

@article{huang2025tactile,
  title={Tactile-VLA: unlocking vision-language-action model's physical knowledge for tactile generalization},
  author={Huang, Jialei and Wang, Shuo and Lin, Fanqi and Hu, Yihang and Wen, Chuan and Gao, Yang},
  journal={arXiv preprint arXiv:2507.09160},
  year={2025}
}

@article{team2026n_0_VTLA,
  title={$ N\_0 $-VTLA: Scaling Vision-Tactile-Language-Action Model with Latent Tactile Tokens},
  author={Team, NeoteAI and Fudan TEAI Team and others},
  journal={arXiv preprint arXiv:2607.23782},
  year={2026}
}

@inproceedings{liu2025factr,
  title={{FACTR: Force-Attending Curriculum Training for Contact-Rich Policy Learning}},
  author={Liu, Jason Jingzhou and Li, Yulong and Shaw, Kenneth and Tao, Tony and Salakhutdinov, Ruslan and Pathak, Deepak},
  booktitle={Proceedings of Robotics: Science and Systems},
  year={2025},
  address={Los Angeles, CA, USA},
  month=jun,
  doi={10.15607/RSS.2025.XXI.079},
  url={https://www.roboticsproceedings.org/rss21/p079.html}
}

@article{zhang2026vtla,
  title={Vtla: Vision-tactile-language-action model with preference learning for insertion manipulation},
  author={Zhang, Chaofan and Hao, Peng and Cao, Xiaoge and Hao, Xiaoshuai and Cui, Shaowei and Wang, Shuo},
  journal={Biomimetic Intelligence and Robotics},
  pages={100333},
  year={2026},
  publisher={Elsevier}
}

@article{he2025foar,
  title={FoAR: Force-Aware Reactive Policy for Contact-Rich Robotic Manipulation},
  author={He, Zihao and Fang, Hongjie and Chen, Jingjing and Fang, Hao-Shu and Lu, Cewu},
  journal={IEEE Robotics and Automation Letters},
  year={2025},
  publisher={IEEE}
}

@inproceedings{chen2022visuo,
  title={{Visuo-Tactile Transformers for Manipulation}},
  author={Chen, Yizhou and Sipos, Andrea and Van der Merwe, Mark and Fazeli, Nima},
  booktitle={Proceedings of The 6th Conference on Robot Learning},
  year={2023},
  volume={205},
  pages={2026--2040},
  series={Proceedings of Machine Learning Research},
  publisher={PMLR},
  url={https://proceedings.mlr.press/v205/chen23d.html}
}

@article{yuan2017gelsight,
  title={Gelsight: High-resolution robot tactile sensors for estimating geometry and force},
  author={Yuan, Wenzhen and Dong, Siyuan and Adelson, Edward H},
  journal={Sensors},
  volume={17},
  number={12},
  pages={2762},
  year={2017},
  publisher={MDPI}
}

@article{lin20239dtact,
  title={9dtact: A compact vision-based tactile sensor for accurate 3d shape reconstruction and generalizable 6d force estimation},
  author={Lin, Changyi and Zhang, Han and Xu, Jikai and Wu, Lei and Xu, Huazhe},
  journal={IEEE Robotics and Automation Letters},
  volume={9},
  number={2},
  pages={923--930},
  year={2023},
  publisher={IEEE}
}

@inproceedings{taylor2022gelslim,
  title={Gelslim 3.0: High-resolution measurement of shape, force and slip in a compact tactile-sensing finger},
  author={Taylor, Ian H and Dong, Siyuan and Rodriguez, Alberto},
  booktitle={2022 International Conference on Robotics and Automation (ICRA)},
  pages={10781--10787},
  year={2022},
  organization={IEEE}
}

@article{lin2022dtact,
  title={Dtact: A vision-based tactile sensor that measures high-resolution 3d geometry directly from darkness},
  author={Lin, Changyi and Lin, Ziqi and Wang, Shaoxiong and Xu, Huazhe},
  journal={arXiv preprint arXiv:2209.13916},
  year={2022}
}

@misc{DaimonSensor,
    author = {{Daimon Robotics}},
    title  = {{DM-Tac W2} optical tactile sensor},
    year   = {2025},
    url    = {https://www.dmrobot.com/en/devices/dm-tac-w2.html},
}

@misc{NeoteSensor,
    author = {{NeoteAI}},
    title  = {{InTac S1} optical tactile sensor},
    year   = {2026},
    url    = {https://www.neoteai.com/news/101.html},
    note   = {Official product announcement},
}

@misc{XenseSensor,
    author = {{Xense Robotics}},
    title  = {{Photon} optical tactile sensor},
    year   = {n.d.},
    url    = {https://www.xenserobotics.com/product/367222/detail/15},
}

@article{zhang2022finger,
  title={Finger-inspired rigid-soft hybrid tactile sensor with superior sensitivity at high frequency},
  author={Zhang, Jinhui and Yao, Haimin and Mo, Jiaying and Chen, Songyue and Xie, Yu and Ma, Shenglin and Chen, Rui and Luo, Tao and Ling, Weisong and Qin, Lifeng and others},
  journal={Nature communications},
  volume={13},
  number={1},
  pages={5076},
  year={2022},
  publisher={Nature Publishing Group UK London}
}

@inproceedings{bhirangi2021reskin,
  title={{ReSkin: versatile, replaceable, lasting tactile skins}},
  author={Bhirangi, Raunaq and Hellebrekers, Tess and Majidi, Carmel and Gupta, Abhinav},
  booktitle={Proceedings of the 5th Conference on Robot Learning},
  year={2022},
  volume={164},
  pages={587--597},
  series={Proceedings of Machine Learning Research},
  publisher={PMLR},
  url={https://proceedings.mlr.press/v164/bhirangi22a.html}
}

@article{luo2025tactile,
  title={Tactile robotics: An outlook},
  author={Luo, Shan and Lepora, Nathan F and Yuan, Wenzhen and Althoefer, Kaspar and Cheng, Gordon and Dahiya, Ravinder},
  journal={IEEE Transactions on Robotics},
  year={2025},
  publisher={IEEE}
}

@article{li2024vision,
  title={When vision meets touch: A contemporary review for visuotactile sensors from the signal processing perspective},
  author={Li, Shoujie and Wang, Zihan and Wu, Changsheng and Li, Xiang and Luo, Shan and Fang, Bin and Sun, Fuchun and Zhang, Xiao-Ping and Ding, Wenbo},
  journal={IEEE Journal of Selected Topics in Signal Processing},
  volume={18},
  number={3},
  pages={267--287},
  year={2024},
  publisher={IEEE}
}

@inproceedings{kroeger2016fast,
  title={Fast optical flow using dense inverse search},
  author={Kroeger, Till and Timofte, Radu and Dai, Dengxin and Van Gool, Luc},
  booktitle={European conference on computer vision},
  pages={471--488},
  year={2016},
  organization={Springer}
}

@article{kang2026learning,
  title={Learning Force-Regulated Manipulation with a Low-Cost Tactile-Force-Controlled Gripper},
  author={Kang, Xuhui and Tian, Tongxuan and Lee, Sung-Wook and Huang, Binghao and Li, Yunzhu and Kuo, Yen-Ling},
  journal={arXiv preprint arXiv:2602.10013},
  year={2026}
}

@article{zhang2026atomicvla,
  title={AtomicVLA: Unlocking the Potential of Atomic Skill Learning in Robots},
  author={Zhang, Likui and Tang, Tao and Zhan, Zhihao and Chen, Xiuwei and Chen, Zisheng and Han, Jianhua and Zhu, Jiangtong and Xu, Pei and Xu, Hang and Wu, Hefeng and others},
  journal={arXiv preprint arXiv:2603.07648},
  year={2026}
}

@article{erdogan2025plan,
  title={Plan-and-act: Improving planning of agents for long-horizon tasks},
  author={Erdogan, Lutfi Eren and Lee, Nicholas and Kim, Sehoon and Moon, Suhong and Furuta, Hiroki and Anumanchipalli, Gopala and Keutzer, Kurt and Gholami, Amir},
  journal={arXiv preprint arXiv:2503.09572},
  year={2025}
}

@inproceedings{huang2024copa,
  title={Copa: General robotic manipulation through spatial constraints of parts with foundation models},
  author={Huang, Haoxu and Lin, Fanqi and Hu, Yingdong and Wang, Shengjie and Gao, Yang},
  booktitle={2024 IEEE/RSJ International Conference on Intelligent Robots and Systems (IROS)},
  pages={9488--9495},
  year={2024},
  organization={IEEE}
}

@inproceedings{shi2025hi,
  title={{Hi Robot: Open-Ended Instruction Following with Hierarchical Vision-Language-Action Models}},
  author={Shi, Lucy Xiaoyang and Ichter, Brian and Equi, Michael and Ke, Liyiming and Pertsch, Karl and Vuong, Quan and Tanner, James and Walling, Anna and Wang, Haohuan and Fusai, Niccolo and Li-Bell, Adrian and Driess, Danny and Groom, Lachy and Levine, Sergey and Finn, Chelsea},
  booktitle={Proceedings of the 42nd International Conference on Machine Learning},
  year={2025},
  volume={267},
  pages={54919--54933},
  series={Proceedings of Machine Learning Research},
  publisher={PMLR},
  url={https://proceedings.mlr.press/v267/shi25d.html}
}

@article{team2025gemini,
  title={Gemini robotics: Bringing ai into the physical world},
  author={Team, Gemini Robotics and Abeyruwan, Saminda and Ainslie, Joshua and Alayrac, Jean-Baptiste and Arenas, Montserrat Gonzalez and Armstrong, Travis and Balakrishna, Ashwin and Baruch, Robert and Bauza, Maria and Blokzijl, Michiel and others},
  journal={arXiv preprint arXiv:2503.20020},
  year={2025}
}

@inproceedings{yang2025guiding,
  title={Guiding long-horizon task and motion planning with vision language models},
  author={Yang, Zhutian and Garrett, Caelan and Fox, Dieter and Lozano-P{\'e}rez, Tom{\'a}s and Kaelbling, Leslie Pack},
  booktitle={2025 IEEE International Conference on Robotics and Automation (ICRA)},
  pages={16847--16853},
  year={2025},
  organization={IEEE}
}

@inproceedings{zhou2024isr,
  title={Isr-llm: Iterative self-refined large language model for long-horizon sequential task planning},
  author={Zhou, Zhehua and Song, Jiayang and Yao, Kunpeng and Shu, Zhan and Ma, Lei},
  booktitle={2024 IEEE International Conference on Robotics and Automation (ICRA)},
  pages={2081--2088},
  year={2024},
  organization={IEEE}
}

@article{chen2025fast,
  title={Fast-in-slow: A dual-system foundation model unifying fast manipulation within slow reasoning},
  author={Chen, Hao and Liu, Jiaming and Gu, Chenyang and Liu, Zhuoyang and Zhang, Renrui and Li, Xiaoqi and He, Xiao and Guo, Yandong and Fu, Chi-Wing and Zhang, Shanghang and others},
  journal={arXiv preprint arXiv:2506.01953},
  year={2025}
}

@article{fang2025robix,
  title={Robix: A unified model for robot interaction, reasoning and planning},
  author={Fang, Huang and Zhang, Mengxi and Dong, Heng and Li, Wei and Wang, Zixuan and Zhang, Qifeng and Tian, Xueyun and Hu, Yucheng and Li, Hang},
  journal={arXiv preprint arXiv:2509.01106},
  year={2025}
}

@article{lin2025onetwovla,
  title={Onetwovla: A unified vision-language-action model with adaptive reasoning},
  author={Lin, Fanqi and Nai, Ruiqian and Hu, Yingdong and You, Jiacheng and Zhao, Junming and Gao, Yang},
  journal={arXiv preprint arXiv:2505.11917},
  year={2025}
}

@article{liu2025hybridvla,
  title={Hybridvla: Collaborative diffusion and autoregression in a unified vision-language-action model},
  author={Liu, Jiaming and Chen, Hao and An, Pengju and Liu, Zhuoyang and Zhang, Renrui and Gu, Chenyang and Li, Xiaoqi and Guo, Ziyu and Chen, Sixiang and Liu, Mengzhen and others},
  journal={arXiv preprint arXiv:2503.10631},
  year={2025}
}

@article{zhang2026tacvla,
  title={TacVLA: Contact-Aware Tactile Fusion for Robust Vision-Language-Action Manipulation},
  author={Zhang, Kaidi and Zhang, Heng and Xu, Zhengtong and Zhang, Zhiyuan and Prince, Md Rakibul Islam and Li, Xiang and Han, Xiaojing and Zhou, Yuhao and Ajoudani, Arash and She, Yu},
  journal={arXiv preprint arXiv:2603.12665},
  year={2026}
}

@article{ye2025learning,
  title={Learning to Feel the Future: DreamTacVLA for Contact-Rich Manipulation},
  author={Ye, Guo and Zhang, Zexi and Zhao, Xu and Wu, Shang and Lu, Haoran and Lu, Shihan and Liu, Han},
  journal={arXiv preprint arXiv:2512.23864},
  year={2025}
}

@inproceedings{morissette2026tactile,
  title={Tactile modality fusion for vision-language-action models},
  author={Morissette, Charlotte and Abyaneh, Amin and Chang, Wei-Di and Houssaini, Anas and Meger, David and Lin, Hsiu-Chin and Tremblay, Jonathan and Dudek, Gregory},
  booktitle={European Conference on Computer Vision},
  pages={21--40},
  year={2026},
  organization={Springer}
}

@article{feng2026anytouch,
  title={Anytouch 2: General optical tactile representation learning for dynamic tactile perception},
  author={Feng, Ruoxuan and Zhou, Yuxuan and Mei, Siyu and Zhou, Dongzhan and Wang, Pengwei and Cui, Shaowei and Fang, Bin and Yao, Guocai and Hu, Di},
  journal={arXiv preprint arXiv:2602.09617},
  year={2026}
}

@inproceedings{feng2025anytouch,
  title={Anytouch: Learning unified static-dynamic representation across multiple visuo-tactile sensors},
  author={Feng, Ruoxuan and Hu, Jiangyu and Xia, Wenke and Gao, Tianci and Shen, Ao and Sun, Yuhao and Fang, Bin and Hu, Di},
  booktitle={International Conference on Learning Representations},
  volume={2025},
  pages={31265--31285},
  year={2025}
}

@article{feng2024play,
  title={Play to the score: Stage-guided dynamic multi-sensory fusion for robotic manipulation},
  author={Feng, Ruoxuan and Hu, Di and Ma, Wenke and Li, Xuelong},
  journal={arXiv preprint arXiv:2408.01366},
  year={2024}
}

@article{li2026vla,
  title={AT-VLA: Adaptive Tactile Injection for Enhanced Feedback Reaction in Vision-Language-Action Models},
  author={Li, Xiaoqi and Cai, Muhe and Xu, Jiadong and Zhu, Juan and Fan, Hongwei and Shen, Yan and Ren, Guangrui and Dong, Hao},
  journal={arXiv preprint arXiv:2605.07308},
  year={2026}
}

@article{xu2026seeing,
  title={Seeing Touch from Motion: A Unified Modality-Aware Visuo-Tactile Policy with Tactile Motion Correlation},
  author={Xu, Shengqi and Zhong, Guojin and Liu, Yang and Wang, Fanjie and Luo, Hu and Zhou, Hanyu and Zhang, Weiyao and Ye, Ziyi and Wu, Zuxuan and Jiang, Yu-Gang},
  journal={arXiv preprint arXiv:2606.29941},
  year={2026}
}

@article{niu2026t,
  title={T-rex: Tactile-reactive dexterous manipulation},
  author={Niu, Dantong and Liu, Zhuoyang and Wang, Zekai and Shao, Boning and Yin, Zhao-Heng and Pai, Anirudh and Sharma, Yuvan and Saravalle, Stefano and Zheng, Ruijie and Wang, Jing and others},
  journal={arXiv preprint arXiv:2606.17055},
  year={2026}
}

@article{zhang2026unitacvla,
  title={UniTacVLA: Unified Tactile Understanding and Prediction in Vision Language Action Models},
  author={Zhang, Xidong and Zhang, Yichi and Shi, Jiaxin and Zhu, Fucai and Zhu, Siyu and Wang, Michael Yu and Wu, Xiaojun and Yuan, Weihao},
  journal={arXiv preprint arXiv:2606.31723},
  year={2026}
}

@article{zhou2026touchworld,
  title={TouchWorld: A Predictive and Reactive Tactile Foundation Model for Dexterous Manipulation},
  author={Zhou, Jianyi and Hong, Feiyang and Li, Yunhao and Zhao, Yicheng and Cen, Yongjue and Liu, Zirui and Huang, Jiakang and Chen, Zirui and Zhang, Ruiyang and Zhu, Weizhuo and others},
  journal={arXiv preprint arXiv:2607.07287},
  year={2026}
}

@article{wang2026never,
  title={Never Too Late for Force: Accelerating VLA Post-Training with Reactive Force Injection},
  author={Wang, Yi and Chen, Wendi and Wen, Zimo and Xue, Han and Li, Xueqi and Yu, Wenye and Chen, Zhijie and Yang, Hao and Lv, Jun and Wen, Chuan and others},
  journal={arXiv preprint arXiv:2607.14236},
  year={2026}
}

@article{yuan2026ftp,
  title={Ftp-1: A generalist foundation tactile policy across tactile sensors for contact-rich manipulation},
  author={Yuan, Chengbo and Zhang, Zicheng and Zhou, Mingjie and Chen, Wendi and Wang, Yi and Liu, Zhuoyang and Niu, Dantong and Wang, Shuo and Zhang, Hui and Zhang, Wenkang and others},
  journal={arXiv preprint arXiv:2606.13102},
  year={2026}
}

@article{zhang2026feeling,
  title={Feeling the Unexpected: ResTacVLA for Contact-Rich Manipulation via Residual Tactile Representation},
  author={Zhang, Pengwei and Xie, Bin and Hao, Ce and Meng, Xinpan and Guo, Xinyu and Deng, Fang and Cheng, Long and Wang, Tiancai},
  journal={arXiv preprint arXiv:2607.03387},
  year={2026}
}

@article{van2026tap,
  title={TAP-VLA: Tactile Annotation Prompting for Vision Language Action Models},
  author={Van der Merwe, Mark and Shehab, Mohamad Louai and Lee, Jayjun and Wi, Youngsun and Dai, Yinpei and Berenson, Dmitry and Fazeli, Nima},
  journal={arXiv preprint arXiv:2606.29089},
  year={2026}
}

@article{cao2026hierarchical,
  title={Hierarchical Policy Learning via Spectral Decomposition},
  author={Cao, Shuxin and Wang, Liquan and Byrnes, Walker and Chen, Yiye and Du, Yilun and Garg, Animesh},
  journal={arXiv preprint arXiv:2606.29570},
  year={2026}
}

@inproceedings{pertsch2025fast,
  title={{FAST: Efficient Action Tokenization for Vision-Language-Action Models}},
  author={Pertsch, Karl and Stachowicz, Kyle and Ichter, Brian and Driess, Danny and Nair, Suraj and Vuong, Quan and Mees, Oier and Finn, Chelsea and Levine, Sergey},
  booktitle={Proceedings of Robotics: Science and Systems},
  year={2025},
  address={Los Angeles, CA, USA},
  month=jun,
  doi={10.15607/RSS.2025.XXI.012},
  url={https://www.roboticsproceedings.org/rss21/p012.html}
}

@article{tan2024fourier,
  title={Fourier controller networks for real-time decision-making in embodied learning},
  author={Tan, Hengkai and Liu, Songming and Ma, Kai and Ying, Chengyang and Zhang, Xingxing and Su, Hang and Zhu, Jun},
  journal={arXiv preprint arXiv:2405.19885},
  year={2024}
}

@article{wang2026frequency,
  title={Frequency-Guided Action Diffusion via Sub-Frequency Manifold Traversal},
  author={Wang, Junlin},
  journal={arXiv preprint arXiv:2605.27919},
  year={2026}
}

@article{zhang2026hipolicy,
  title={Hipolicy: Hierarchical multi-frequency action chunking for policy learning},
  author={Zhang, Jiyao and Han, Zimu and Wang, Junhan and Wu, Xionghao and Lin, Shihong and Li, Jinzhou and Fan, Hongwei and Wu, Ruihai and Li, Dongjiang and Dong, Hao},
  journal={arXiv preprint arXiv:2604.06067},
  year={2026}
}

@article{chen2026univtac,
  title={Univtac: A unified simulation platform for visuo-tactile manipulation data generation, learning, and benchmarking},
  author={Chen, Baijun and Wan, Weijie and Chen, Tianxing and Guo, Xianda and Xu, Congsheng and Qi, Yuanyang and Zhang, Haojie and Wu, Longyan and Xu, Tianling and Li, Zixuan and others},
  journal={arXiv preprint arXiv:2602.10093},
  year={2026}
}

@article{lu2026thinkingvla,
  title={ThinkingVLA: Interleaved Vision and Language Reasoning for Robotic Manipulation},
  author={Lu, Tianyi and Zhang, Hui and Diao, Zijie and Wang, Junke and Xu, Shengqi and Lin, Xingyao and Zhong, Guojin and Ye, Ziyi and Wang, Peng and Wu, Zuxuan and others},
  journal={arXiv preprint arXiv:2606.17937},
  year={2026}
}

\clearpage
\beginappendix

For a better understanding of the main paper, we provide additional details in this supplementary material, which is organized as follows:

\setcounter{figure}{0}
\renewcommand{\thefigure}{S\arabic{figure}}
\renewcommand{\figurename}{Figure}

\setcounter{table}{0}
\renewcommand{\thetable}{S\arabic{table}}
\renewcommand{\tablename}{Table}

(\textbf{Section \ref{sec:Experimental Setup}}) We provide more details about the experimental settings.
\begin{itemize}
  \item We provide more implementation and training details of our method in  Sec.~\ref{sec: Implementation and Training Details}.
  \item We provide more details about the real-world experimental setup in Sec.~\ref{sec: Real-world Experimental Setup}.
  \item We provide more details about the simulation experimental setup in Sec.~\ref{sec: Simulation Experimental Setup}.
  \item We provide more details about the baseline implementations in Sec.~\ref{sec: Baseline Details}.
\end{itemize}

(\textbf{Section~\ref{sec:supp_method}})
We provide additional method and implementation details.
\begin{itemize}
  \item We describe the optical flow computation for tactile motion estimation in Sec.~\ref{optical_flow_algorithm}.
  \item We provide additional trajectory spectral analyses across tasks in Sec.~\ref{sec:supp_spectral}.
  \item We detail the shared tactile guidance and slow expert implementation in Sec.~\ref{sec:supp_slow}.
  \item We provide implementation details of the fast expert in Sec.~\ref{sec:supp_fast}.
  \item We rethink the role of touch through policy design comparisons in Sec.~\ref{sec:supp_comparison}.
\end{itemize}

(\textbf{Section \ref{Analysis and Discussion}}) We conduct further discussion and analysis on the performance of our method.
\begin{itemize}
 \item We discuss the robustness of our method to environmental and object variations in Sec.~\ref{sec:supp_robustness}.
 \item We study the generalization of our method to object position variations in Sec.~\ref{sec:supp_generalization}.
 \item We study the choice of tactile representation for proactive {contact-stage awareness} in Sec.~\ref{sec:supp_tactile_representation}.
 \item We further discuss the cross-sensor generalization of the proposed method in Sec.~\ref{sec:supp_cross_sensor}.
 \item {We analyze the trajectory spectra of abrupt contact reactions in \hyperref[sec:supp_abrupt_reaction_spectrum]{{Sec.~\ref*{sec:supp_abrupt_reaction_spectrum}}}.}
 \item {We analyze contact-phase correction residuals and the energy retained by eight DCT modes in \hyperref[sec:supp_contact_residual_spectrum]{{Sec.~\ref*{sec:supp_contact_residual_spectrum}}}.}
 \item {We analyze failure modes of direct tactile injection into VLAs in \hyperref[sec:supp_direct_tactile_failure]{{Sec.~\ref*{sec:supp_direct_tactile_failure}}}.}
 \item We discuss the limitations and future work of our method in Sec.~\ref{sec:supp_limitation}.

\end{itemize}

(\textbf{Demo}) We provide a video demo to show the superiority and robustness of our method towards multi-stage contact-rich manipulation tasks.

\section{Experimental Setup}
\label{sec:Experimental Setup}

\subsection{Implementation and Training Details}
\label{sec: Implementation and Training Details}

\noindent\textbf{Model configuration.}
GuidedVTLA uses PaliGemma with a Gemma-based action expert and is
initialized from the public $\pi_{0.5}$ base checkpoint.
The slow expert generates a base action chunk with tactile-guided
expert routing, while the fast expert refines it using recent tactile
observations, with shared guidance controlling the refinement strength
through the contact gate.
The fast refinement head is initialized to zero, so refinement initially
preserves the base prediction up to numerical precision.
Table~\ref{tab:training_config} summarizes the key settings.

\noindent\textbf{Joint training.}
We jointly train both experts with
$\mathcal{L}=\mathcal{L}_{\mathrm{flow}}+\mathcal{L}_{\mathrm{fast}}$,
where $\mathcal{L}_{\mathrm{flow}}$ is the conditional flow-matching
loss and $\mathcal{L}_{\mathrm{fast}}=
\lVert\hat{\mathbf{A}}_t-\mathbf{A}_t\rVert_2^2$ is the squared
error between the refined action chunk $\hat{\mathbf{A}}_t$ and
the demonstration chunk $\mathbf{A}_t$.
During training, a four-step Euler rollout produces the base chunk,
which is detached before refinement.
Fast-loss gradients are therefore blocked through the base action
generation path, but can still update the shared tactile-guidance
network through the refinement pathway.
We train each task for 20,000 steps on four NVIDIA A800 GPUs
with a batch size of 64 and a peak learning rate of $5\times10^{-5}$.
We use AdamW with linear learning-rate warm-up followed by a
constant learning rate.

\begin{table}[t]
    \centering
    \caption{Key model and training settings for GuidedVTLA.}
    \label{tab:training_config}
    \small
    \setlength{\tabcolsep}{8pt}
    \renewcommand{\arraystretch}{1.08}
    \begin{tabular}{@{}ll@{}}
        \toprule
        \textbf{Parameter} & \textbf{Setting} \\
        \midrule
        Base checkpoint & $\pi_{0.5}$ \\
        Action horizon $H_a$ & 50 \\
        Routing experts in the slow expert $K$ & 4 \\
        Tactile window length $N$ & 5 frames \\
        Retained DCT modes $M$ & 8 \\
        Shared guidance dimension & 64 \\
        Fast GRU hidden dimension & 128 \\
        Fast refinement-head initialization & Zero \\
        \midrule
        Optimizer & AdamW \\
        AdamW $(\beta_1,\beta_2)$ & $(0.9,\,0.95)$ \\
        Peak learning rate & $5\times10^{-5}$ \\
        Warm-up steps & 1,000 \\
        Learning rate after warm-up & Constant \\
        Gradient-norm clip & 1.0 \\
        Batch size & 64 \\
        Training steps per task & 20,000 \\
        Euler steps for training-time base rollout & 4 \\
        Loss weights $(\mathcal{L}_{\mathrm{flow}},
                       \mathcal{L}_{\mathrm{fast}})$ & $(1,\,1)$ \\
        \bottomrule
    \end{tabular}
\end{table}

\begin{figure}[!htbp]
  \vspace{-3mm}
  \setlength{\abovecaptionskip}{0pt}
  \setlength{\belowcaptionskip}{-15pt}
  \captionsetup{skip=2pt}
  \centering
   \includegraphics[width=1\linewidth]{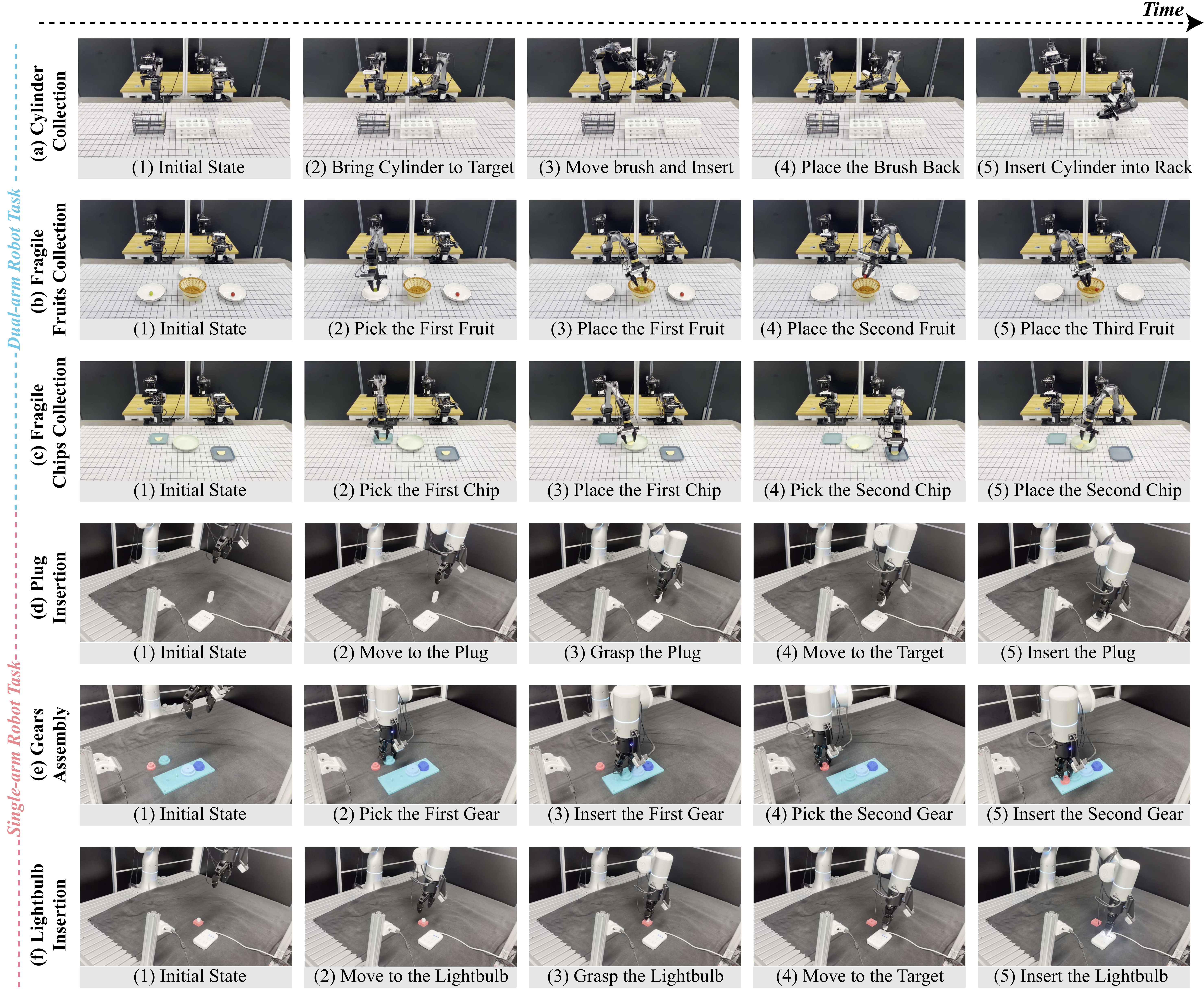}
   \caption{Visualization of representative execution results of real-world multi-stage contact-rich tasks. (a) Cylinder Cleaning and Collection. (b) Multiple Fragile Fruits Collection. (c) Multiple Fragile Chips Collection. (d) Plug Insertion. (e) Gears Assembly. (f) Lightbulb Insertion.}
   \label{Fig_supp_1}
     \vspace{-3mm}
\end{figure}

\begin{figure}[!htbp]
  \setlength{\abovecaptionskip}{0pt}
  \setlength{\belowcaptionskip}{-15pt}
  \captionsetup{skip=2pt}
  \centering
   \includegraphics[width=1\linewidth]{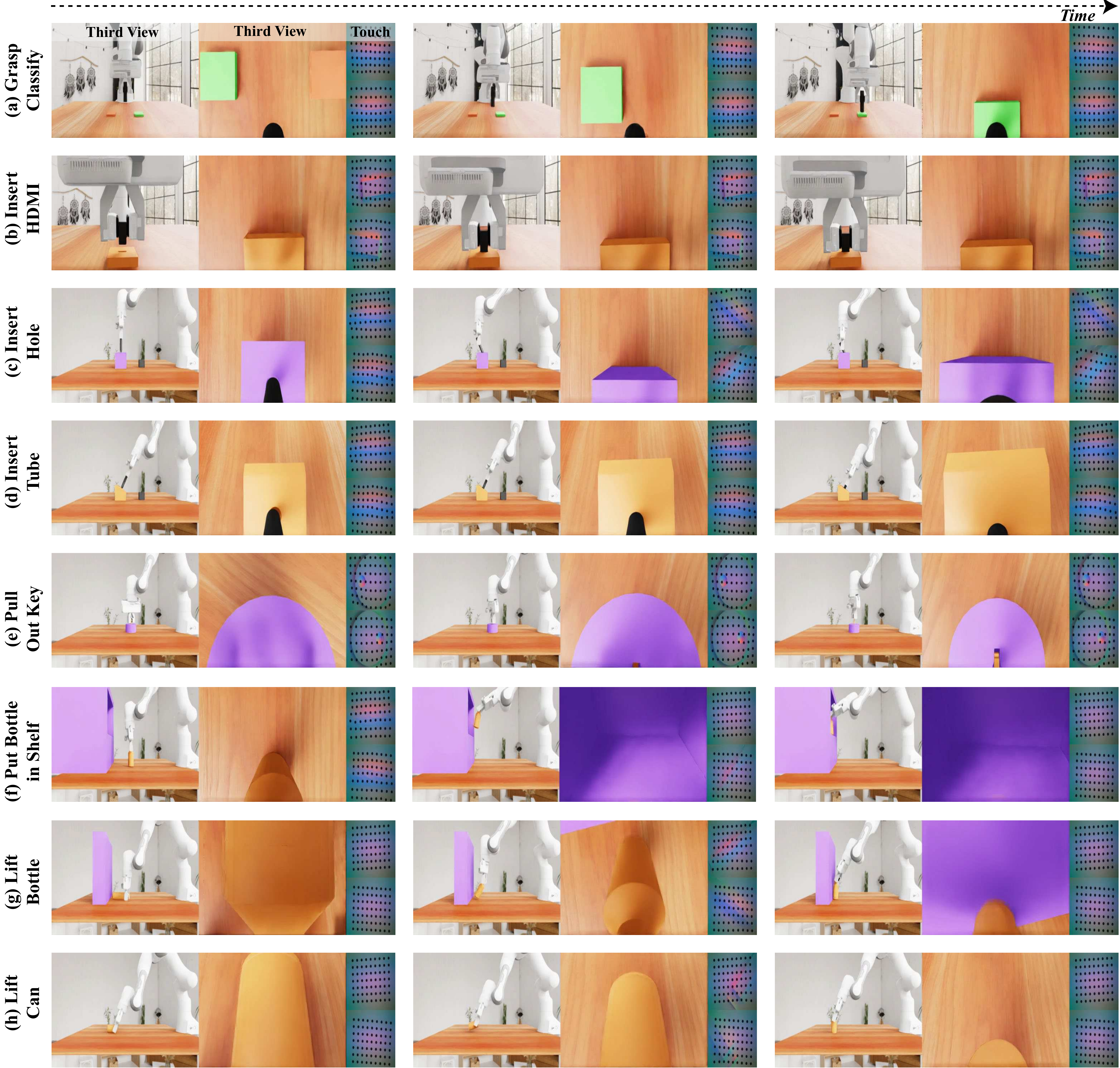}
   \caption{Representative executions of simulated tasks. (a) Grasp Classify. (b) Insert HDMI. (c) Insert Hole. (d) Insert Tube. (e) Pull Out Key. (f) Put Bottle in Shelf. (g) Lift Bottle. (h) Lift Can.}
   \label{Fig_supp_2}
\end{figure}

\subsection{Real-world Experimental Setup}
\label{sec: Real-world Experimental Setup}

For the real-world experimental setup, we evaluate on two robotic platforms:
a dual-arm \textit{ALOHA} robot with 6 DoF per arm, and a single-arm \textit{Flexiv} robot with 7 DoF.
Each platform is equipped with optical tactile sensors and multi-view visual cameras.
We design six multi-stage contact-rich tasks across the two platforms, three on the dual-arm ALOHA and three on the single-arm Flexiv. Each task is decomposed into multiple sub-stages, and we detail each task and its success criteria below:

\noindent\textit{(1) Dual-arm Multi-stage Contact-rich Tasks}

\noindent\textbf{Cylinder Cleaning and Collection (350 episodes  for training).} The left arm picks up a graduated cylinder from the left tube rack and moves it to a central position, while the right arm picks a brush from a basket and inserts it into the cylinder to clean it. The brush is then returned to the basket, and the left arm places the cylinder into a central tube rack. The representative execution results are shown in Fig. \ref{Fig_supp_1}(a).
This task demands precise grasp poses to achieve accurate alignment for both the brush insertion and the placement into the designated rack slot, as well as fine force control during insertion.
\textit{Evaluation Criterion}: The task is considered successful if the brush is used to clean the cylinder, the brush is returned to the basket, and the cylinder is placed into the target rack while remaining intact throughout the process.

\noindent\textbf{Multiple Fragile Fruits Collection (350 episodes  for training).} The two arms sequentially pick three
fragile fruits (grape, tomato, blueberry) and place them into one plate without crushing them.
The task requires a gentle grasp and a careful release. The representative execution results are shown in Fig. \ref{Fig_supp_1}(b).
Note that the fruits are placed in different positions on the plate to vary initial conditions.
\textit{Evaluation Criterion}: The task is successful if three fruits are collected into the plate undamaged.

\noindent\textbf{Multiple Fragile Chips Collection (360 episodes for training).} The two arms sequentially pick two fragile
potato chips and place them into one plate without breaking them. The task requires a gentle grasp and a careful release. The representative execution results are shown in Fig. \ref{Fig_supp_1}(c). Note that the chips are placed in different positions on the plate to vary initial conditions.
\textit{Evaluation Criterion}: The task is considered successful if both chips are collected into the plate undamaged.

\vspace{4pt}\noindent\textit{(2) Single-arm Multi-stage Contact-rich Tasks}

\noindent\textbf{Plug Insertion (420 episodes for training).} The arm grasps a plug and inserts it into a socket, which
requires precise alignment and fine adjustment once contact is established. The representative execution results are shown in Fig. \ref{Fig_supp_1}(d).
Note that the plug and socket are placed in different positions to vary initial conditions.
\textit{Evaluation Criterion}: The task is considered successful if the plug is fully seated in the socket.

\noindent\textbf{Gears Assembly (430 episodes for training).}
The arm sequentially grasps two gears, aligns each gear with
the shaft, and inserts it once the teeth mesh. The representative execution results are shown in Fig. \ref{Fig_supp_1}(e).
Note that the gears and shaft are placed in different positions to vary initial conditions.
\textit{Evaluation Criterion}: The task is successful if every gear is aligned and seated on the shaft.

\noindent\textbf{Lightbulb Insertion (450 episodes for training).} The arm grasps a USB light bulb and inserts it into a
socket, again requiring precise alignment and fine adjustment under contact. The representative execution results are shown in Fig. \ref{Fig_supp_1}(f).
Note that the bulb and socket are placed in different positions to vary initial conditions.
\textit{Evaluation Criterion}: The task is considered successful if the lightbulb is fully seated in the socket and the lightbulb is on.

\subsection{Simulation Experimental Setup}
\label{sec: Simulation Experimental Setup}
\textbf{Task Description}. For the simulation experimental setup, we evaluate on the vision-tactile manipulation benchmark UniVTAC \citep{chen2026univtac}, which contains eight contact-rich tasks and is equipped with a GelSight optical tactile sensor with a uniform sparse marker pattern on the silicone surface.
Note that in the simulation, we use the displacement of the markers to represent the tactile dynamics for proactive {contact-stage awareness}. This design choice is motivated by the fact that, compared to real-world setups that typically employ optical tactile sensors with dense markers, \textit{the sparse marker pattern in simulation makes it challenging to accurately estimate displacements using optical flow methods}.
Each task is evaluated 100 times to calculate the success rate.
The tasks and their evaluation criteria are detailed as follows:

\textbf{Grasp Classify (50 episodes for training). } Two cylindrical objects share similar visual appearance but differ in surface texture. The robot first
performs tactile contact to perceive texture, then
classifies each cylinder and places it at the  prespecified goal region for its class.
The representative execution results are shown in Fig. \ref{Fig_supp_2}(a).
\textit{Evaluation Criterion}: The task is considered successful if both cylinders are correctly classified and placed in their respective goal regions.

\textbf{Insert
HDMI (50 episodes for training).} An   HDMI connector held by the robot has random
rotational offset. The robot aligns and inserts the connector into a fixed slot under rotational uncertainty.
The representative execution results are shown in Fig. \ref{Fig_supp_2}(b).
\textit{Evaluation Criterion}: The task is considered successful if the HDMI connector is fully inserted into the slot.

\textbf{Insert Hole (50 episodes for training).} A cube with an inclined hole (60° or 120° orientation) lies on the ground plane. The robot explores
the hole’s geometry through contact, determines its
orientation, and inserts a test tube into the hole. The representative execution results are shown in Fig. \ref{Fig_supp_2}(c).
\textit{Evaluation Criterion}: The task is considered successful if the test tube is fully inserted into the hole.

\textbf{Insert Tube (50 episodes for training).} A narrow hole (2.05 cm diameter) appears on an
inclined surface. The robot inserts a 2.0 cm diameter
test tube from a near-center starting position through
the tight clearance.
The representative execution results are shown in Fig. \ref{Fig_supp_2}(d).
\textit{Evaluation Criterion}: The task is considered successful if the test tube is fully inserted into the hole.

\textbf{Pull Out Key (50 episodes for training).}
A key sits in a slot with random initial rotation.
The robot rotates the key until sensing mechanical
resistance, then pulls it straight out.
The representative execution results are shown in Fig. \ref{Fig_supp_2}(e).
\textit{Evaluation Criterion}: The task is considered successful if the key is fully pulled out of the slot.

\textbf{Put Bottle in Shelf (50 episodes for training).}
A bottle stands upright before a shelf. The robot
grasps the bottle, then positions it into the shelf
cavity. The representative execution results are shown in Fig. \ref{Fig_supp_2}(f).
\textit{Evaluation Criterion}: The task succeeds if the bottle is placed upright in the shelf cavity.

\textbf{Lift Bottle (50 episodes for training).}
A bottle rests on the ground plane facing a vertical
wall. The robot grasps the bottle and lifts it vertically,
keeping its final base within 5 cm of the wall. The representative execution results are shown in Fig. \ref{Fig_supp_2}(g).
\textit{Evaluation Criterion}: The task is considered successful if the bottle is lifted and its base is within 5 cm of the wall.

\textbf{Lift Can (50 episodes for training).} One of three cylindrical cans (4, 5, and 6 cm diameter) lies horizontally on the ground plane. The robot
grasps the can and lifts it vertically without slippage.
The representative execution results are shown in Fig. \ref{Fig_supp_2}(h).
\textit{Evaluation Criterion}: The task is considered successful if the can is lifted and remains stable without slippage.

\subsection{Baseline Details}
\label{sec: Baseline Details}

We compare against three categories of baseline methods on both real-world and simulation setups:
(1) tactile-free methods: ACT~\citep{zhao2023learning} and $\pi_{0.5}$~\citep{intelligence2025pi05};
(2) visuo-tactile methods: RDP~\citep{xue2025reactive} and ViTacMotor~\citep{xu2026seeing};
(3) visuo-tactile-language methods: TacVLA~\citep{zhang2026tacvla}, ForceVLA~\citep{yu2025forcevla}, Tactile-VLA  \citep{huang2025tactile} and FTP-1~\citep{yuan2026ftp}.
The  details of each baseline method are as follows:

\vspace{4pt}\noindent\textit{(1) Tactile-free Methods.}

\noindent\textbf{ACT}~\citep{zhao2023learning} is a Transformer-based policy that predicts action chunks from RGB observations and proprioception. Without tactile inputs or language conditioning, it serves as a baseline to benchmark the capabilities of purely visual imitation on these tasks.
Code is available at \url{https://github.com/tonyzhaozh/act}.

\noindent\textbf{$\pi_{0.5}$}~\citep{intelligence2025pi05}
is a pretrained vision-language-action model that unifies high-level semantic
  prediction and low-level continuous control within a single Mixture-of-Transformers
 architecture. It first predicts a textual subtask from visual observations and
  a language instruction and then generates a continuous action chunk using a
  flow-matching action expert. The original model combines discrete action
  tokenization during large-scale pretraining with continuous flow matching
  during post-training. In our comparison, $\pi_{0.5}$ is fine-tuned without
  tactile observations and serves as the closest tactile-free counterpart to the
  slow VLA expert used by GuidedVTLA. Code is available at \url{https://github.com/Physical-Intelligence/openpi}.

\begin{table}[t]
\centering
\caption{DIS Optical Flow parameters categorized by algorithm stages}
\begin{tabular}{ccc}
\hline
\textbf{Parameter} & \textbf{Description} & \textbf{Typical Value} \\
\hline
\multicolumn{3}{c}{\textbf{Patch Inverse Search}} \\
\hline
$\theta_{ps}$ & Patch size & 8 \\
$\theta_{ov}$ & Patch overlap ratio & 0.3 \\
$\theta_{it}$ & Inverse search iterations & 8 \\

\hline
\multicolumn{3}{c}{\textbf{Multi-scale Pyramid}} \\
\hline
$\theta_{sf}$ & Finest scale level & 2 \\
$\theta_{ss}$ & Coarsest scale level & 5 \\
$\theta_{sd}$ & Downscale factor & 2 \\

\hline
\multicolumn{3}{c}{\textbf{Variational Refinement}} \\
\hline
$\delta$ & Intensity consistency weight & 5 \\
$\gamma$ & Gradient consistency weight & 10 \\
$\alpha$ & Smoothness weight & 10 \\
$\theta_{vo}$ & Outer iterations & $s+1$ \\
$\theta_{vi}$ & Inner SOR iterations & 5 \\

\hline
\label{DIS}
\end{tabular}
\end{table}

\begin{figure}[!htbp]
  \setlength{\abovecaptionskip}{0pt}
  \setlength{\belowcaptionskip}{-15pt}
  \captionsetup{skip=2pt}
  \centering
   \includegraphics[width=1\linewidth]{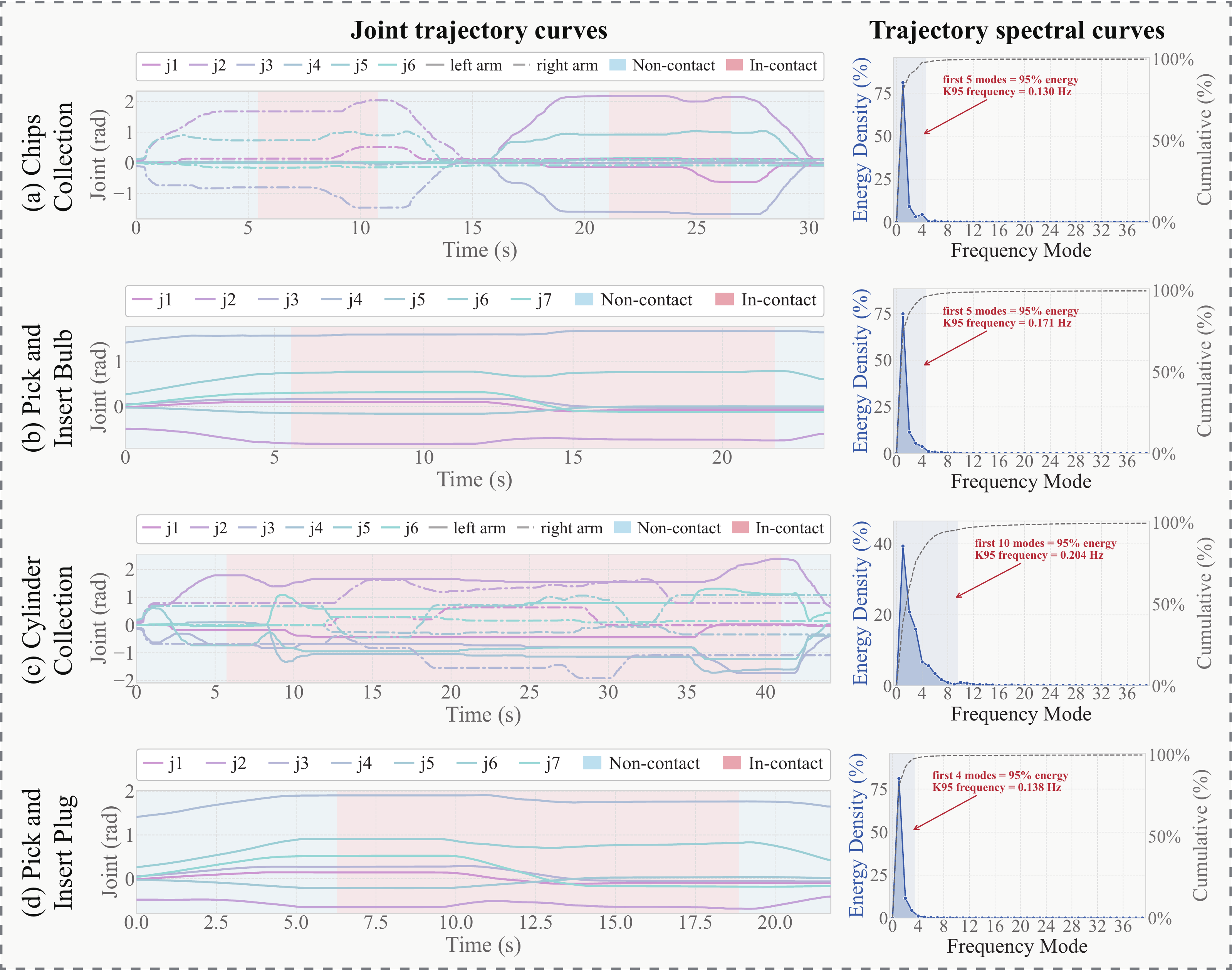}
   \caption{Joint-space trajectories and their mean-centered FFT spectra for four real-world tasks, using one complete trajectory per task. (a) Chips Collection. (b) Pick and Insert Bulb. (c) Cylinder Clean and Collection. (d) Pick and Insert Plug.}
   \label{Fig_spectral_real}
\end{figure}

\begin{figure}[!htbp]
  \setlength{\abovecaptionskip}{0pt}
  \setlength{\belowcaptionskip}{-15pt}
  \captionsetup{skip=2pt}
  \centering
   \includegraphics[width=0.90\linewidth]{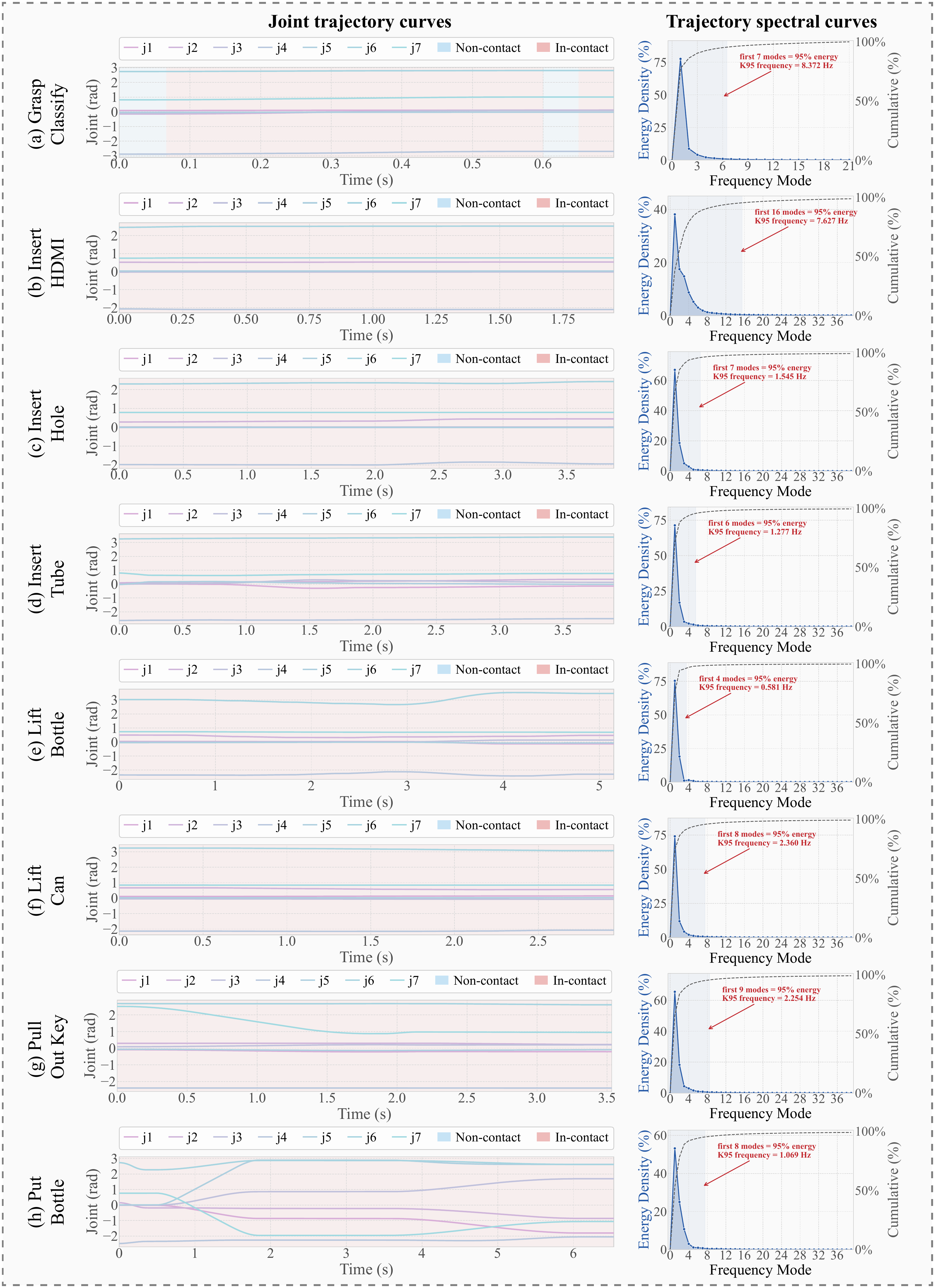}
   \caption{Joint-space trajectories and their mean-centered FFT spectra for eight UniVTAC tasks, using one complete trajectory per task. (a) Grasp Classify. (b) Insert HDMI. (c) Insert Hole. (d) Insert Tube. (e) Lift Bottle. (f) Lift Can. (g) Pull Out Key. (h) Put Bottle in Shelf.}
   \label{Fig_spectral_sim}
\end{figure}

\vspace{4pt}\noindent\textit{(2) Visuo-Tactile-Action Methods.}

\noindent\textbf{RDP}~\citep{xue2025reactive}
is a slow-fast visuo-tactile imitation-learning framework rather than a
  reinforcement-learning method. Its slow branch uses a latent diffusion policy
  to predict action chunks from visual observations at a relatively low
  frequency, while its fast branch processes high-frequency tactile or
  force feedback and refines the latent action representation before
  decoding it into executable actions. This design enables rapid reaction to
  contact changes without repeatedly running the full visual diffusion policy.
Code is available at \url{https://github.com/xiaoxiaoxh/reactive_diffusion_policy}.

\noindent\textbf{ViTacMotor}~\citep{xu2026seeing}
introduces a Tactile Motion Correlation (TMC) representation for optical tactile
  sensing. TMC computes the dot product between transient optical flow, measured
  between consecutive tactile frames, and cumulative optical flow, measured
  relative to the initial non-contact frame, thereby distinguishing contact
  establishment, stable contact, and contact release. ViTacMotor treats visual
  features, tactile appearance, TMC, and proprioception as separate modalities
  and fuses them using a Mixture-of-Transformers architecture with shared
  self-attention but modality-specific projections, feed-forward layers, and
  normalization. A transformer decoder subsequently predicts action chunks from
  the fused representation.
Code is available at \url{https://github.com/Shengqi77/ViTacMotor}.

\vspace{4pt}\noindent\textit{(3) Visuo-Tactile-Language Action Methods.}

\noindent\textbf{TacVLA}~\citep{zhang2026tacvla}
incorporates tactile inputs into a pretrained vision-language-action policy.
For our experiments, we implement a TacVLA baseline on the $\pi_{0.5}$
framework following the method description in the paper, incorporating
tactile inputs alongside visual observations, language instructions,
and proprioception for action generation.

\noindent\textbf{ForceVLA}~\citep{yu2025forcevla} is a force-aware vision-language-action model that leverages tactile feedback to enhance the action generation process. It employs a multi-modal approach to integrate visual, tactile, and language information for improved manipulation performance.
Note that in our experiments, we replace force feedback with tactile feedback to align with the tactile sensing setup.
The code is available at \url{https://github.com/ft-robotic/ForceVLA/}.

\noindent\textbf{Tactile-VLA}~\citep{huang2025tactile}
 is initialized from a pretrained $\pi_0$ model and performs token-level fusion
  of visual observations, language instructions, proprioception, and a temporal
  history of tactile measurements. Its tactile-aware action expert is trained
  with conditional flow matching to predict both a target robot pose and a target
  contact force. A hybrid position-force controller converts the discrepancy
  between the target and measured forces into a corrective position command,
  enabling language-conditioned regulation of interaction strength. The paper
  additionally presents Tactile-VLA-CoT, which periodically reasons over tactile
  feedback and generates corrective instructions after detecting task failures.
The code is not publicly available, so we only compare against this method in simulation and directly use the experimental comparison data reported in FTP-1~\citep{yuan2026ftp}.

  \noindent\textbf{FTP-1}~\citep{yuan2026ftp}
   is a tactile foundation policy designed to transfer across heterogeneous
  sensors and robot embodiments. It maps image-based, array-based, and
  state-based tactile signals into a Morphology-Aware Tactile Token Space using
  sensor-specific encoders and shared functional-area embeddings. Built on
  $\pi_{0.5}$, FTP-1 employs separate vision-language, tactile, and action
  transformer experts, where the flow-matching action expert attends to the
  shared tactile expert without modifying the pretrained vision-language
  representations. The model is pretrained on approximately 3,000 hours of
  tactile manipulation data collected from 26 data sources and 21 tactile
  sensors before task-specific fine-tuning.  We only compare against this method in simulation and directly use the experimental comparison data reported in FTP-1~\citep{yuan2026ftp}.
  The code is available at \url{https://github.com/michaelyuancb/ftp1-policy}.

\section{Method Details and Discussion}
\label{sec:supp_method}

\subsection{Efficient Optical Flow Algorithm for Tactile Motion Estimation}
\label{optical_flow_algorithm}
We use DIS optical flow \citep{kroeger2016fast} to estimate pixel motion between tactile images. The algorithm combines inverse search, a multi-scale pyramid, and variational refinement. Table~\ref{DIS} summarizes the parameter settings.

\subsection{Spectral Analysis of Joint-Space Trajectories across Additional Tasks}
\label{sec:supp_spectral}
Figures~\ref{Fig_spectral_real} and~\ref{Fig_spectral_sim} show one complete trajectory
per task for four additional real-world tasks and eight UniVTAC tasks, respectively.
We analyze the arm-joint channels, excluding the grippers, using joint commands for
ALOHA and UniVTAC and measured joint positions for Flexiv.
For each channel, we subtract its temporal mean and apply a real-input FFT (rFFT).
We sum the squared coefficient magnitudes across channels and normalize over the
returned frequency bins. $K_{95}$ is the minimum number of consecutive bins,
starting at zero frequency, that account for at least 95\% of this sum.
Bin $k$ corresponds to $f_k=kf_s/T$, where $f_s$ is the sampling rate and $T$ is
the number of frames. Shading indicates estimated contact intervals for visualization;
the spectra are computed over the full trajectories, not separately for each interval.

These results show low-frequency dominance in the evaluated trajectories, supporting
our choice of refinement subspace. This FFT-based analysis characterizes recorded
trajectories, whereas the policy uses DCT for action-chunk refinement; their mode
counts are not directly interchangeable.

\begin{figure}[!htbp]
  \setlength{\abovecaptionskip}{0pt}
  \setlength{\belowcaptionskip}{-15pt}
  \captionsetup{skip=2pt}
  \centering
   \includegraphics[width=1\linewidth]{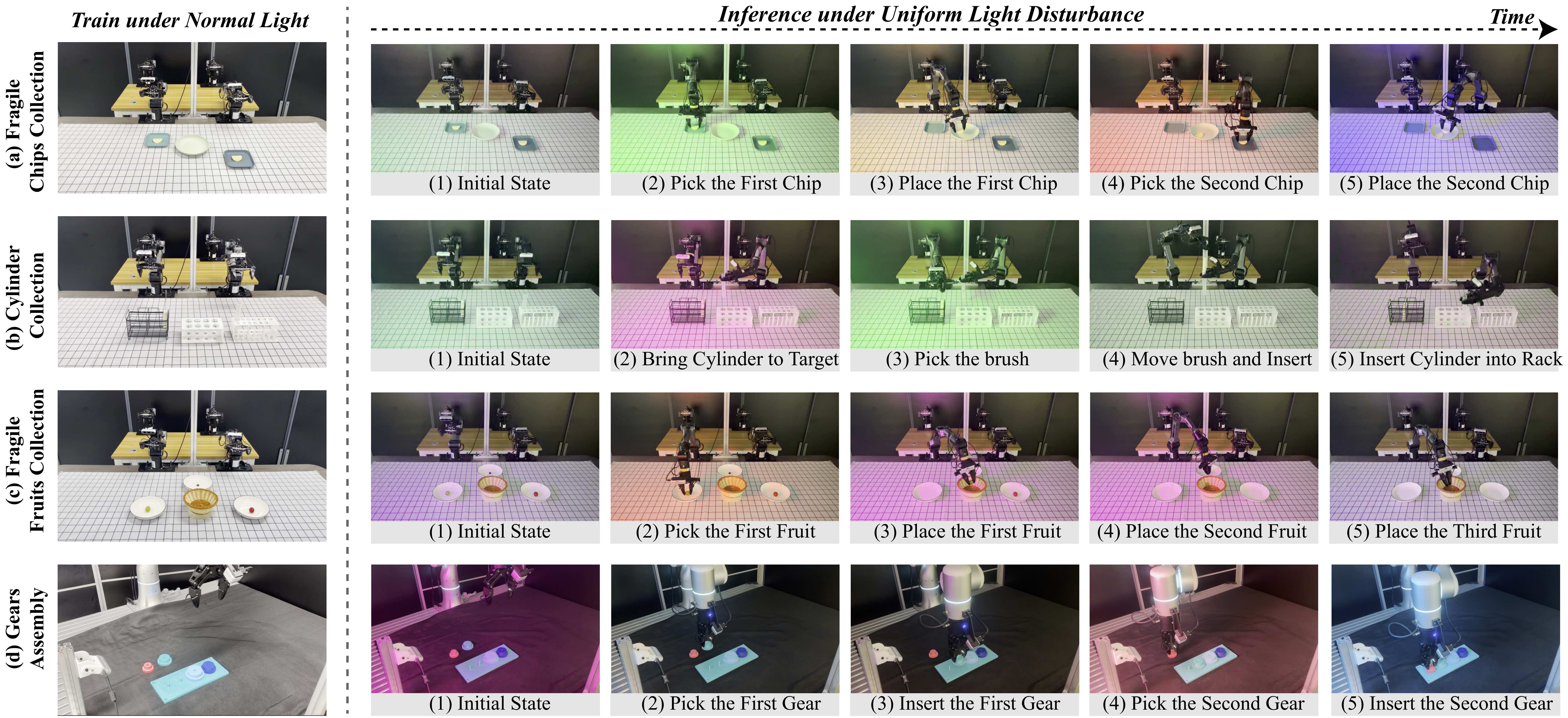}
   \caption{Representative successful executions under uniform lighting disturbances: (a) Chips Collection. (b) Cylinder Collection. (c) Fruits Collection. (d) Gears Assembly. }
   \label{Fig_supp_uniform_light}
\end{figure}

\begin{figure}[!htbp]
  \setlength{\abovecaptionskip}{0pt}
  \setlength{\belowcaptionskip}{-15pt}
  \captionsetup{skip=2pt}
  \centering
   \includegraphics[width=1\linewidth]{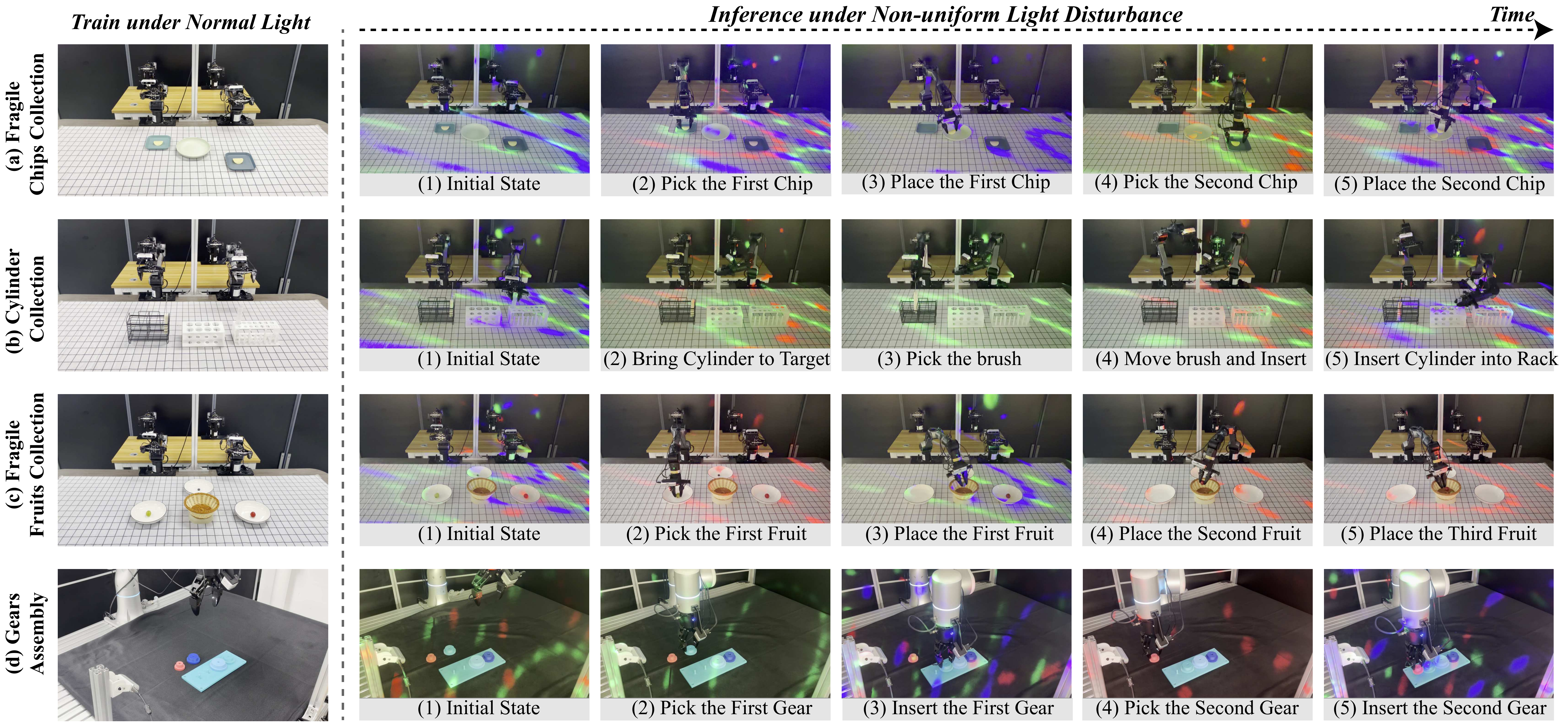}
   \caption{Representative successful executions under non-uniform lighting disturbances: (a) Chips Collection. (b) Cylinder Collection. (c) Fruits Collection. (d) Gears Assembly. }
   \label{Fig_supp_ununiform_light}
\end{figure}

\subsection{Shared Tactile Guidance and Slow Expert}
\label{sec:supp_slow}

\noindent\textbf{Guidance Encoder.}
Following the two-branch structure in Eq.~\ref{eq:guidance}, each motion channel is encoded
by a linear layer with a SiLU activation and 64 output features.
The two encoders have independent parameters; sharing refers to the fused guidance
used by the slow and fast experts, not to weight sharing between the encoders.
The concatenated features are projected by the fusion layer $\mathcal{F}$ to a
64-dimensional guidance vector $\mathbf{T}^{\mathrm{pro}}_t$.
{For dual-arm setups, we compute proactive tactile guidance separately from the sensors on each gripper. Each arm-specific guidance conditions action generation and refinement for the corresponding arm, allowing the two arms to adapt to different contact phases.}
In Eq.~\ref{eq:tran}, the transient descriptor is the signed difference between consecutive
cumulative motion magnitudes. A positive value indicates increasing deformation magnitude,
whereas a negative value indicates decreasing magnitude. Retaining this sign is part of the
descriptor definition in Section~\ref{sec:guidance}: taking an absolute value or clipping
negative values to zero would remove this directional information. The two branches in
Eq.~\ref{eq:guidance} therefore represent complementary information about deformation
magnitude and its temporal change.

\noindent\textbf{Routing Implementation.}
The router $R$ in Section~\ref{sec:action} is a linear projection to $K=4$ logits.
In the implementation, the logits are first clipped element-wise to $[-6,6]$, then
divided by a temperature $\tau=1.0$, and finally normalized with softmax:
\begin{equation}
\mathbf{w}_t = \mathrm{softmax}\!\left(
\frac{\operatorname{clip}\!\left(R(\mathbf{T}^{\mathrm{pro}}_t),-6,6\right)}{\tau}
\right), \qquad \tau=1.0.
\label{eq:supp_routing_impl}
\end{equation}
This makes explicit the logit clipping omitted from the compact routing expression
in Section~\ref{sec:action}.
A single router computes the weights for the current observation. The same weights
are broadcast across {the corresponding arm action tokens} and reused in all tactile-aware MoE layers;
there is no independent router in each transformer layer.
The shared and {contact-conditioned} branches are feed-forward modules within the action transformer.
The branch combination is defined in Section~\ref{sec:action}.
Routing is learned through the action objectives without
manual {contact-stage} labels. Training settings are summarized in Table~\ref{tab:training_config}.

\subsection{Fast Expert Formulation}
\label{sec:supp_fast}

\noindent\textbf{Spatial Encoding.}
For the fast expert in Section~\ref{sec:refinement}, the real-world spatial encoder
$E_{\mathrm{s}}$ is a ResNet-18 with a two-channel input layer and GroupNorm.
It maps each normalized $64\times64$ cumulative flow field to a 512-dimensional feature.

\noindent\textbf{Temporal Encoding.}
For each window of $N=5$ tactile observations, $\mathrm{TAgg}$ applies two causal convolutional
layers to the sequence of spatial features. We initialize the GRU hidden state to zero
at the start of each window and feed the five output vectors to the GRU in chronological order.
The final hidden state gives the reactive tactile embedding $\mathbf{T}^{\mathrm{rea}}_t$
in Eq.~\ref{eq:tacenc}, with $d_r=128$.

\noindent\textbf{Residual Parameterization.}
Equation~\ref{eq:coef} defines $G$ as a coefficient-space corrector conditioned on
$[\mathbf{T}^{\mathrm{rea}}_t;\mathbf{p}_t]$.
Its specified output is $\Delta\mathbf{c}_t\in\mathbb{R}^{M\times d_a}$, containing one
correction per retained mode and action dimension.
The corresponding action-space update in Eq.~\ref{eq:refine} can be expressed as
\begin{equation}
    \hat{\mathbf{A}}_t-\operatorname{sg}(\mathbf{A}^{\mathrm{base}}_t)
    = g_t^{R}\Phi_M\Delta\mathbf{c}_t,
    \qquad
    \Phi_M=[\boldsymbol{\phi}_0,\ldots,\boldsymbol{\phi}_{M-1}],
\end{equation}
where $\Phi_M\in\mathbb{R}^{H_a\times M}$ contains the inverse-DCT basis vectors for
modes $0,\ldots,M-1$, including the constant mode, and $g_t^{R}$ is the scalar contact gate
defined in Eq.~\ref{eq:contact_gate}.
Thus, the formulation restricts the correction to an $M$-mode temporal subspace,
while leaving higher-order base coefficients unchanged.

\noindent\textbf{Online Execution.}
The slow and fast update rates are configured as 1~Hz and 25~Hz, respectively.
The slow expert refreshes a cached base action chunk, while the fast expert uses
incoming tactile observations to refine the entire cached chunk.
Here, $\mathbf{A}^{\mathrm{base}}_t$ denotes the latest available base chunk at time $t$.
Each refinement is applied to this base chunk, rather than
to the previously refined output, so corrections do not accumulate across updates.
Execution advances through the refined chunk according to elapsed time; fast updates
do not restart this progression. When a new base chunk becomes available, it replaces
the cached chunk and the execution timing is reset for the new chunk.
The effective update rates depend on inference and communication latency.

\begin{figure}[!htbp]
  \setlength{\abovecaptionskip}{0pt}
  \setlength{\belowcaptionskip}{-15pt}
  \captionsetup{skip=2pt}
  \centering
   \includegraphics[width=1\linewidth]{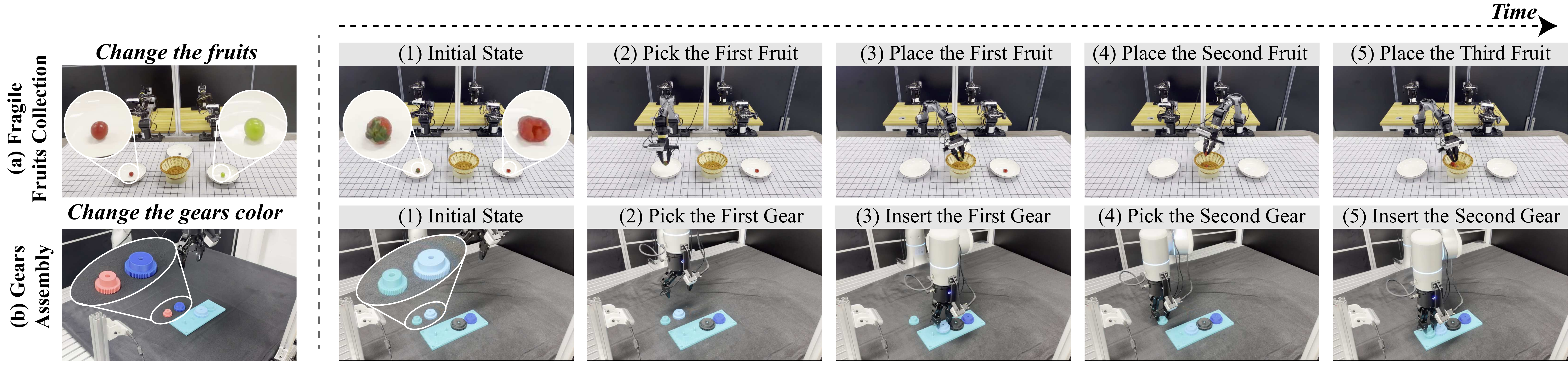}
   \caption{Successful executions with object variations. We replace grapes and tomatoes with raspberries and strawberries in the fruits collection task and change the gear colors in gears assembly. }
   \label{Fig_supp_object}
\end{figure}

\begin{figure}[!htbp]
  \setlength{\abovecaptionskip}{0pt}
  \setlength{\belowcaptionskip}{-15pt}
  \captionsetup{skip=2pt}
  \centering
   \includegraphics[width=1\linewidth]{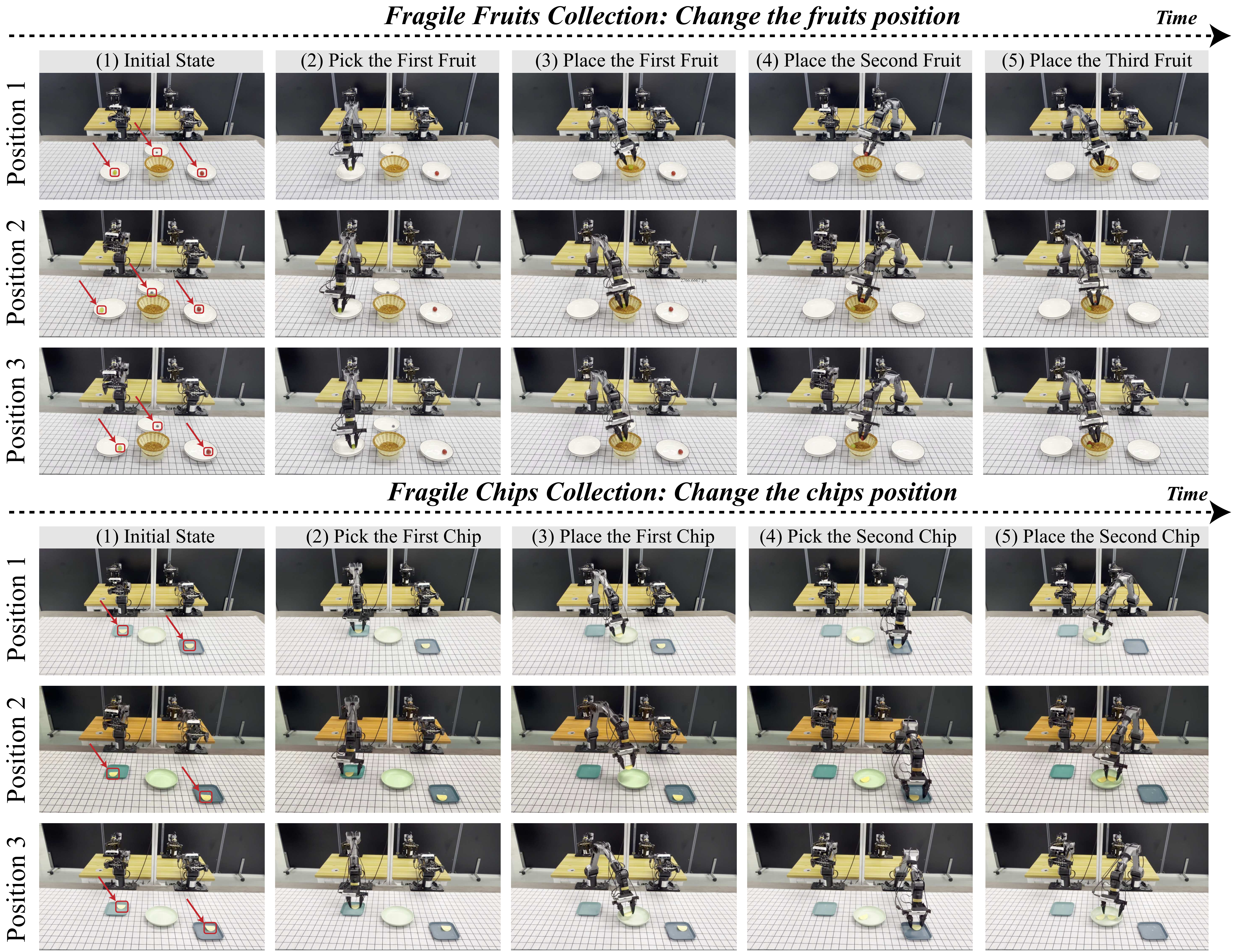}
   \caption{Representative successful executions from varied initial object positions on the dual-arm platform. We randomize the initial placements of target objects in the fruits collection and chips collection tasks.  {\textbf{The red arrows and bounding boxes}} indicate the positions of the objects.}
   \label{Fig_supp_position_aloha}
\end{figure}

\begin{figure}[!htbp]
  \vspace{1mm}
  \setlength{\abovecaptionskip}{0pt}
  \setlength{\belowcaptionskip}{-15pt}
  \captionsetup{skip=2pt}
  \centering
   \includegraphics[width=1\linewidth]{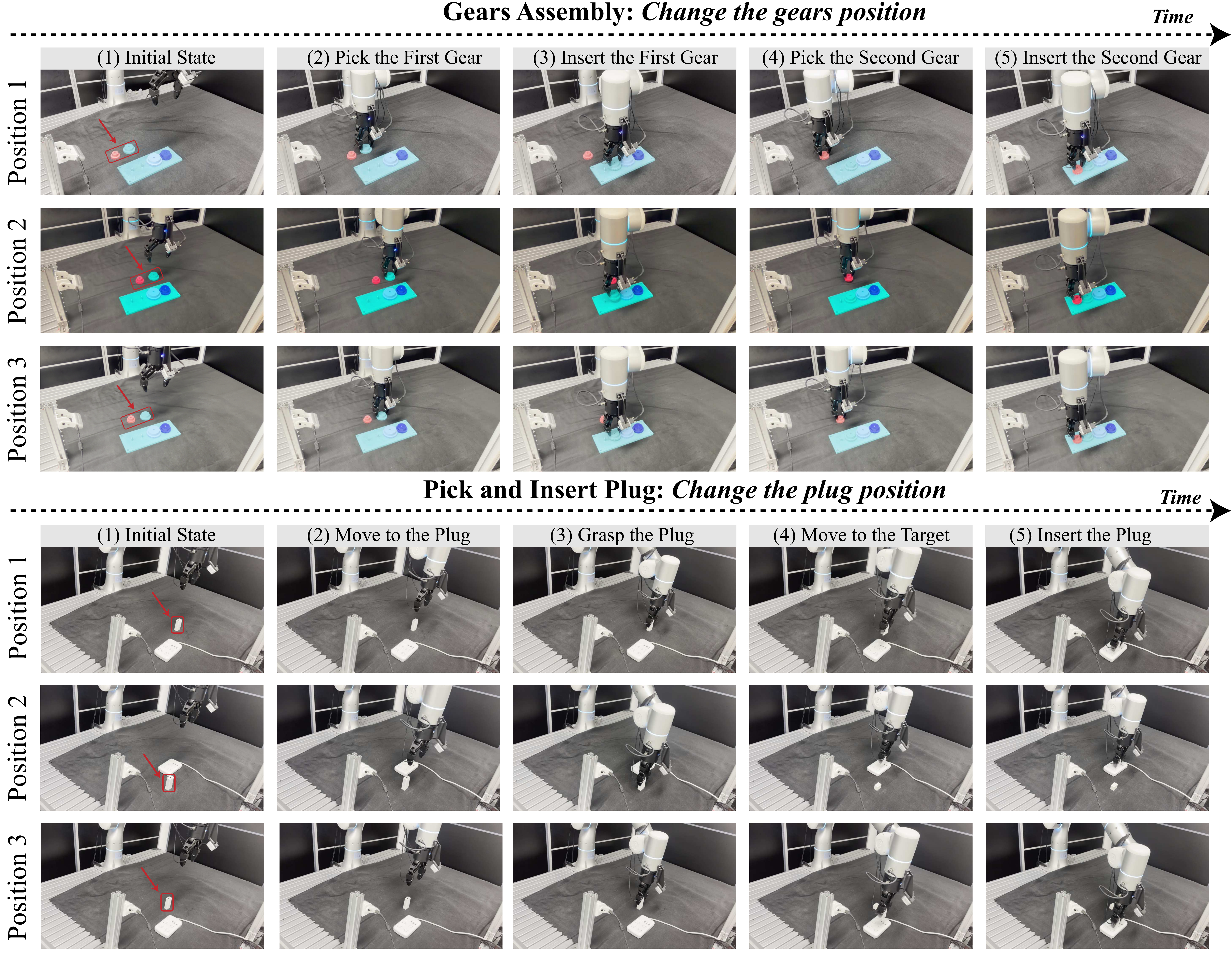}
   \caption{Representative successful executions from varied initial object positions on the single-arm platform. We randomize the initial placements of target objects in the gears assembly and plug insertion tasks.  {\textbf{The red arrows and bounding boxes}} indicate the positions of the objects.}
   \label{Fig_supp_position_feixi}
\end{figure}

\begin{figure}[!htbp]
  \setlength{\abovecaptionskip}{0pt}
  \setlength{\belowcaptionskip}{-15pt}
  \captionsetup{skip=2pt}
  \centering
   \includegraphics[width=1\linewidth]{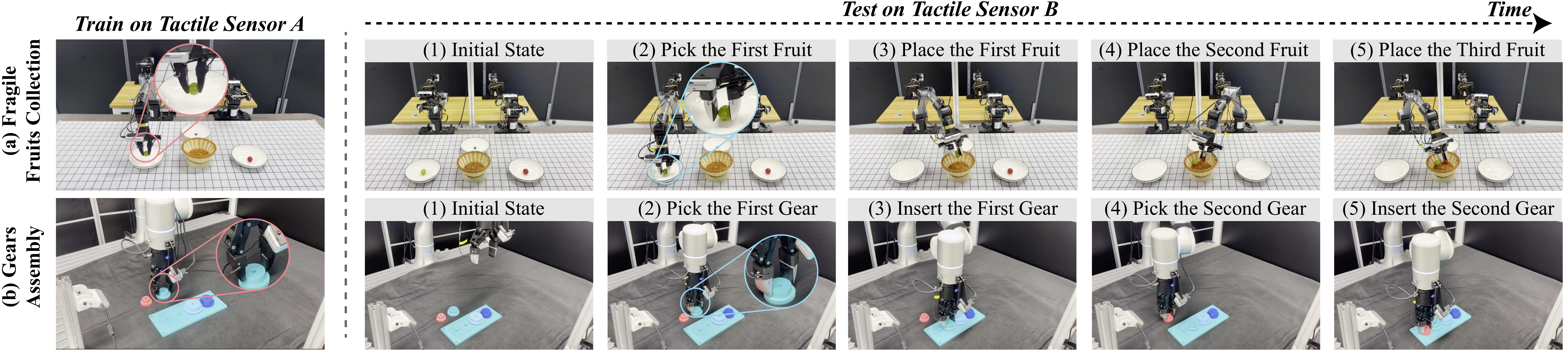}
   \caption{A successful zero-shot execution on Sensor B \citep{DaimonSensor} using a model trained with Sensor A \citep{NeoteSensor}. The model completes the task in the illustrated execution.}
   \label{Fig_supp_Sensor}
\end{figure}

\subsection{Rethinking the Role of Touch through Policy Design Comparisons}
\label{sec:supp_comparison}

GuidedVTLA uses shared tactile guidance to coordinate {contact-aware} action generation and
low-frequency refinement. The following comparisons clarify this design along four
dimensions.

\noindent\textbf{Action and Task Structure.}
Visual imitation policies learn observation-to-action mappings
\citep{cheng2025moe,ge2025vggt,ni2025vo,tang2025visual,wang2024rise,ze20243d,ze2025generalizable},
with action chunking and diffusion providing temporal structure and multimodal action modeling
\citep{zhao2023learning,zhao2024aloha,chi2025diffusion}.
VLA models further incorporate language-conditioned task information
\citep{brohan2022rt,intelligence2025pi05,kim2025fine,kim2024openvla,liu2025rdt}.
Task structure can be supplied through separate planning modules
\citep{zhou2024isr,yang2025guiding,shi2025hi,huang2024copa,erdogan2025plan,team2025gemini}
or closer integration of reasoning and action generation
\citep{chen2025fast,fang2025robix,zhang2026atomicvla,lin2025onetwovla,liu2025hybridvla}.
These choices concern how a task is organized; tactile dynamics provide a complementary cue
about how physical interaction evolves during execution. GuidedVTLA uses this cue for
{contact-aware} routing without requiring manual contact-stage labels.

\noindent\textbf{Where Touch Enters the Policy.}
Visuo-tactile policies can combine visual and tactile features
\citep{chen2022visuo,li2022see}, jointly process the modalities
\citep{li2025simultaneous}, or adapt their weighting through force-related attention
\citep{li2025adaptive}.
Within language-conditioned policies, touch can enter through multimodal representations
\citep{huang2025tactile,liu2025mla}, action-generation modules
\citep{li2026vla,yu2025forcevla}, residual corrections
\citep{zhang2026feeling}, or textual prompts \citep{van2026tap}.
Thus, where touch enters a policy and what role it plays are distinct design choices.
GuidedVTLA connects two intervention points: shared tactile guidance conditions routing
in the slow expert and conditions low-frequency refinement in the fast expert, giving base
generation and subsequent correction a common tactile context.

\noindent\textbf{What Touch Contributes.}
Force-aware policies and tactile-force-controlled grippers use contact measurements to
adjust physical interaction \citep{he2025foar,kang2026learning}.
Other approaches exploit predicted tactile observations \citep{ye2025learning},
feedback at multiple levels \citep{bi2025vla}, or preference learning for insertion
\citep{zhang2025vtla}.
These examples show that tactile reasoning extends beyond instantaneous reactive feedback.
The distinction of GuidedVTLA is therefore not simply the use of touch for anticipation
or correction. Rather, the same temporal tactile guidance coordinates {contact-aware} action
generation with spectral refinement: the former adapts the action-generation strategy,
while the latter adjusts the retained motion plan using incoming tactile feedback.

\noindent\textbf{Representation and Data.}
These policy-level choices assume that useful tactile information is available.
Visuo-tactile pretraining \citep{george2025vital}, simulation-based assembly learning with
visuo-tactile adaptation \citep{huang2025vt}, and robot-free demonstration collection
\citep{liu2025vitamin} address how useful contact information is learned or acquired.
These efforts are complementary to the policy-level choices above:
GuidedVTLA concerns how tactile information coordinates base action generation
and refinement, rather than prescribing a data-collection interface.

\section{Analysis and Discussion}
\label{Analysis and Discussion}

\subsection{Robustness to Environment and Object Variations}
\label{sec:supp_robustness}

We present qualitative results under lighting changes and object variations.
For lighting changes, Figures~\ref{Fig_supp_uniform_light} and~\ref{Fig_supp_ununiform_light} show representative successful executions under uniform and non-uniform lighting disturbances. Our method successfully completes the manipulation tasks in the illustrated cases.
For object variations, we replace grapes and tomatoes with raspberries and strawberries in the fruits collection task and change the gear colors in gears assembly. Figure~\ref{Fig_supp_object} shows that our method successfully completes the tasks with these object variations in the illustrated cases.
\subsection{Generalization to Object Position Variations}
\label{sec:supp_generalization}

We vary the initial object positions on both the bimanual and single-arm platforms. Figure~\ref{Fig_supp_position_aloha} shows representative successful executions of fruits collection and chips collection on the bimanual platform. Figure~\ref{Fig_supp_position_feixi} shows successful executions of gears assembly and plug insertion on the single-arm platform. Our method completes the tasks from varied initial positions shown in these examples.

\subsection{Choice of Representation for Proactive Guidance and Reactive Refinement}
\label{sec:supp_tactile_representation}
We compare tactile dynamics with raw tactile images as inputs for proactive guidance and reactive refinement. Figure~\ref{Fig_7} reports higher success rates for tactile dynamics in both within-sensor evaluation on Sensor A and zero-shot transfer from Sensor A to Sensor B. The observed decrease in success rate from within-sensor evaluation to cross-sensor transfer is also smaller for tactile dynamics than for raw tactile images. These results support the use of tactile dynamics for cross-sensor transfer in the evaluated tasks and sensor pair.

\subsection{Cross-sensor Generalization of the Proposed Method}
\label{sec:supp_cross_sensor}

Figure~\ref{Fig_supp_Sensor} presents a representative successful zero-shot execution on Sensor B \citep{DaimonSensor} using a model trained with Sensor A \citep{NeoteSensor}. The model successfully completes the task in the illustrated execution without additional policy training on Sensor B.

\begingroup
\makeatletter
\setlength{\@fptop}{0pt}
\makeatother
\subsection{{Spectral Analysis of Abrupt Contact Reactions}}
\label{sec:supp_abrupt_reaction_spectrum}

\begingroup

To examine the spectral content of abrupt contact reactions, we collect human-in-the-loop recovery demonstrations for Plug Insertion and Lightbulb Insertion. These demonstrations include pausing after obstructed contact, retraction, and realignment for reinsertion. We analyze each complete recovery interval, from the initial pause to the end of realignment before renewed insertion.

We subtract the temporal mean of each joint trajectory, apply an orthonormal DCT-II along time, and sum the squared coefficients across the seven arm joints. \hyperref[Fig_supp_abrupt_lightbulb]{{Figure~\ref*{Fig_supp_abrupt_lightbulb}}} and \hyperref[Fig_supp_abrupt_plug]{{Figure~\ref*{Fig_supp_abrupt_plug}}} show three examples per task, using TCP displacement curves and visual sequences to illustrate the recovery motions alongside joint-trajectory spectra from the same intervals. In these examples, at least 95\% of the trajectory energy lies within the first five DCT modes (indices 0--4), while the first eight modes retain 98.6\%--99.7\%. Thus, the evaluated recovery motions retain a predominantly low-frequency structure despite their abrupt contact reactions.
\endgroup

\begin{figure}[!htbp]
  \centering
  \captionsetup{skip=3pt,labelfont={bf,color=black},textfont={color=black}}
  \includegraphics[width=0.86\linewidth]{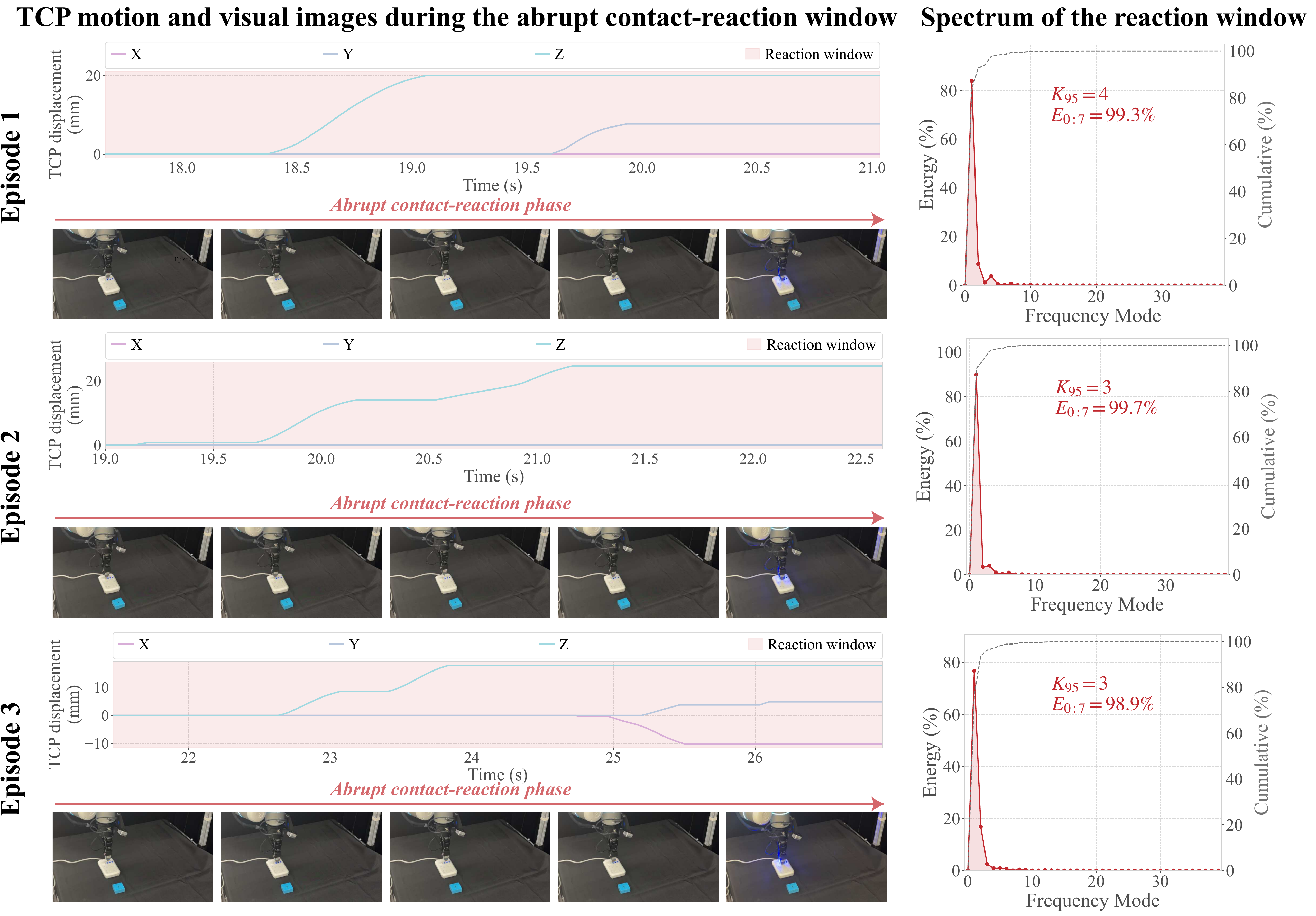}
  \caption{{Three lightbulb insertion recoveries with abrupt contact reactions. TCP displacement curves and visual sequences illustrate the recovery motions; DCT spectra are computed from the seven joint trajectories over the same shaded intervals.}}
  \label{Fig_supp_abrupt_lightbulb}
\end{figure}

\begin{figure}[!htbp]
  \centering
  \captionsetup{skip=3pt,labelfont={bf,color=black},textfont={color=black}}
  \includegraphics[width=0.86\linewidth]{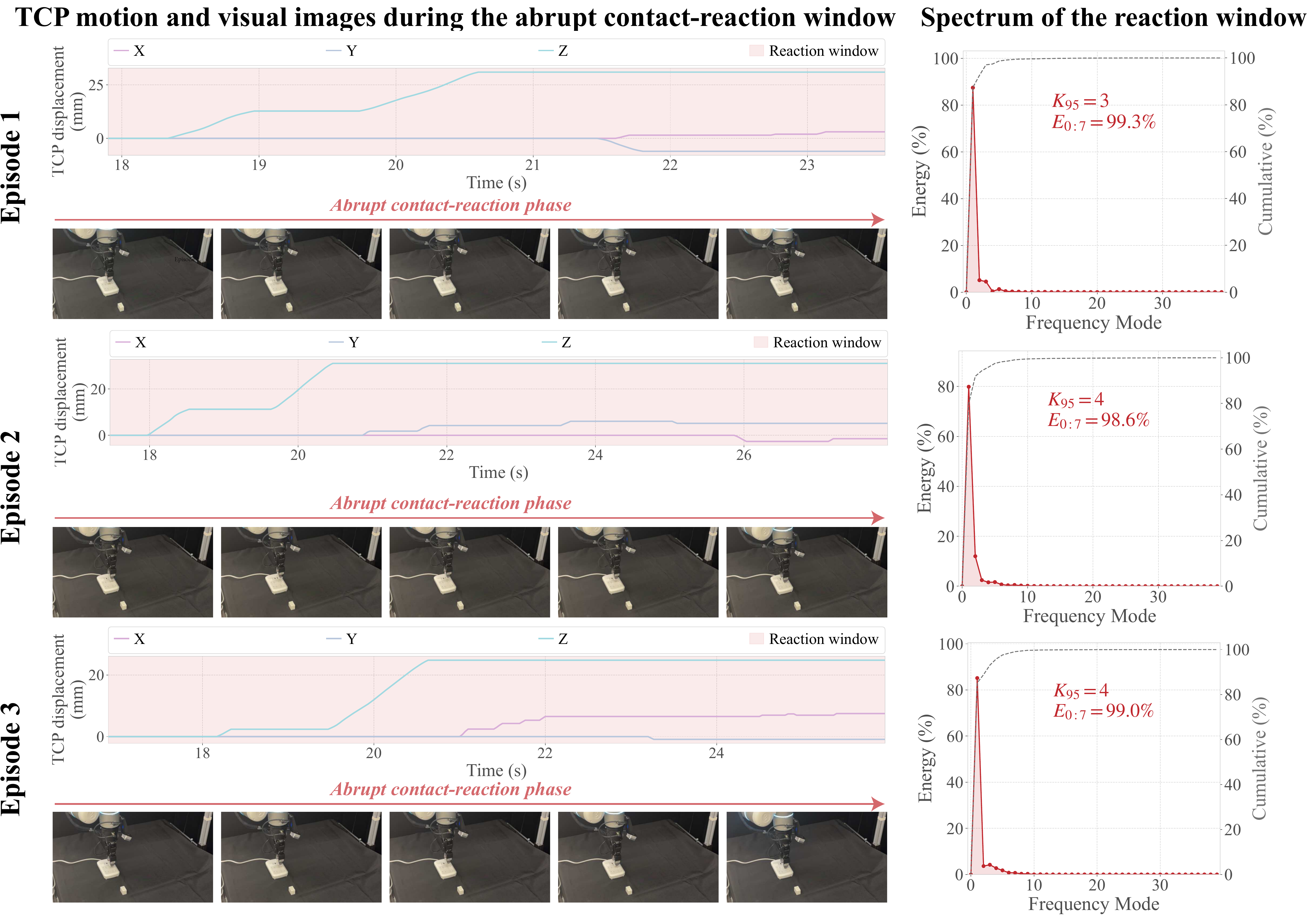}
  \caption{{Three plug insertion recoveries with abrupt contact reactions. TCP displacement curves and visual sequences illustrate the recovery motions; DCT spectra are computed from the seven joint trajectories over the same shaded intervals.}}
  \label{Fig_supp_abrupt_plug}
\end{figure}

\raggedbottom
\FloatBarrier
\subsection{{Spectral Analysis of Contact-Phase Correction Residuals}}
\label{sec:supp_contact_residual_spectrum}

\begingroup
\setlength{\abovedisplayskip}{4pt}
\setlength{\belowdisplayskip}{4pt}
\setlength{\abovedisplayshortskip}{4pt}
\setlength{\belowdisplayshortskip}{4pt}
{To verify that contact-phase corrections are intrinsically low-frequency rather than artifacts of slow free-space motion, we analyze the ground-truth correction residual $\Delta \mathbf{A}_t = \mathbf{A}^{\mathrm{gt}}_t - \mathbf{A}^{\mathrm{slow}}_t$ (horizon $H=50$) exclusively within active contact windows ($\bar{M}^{\mathrm{cumu}}_t > \tau_c$) on held-out trajectories. Applying a 1D DCT along the temporal horizon yields spectral coefficients $\widetilde{\Delta \mathbf{A}}_t[k]$, and the energy fraction retained in the first $K=8$ modes (Modes 0--7) is defined as:}
\begin{equation}
{\eta_K = \frac{\sum_{k=0}^{K-1} \|\widetilde{\Delta \mathbf{A}}_t[k]\|_2^2}{\sum_{k=0}^{H-1} \|\widetilde{\Delta \mathbf{A}}_t[k]\|_2^2}.}
\end{equation}
{We evaluate $\eta_K$ across three held-out episodes each for Plug Insertion ($N=214, 195, 207$), Gear Assembly ($N=150, 145, 150$), and Lightbulb Insertion ($N=120, 116, 115$), totaling $1,412$ contact windows. As shown in Figs.~\ref{Fig_supp_contact_residual}--\ref{Fig_supp_contact_residual_bulb}, mean residual energy retention in Modes 0--7 exceeds $98\%$ in each of the nine episodes shown. The episode means are $98.96\%$, $98.91\%$, and $98.92\%$ ($98.93\%$ average) on Plug Insertion (Fig.~\ref{Fig_supp_contact_residual}); $98.48\%$, $99.25\%$, and $98.64\%$ ($98.79\%$ average) on Gear Assembly (Fig.~\ref{Fig_supp_contact_residual_gear}); and $98.63\%$, $98.57\%$, and $98.59\%$ ($98.60\%$ average) on Lightbulb Insertion (Fig.~\ref{Fig_supp_contact_residual_bulb}). Per-window retention stays above $\sim 97\%$ throughout contact execution, confirming that essential tactile adjustments reside almost entirely in the low-frequency subspace while higher modes primarily reflect sensing and actuation noise.}
\endgroup

\par\addvspace{8pt}
\noindent\begin{minipage}{\linewidth}
  \captionsetup{type=figure}
  \centering
  \captionsetup{skip=3pt,labelfont={bf,color=black},textfont={color=black}}
  \includegraphics[width=0.86\linewidth]{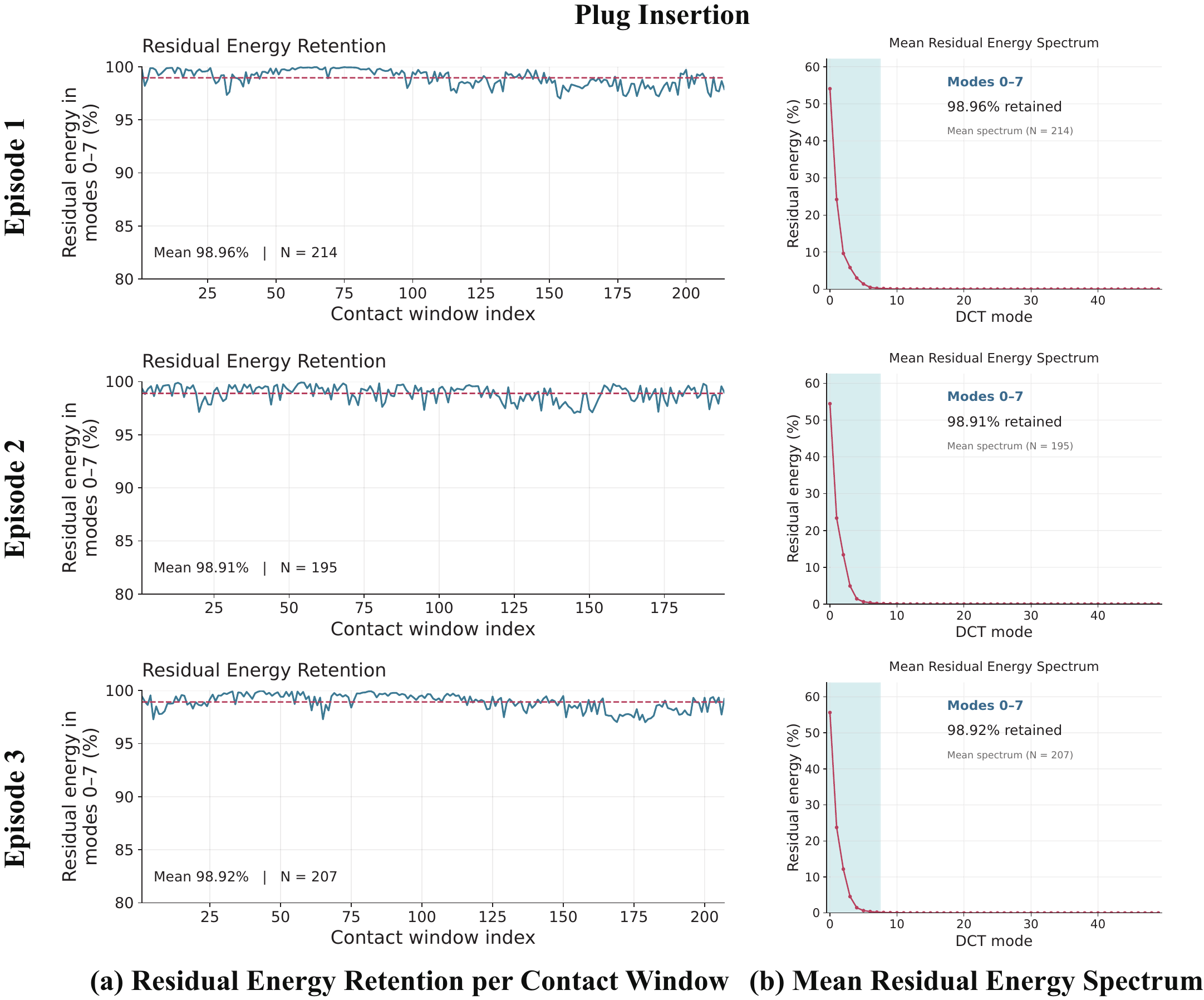}
  \caption{Residual energy analysis for \textbf{Plug Insertion} across three \textbf{held-out} episodes ($N=214, 195, 207$). \textbf{(a)} Residual energy retained in Modes 0--7 per contact window (means: 98.96\%, 98.91\%, and 98.92\%). \textbf{(b)} Mean DCT energy spectrum, showing that nearly all correction energy concentrates in Modes 0--7.}
  \label{Fig_supp_contact_residual}
\end{minipage}
\par\addvspace{8pt}

\par\addvspace{8pt}
\noindent\begin{minipage}{\linewidth}
  \captionsetup{type=figure}
  \centering
  \captionsetup{skip=3pt,labelfont={bf,color=black},textfont={color=black}}
  \includegraphics[width=0.70\linewidth]{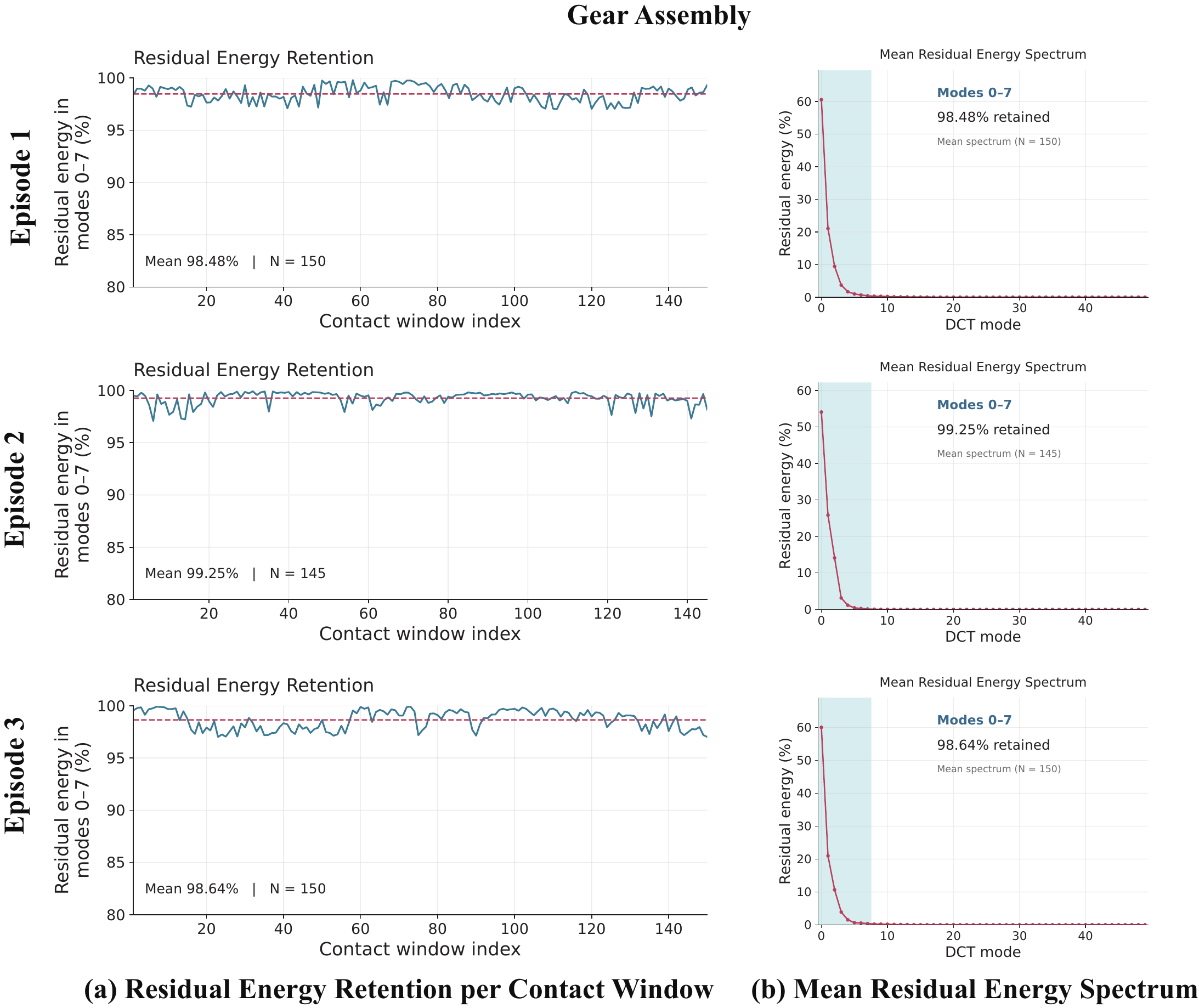}
  \caption{Residual energy analysis for \textbf{Gear Assembly} across three \textbf{held-out} episodes ($N=150, 145, 150$). \textbf{(a)} Residual energy retained in Modes 0--7 per contact window (means: 98.48\%, 99.25\%, and 98.64\%). \textbf{(b)} Mean DCT energy spectrum, showing that nearly all correction energy concentrates in Modes 0--7.}
  \label{Fig_supp_contact_residual_gear}
\end{minipage}
\par\addvspace{8pt}

\par\addvspace{8pt}
\noindent\begin{minipage}{\linewidth}
  \captionsetup{type=figure}
  \centering
  \captionsetup{skip=3pt,labelfont={bf,color=black},textfont={color=black}}
  \includegraphics[width=0.70\linewidth]{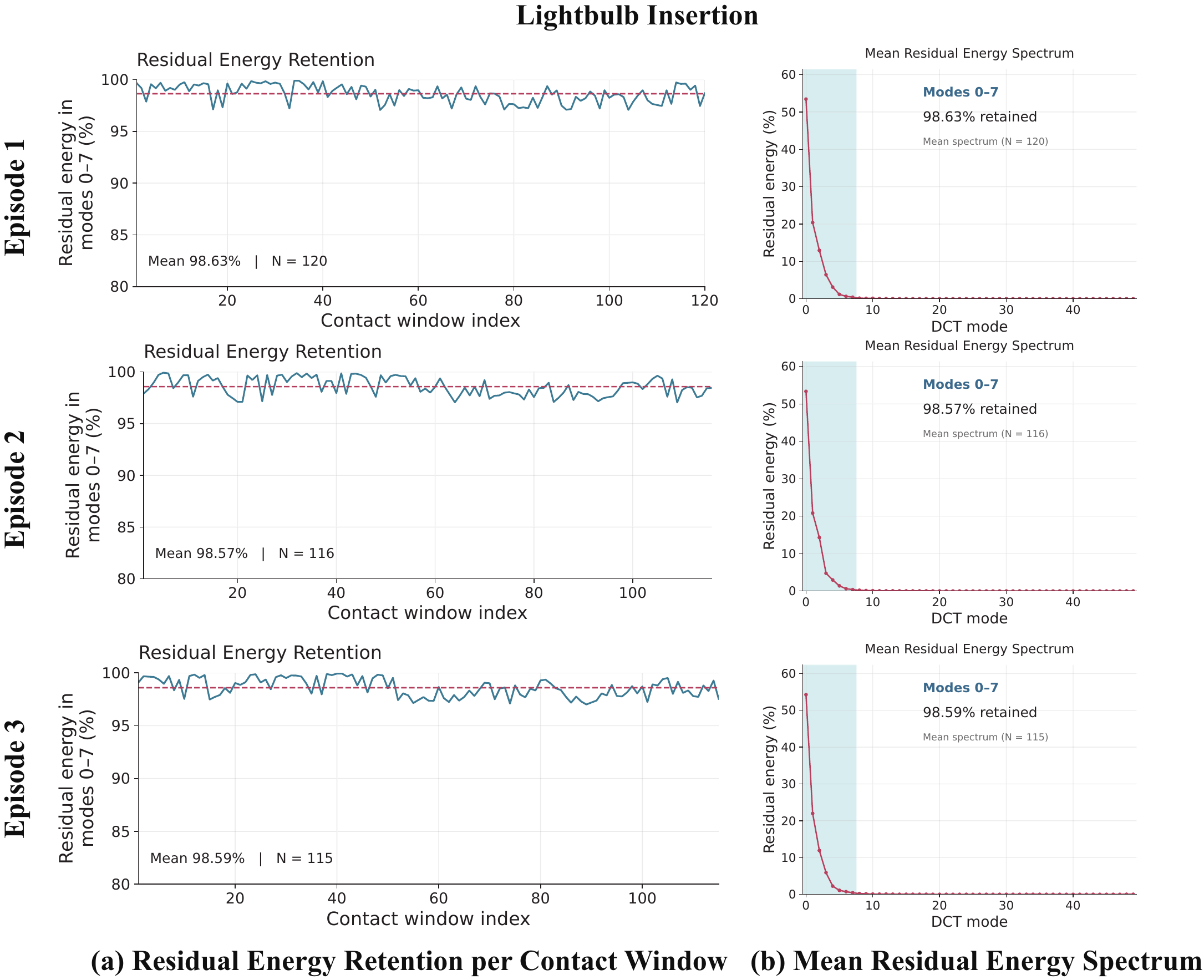}
  \caption{Residual energy analysis for \textbf{Lightbulb Insertion} across three \textbf{held-out} episodes ($N=120, 116, 115$). \textbf{(a)} Residual energy retained in Modes 0--7 per contact window (means: 98.63\%, 98.57\%, and 98.59\%). \textbf{(b)} Mean DCT energy spectrum, showing that nearly all correction energy concentrates in Modes 0--7.}
  \label{Fig_supp_contact_residual_bulb}
\end{minipage}
\par\addvspace{8pt}

\endgroup

\par\addvspace{8pt}
\noindent\begin{minipage}{\linewidth}
  \captionsetup{type=figure}
  \setlength{\abovecaptionskip}{0pt}
  \setlength{\belowcaptionskip}{0pt}
  \captionsetup{skip=2pt,labelfont={color=black}}
  \centering
   \includegraphics[width=\linewidth]{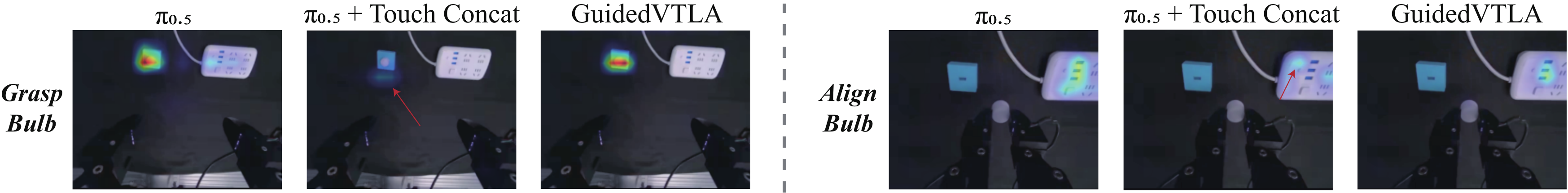}
   \caption{{Attention maps in the Action Expert during Grasp Bulb and Align Bulb for $\pi_{0.5}$, $\pi_{0.5}$ with direct tactile concatenation, and GuidedVTLA. Direct tactile concatenation yields less focused attention on the bulb and target insertion region.}}
   \label{Fig_supp_attentionmap}
\end{minipage}
\par\addvspace{8pt}

\subsection{{Failure Analysis of Direct Tactile Injection into VLAs}}
\label{sec:supp_direct_tactile_failure}

{To investigate whether direct tactile injection interferes with visual localization during grasping and alignment, we compare tactile-free $\pi_{0.5}$, $\pi_{0.5}$ with direct tactile concatenation, and GuidedVTLA with tactile-guided expert routing on bulb insertion under matched training and evaluation settings. The two tactile variants receive the same tactile inputs. As shown in \hyperref[tab:supp_direct_tactile]{{Table~\ref*{tab:supp_direct_tactile}}}, direct tactile concatenation frequently fails during grasping and alignment, suggesting that low-information tactile fluctuations before contact may interfere with visual localization and action generation. To qualitatively examine this behavior, \hyperref[Fig_supp_attentionmap]{{Figure~\ref*{Fig_supp_attentionmap}}} visualizes attention maps in the Action Expert of all three methods. With direct tactile concatenation, attention is less focused on the bulb during grasping and the target socket during alignment, consistent with the observed failures.}

\begin{table}[!htbp]
  \centering
  \begingroup

  \captionsetup{labelfont={color=black}}
  \caption{{Success rates (\%) for bulb insertion sub-stages.}}
  \label{tab:supp_direct_tactile}
  \small
  \setlength{\tabcolsep}{5pt}
  \renewcommand{\arraystretch}{1.15}
  \begin{tabular}{lccccc}
    \toprule
    Method & \makecell{Grasp\\Bulb} & {$\boldsymbol{\rightarrow}$} & \makecell{Align\\Bulb} & {$\boldsymbol{\rightarrow}$} & \makecell{Insert\\Bulb} \\
    \midrule
    $\pi_{0.5}$ & 100.0 & & 55.0 & & 45.0 \\
    $\pi_{0.5}$ + tactile concatenation & 40.0 & & 30.0 & &10.0  \\
    GuidedVTLA & 100.0 & & 60.0 & & 60.0 \\
    \bottomrule
  \end{tabular}
  \endgroup
\end{table}

\begin{samepage}
\subsection{Limitation and Future Work}
\label{sec:supp_limitation}

Although GuidedVTLA achieves promising performance on multi-stage contact-rich manipulation tasks, it still lacks the capacity for autonomous adjustment and recovery when subjected to severe human disturbances or large spatial pose variations. In future work, we plan to address these limitations and investigate whether tactile feedback can contribute to improved action recovery.

{Additionally, our tactile guidance captures physical contact stages but does not identify high-level semantic task steps. Steps with similar contact dynamics, such as assembling different gears, require vision-language context to distinguish.}
\end{samepage}

\end{document}